\documentclass[preprint,11pt]{elsarticle}

\usepackage[utf8]{inputenc}
\usepackage[T1]{fontenc}
\usepackage{lmodern}
\usepackage[margin=2.4cm]{geometry}
\usepackage{amsmath,amssymb}
\usepackage{graphicx}
\usepackage{booktabs}
\usepackage{array}
\usepackage{longtable}
\usepackage{rotating}
\usepackage{pdflscape}
\usepackage{xcolor}
\usepackage{enumitem}
\usepackage{caption}
\usepackage{microtype}
\usepackage[colorlinks=true,linkcolor=blue!50!black,citecolor=blue!50!black,urlcolor=blue!50!black]{hyperref}
\biboptions{numbers,sort&compress}

\setlist{itemsep=2pt,topsep=4pt}

\newif\ifmarkchanges \markchangesfalse   
\newcommand{\changecolor}{\ifmarkchanges\color{blue}\fi}
\newcommand{\new}[1]{{\changecolor#1}}

\journal{Displays}

\begin{document}

\begin{frontmatter}

\title{The Unified IQA Benchmark: a common scale, ceilings and evaluation by components for full-reference image
quality datasets}

\author[ipl]{Nuria Alabau-Bosque\corref{cor}}
\ead{nuria.alabau@uv.es}
\author[ipl]{Jorge Vila-Tom\'as}
\author[ipl]{Pablo Hern\'andez-C\'amara}
\author[ipl]{Paula Daud\'en-Oliver}
\author[alex]{Ra\'ul Santos-Rodr\'iguez}
\author[alex]{Alexander Hepburn}
\author[ipl]{Valero Laparra}
\cortext[cor]{Corresponding author.}
\address[ipl]{Image Processing Lab, Universitat de Val\`encia, Val\`encia, Spain}
\address[alex]{University of Bristol, Bristol, United Kingdom}

\begin{abstract}
Full-reference image quality assessment (IQA) metrics are typically trained and compared with one correlation per dataset, which hides differences in scale, viewing geometry, measurement noise and overlap between training and test data.
We present the Unified IQA Benchmark (UIB), which treats 14 subjective datasets as measurements of one quantity, guided by perceptual sensitivity.
Without new experiments, eight datasets with a true zero at the undistorted reference (17\,446 distorted images, 79 distortion types and 430 type-by-amplitude cells) are placed on one just-objectionable difference (JOD) scale with a single factor each (tier A).
Six further datasets keep only their orderings and serve as an external test on new distortions, viewing distances, small images and preferences (tier B).
For every subset the UIB gives three points of comparison (a noise ceiling, a ceiling against a different experiment and a single-observer baseline), splits grouped by reference across datasets, the viewing geometry of each experiment and an evaluation in four components (all distorted images, between cells, within types and within cells).
We benchmark 21 full-reference metrics, from classical and early-vision models to deep features.
On single datasets some metrics exceed the cross-experiment ceiling, following the conditions of that experiment.
On the UIB no single metric reaches it: the best reach 0.83--0.84 over all distorted test images (ceiling 0.92).
Within cells the best metric correlation falls to 0.57 (ceiling 0.89) on the distorted images it was not trained on, and matches a single observer in only 60\% of their cells.
The UIB is publicly released.
\end{abstract}

\begin{highlights}
\item 14 IQA datasets unified: 8 on one JOD scale (17,446 distorted images), 6 as orderings
\item Three points of comparison per subset: noise, another experiment, one observer
\item Across 21 metrics, leaders hit 0.84 pooled (0.92 ceiling), 0.57 in unseen cells
\item Metrics beat cross-experiment ceilings on single datasets, but none on the UIB
\item Evaluation by components exposes a trade-off that one correlation hides
\end{highlights}

\begin{keyword}
image quality assessment \sep full-reference metrics \sep subjective datasets \sep benchmark \sep noise ceiling \sep
perceptual scale
\end{keyword}

\end{frontmatter}

\section{Introduction}
\label{sec:intro}

Full-reference image quality assessment (IQA) metrics are developed and compared on datasets of human judgements that differ widely in size and protocol: KADID-10k collected 30 crowdsourced ratings for each of its 10\,125 distorted images~\cite{lin2019kadid} and TID13 half a million paired comparisons, mostly in the laboratory~\cite{ponomarenko2015image}, while CID:GD and CCEID hold only 392 and 104 images~\cite{pedersen2021cidgd,amirshahi2019cceid}.
The customary protocol reports one correlation per dataset, usually after a logistic fit, and a metric is called better
when most of those numbers are higher~\cite{athar2019comprehensive,ding2021comparison}.
New metrics are still validated in this way, for instance on the distortion types of LIVE alone~\cite{zhang2025full}.
Metrics are routinely trained on one dataset and tested on others, or trained on several at once~\cite{krasula2020training,zhang2021uncertainty,feng2023learning}, without knowing whether those datasets measure the same thing, on the same scale and at the same angular size.

Two previous efforts have brought existing datasets onto a common scale.
UPIQ rescaled TID13 and LIVE and bridged them with new cross-dataset paired comparisons, on a scale of just-objectionable differences (JOD)~\cite{mikhailiuk2018psychometric,perezortiz2020unified,mikhailiuk2022upiq}.
By contrast, MOSAIQ asked new observers to rate a sample of 23 datasets without the undistorted reference and mapped every dataset
monotonically onto that scale of absolute quality~\cite{yang2026mosaiq}.
Both provide a common scale.
Neither indicates how noisy the scores are where metrics are compared, how closely two experiments measuring the same distortion type agree, or what correlation a model can reasonably be expected to reach.
These limitations are recognised in isolation.
Subjective ratings of the same stimuli vary from one experiment to another~\cite{pinson2003comparing,pinson2023precision}, benchmarks leak content between training and test splits~\cite{gotzhahn2022critical} and become overfitted by successive models~\cite{cao2024image}, and global correlations hide fine differences between distorted images~\cite{krasula2016accuracy,zhang2022fine}.

Here we treat fourteen datasets as measurements and build the \emph{Unified IQA Benchmark} (UIB) from them.
\new{Sensitivity, defined as the perceived distortion per unit of physical change (Sec.~\ref{sec:sensitivity}), motivates the main design choices.}
A quality score blends how much an image was altered with how visible that alteration is.
Consequently, any benchmark where distortion amplitude varies widely rewards models for merely measuring amplitude.
Dividing the score by this amplitude isolates perceptual visibility, but only if the data provide three things: a zero at the undistorted reference, which the experiment must measure by scoring the reference itself, a common unit, and an amplitude measured directly on the stimuli the observers saw.
The datasets that provide them share one scale (tier A).
The others are not discarded: they keep their orderings within each dataset (tier B) and test whether what is learnt or selected on the common scale holds on other scales, protocols and distortions.
Our focus is on the datasets as measurements and on how to evaluate models on them, rather than on what these sensitivities reveal about human vision.
The contributions of this work are:
\begin{enumerate}[label=\arabic*.]
\item A common scale: eight datasets (17\,446 distorted images), originally released on disparate scales, are converted to the JOD scale of UPIQ without new experiments, and their distortion levels are grouped into common cells.
Six additional datasets form tier B, an external test that includes the restoration and generative distortions of PIPAL and BAPPS.
For all fourteen, the images are kept as released, the viewing geometry of every experiment is recorded, and an extensible procedure is defined for integrating future datasets (Secs.~\ref{sec:scale} and~\ref{sec:geometry}).
\item Noise and disagreement: the measurement noise of every dataset is estimated, and the disagreement between experiments is quantified across all dataset pairs that measured the same distortion type (Secs.~\ref{sec:noise} and~\ref{sec:labs}).
\item Three points of comparison: for every subset of the benchmark, we provide the noise ceiling, a cross-experiment ceiling and a single-observer baseline (Sec.~\ref{sec:ceilings}).
\item A test protocol: the benchmark is split by reference, and every metric is evaluated both on the distorted images excluded from its own training and on a common subset unseen by any model.
Performance is decomposed into components, alongside a count of the cells in which a model reaches a single observer.
Finally, an external test on tier B shows that the ranking of the metrics on tier A predicts their ranking on new distortions, but not on very small images or on preferences (Secs.~\ref{sec:protocol} and~\ref{sec:benchmark}).
\item Training under the protocol: linear combinations of metrics are fitted to examine how the training objective affects each component.
This objective governs a trade-off between components, cross-validation selects the optimal weight only once a target component is fixed, and the combinations trained on tier A carry over to tier B, which favours a moderate weight (Sec.~\ref{sec:training}).
\item A benchmark of 21 metrics evaluated with that protocol (Sec.~\ref{sec:benchmark}).
\item Recommendations for building and using quality benchmarks (Sec.~\ref{sec:recommendations}).
\end{enumerate}

\section{Scale, datasets, metrics and sensitivity}
\label{sec:methods}

\new{This section introduces the response and its common scale, the datasets together with the vocabulary used to describe their stimuli, the metrics evaluated, and last the sensitivity, which motivates the requirements of the common scale.}

\subsection{The response and its amplitude}
\label{sec:response}
\new{The response $R$ of a distorted image is its perceived distortion in just-objectionable differences (JOD, defined below), with the undistorted image (the reference image of full-reference IQA, from here on the \emph{reference}) at zero.
The amplitude of the change is measured as the root-mean-square error between the distorted image $\mathbf{x}$ and its reference $\mathbf{y}$ in 8-bit units, $\mathrm{RMSE} = \|\mathbf{x}-\mathbf{y}\|_2/\sqrt{3HW}$ over the $3HW$ values of an $H\times W$ RGB image (the convention of PSNR), which is well defined for every distortion and assumes no model of vision.}

\paragraph{One scale: just-objectionable differences}
\label{sec:jod}
The common unit is the just-objectionable difference (JOD), introduced by P\'erez-Ortiz and Mantiuk for the analysis of pairwise comparisons~\cite{perezortiz2017practical} and used in their method for placing pairwise comparisons and ratings onto a single scale~\cite{perezortiz2020unified}: a Thurstonian scale on which a difference of one unit means that 75\% of observers choose one image over the other in a two-alternative forced choice (2AFC).
One JOD is therefore not a detection threshold.
It measures preference, a judgement of quality rather than of visibility: two clearly distinguishable images can lie at the same JOD, and near threshold preferring is noisier than detecting, so the detection thresholds of laboratory observers fall below one JOD.
In preliminary results, the detection threshold measured by Alabau-Bosque et al.~\cite{alabau2026assessing} corresponds to about 0.4 JOD when mapped through the distorted images of TID13.
UPIQ~\cite{mikhailiuk2022upiq} adopted it as the unit of a consolidated dataset of TID13, LIVE and two high-dynamic-range (HDR) sets, with the reference at zero, and the UIB brings the other datasets of tier A onto that scale (Sec.~\ref{sec:scale}).
From here on, $R$ is the perceived distortion in JOD, except in analyses within a single dataset of tier B, where it is that dataset's own score.
Note that $R$ can take negative values: on a difference scale, a distorted image preferred by observers over its reference lies below zero.
Most negative values correspond to weak distortions near threshold whose measured values scatter around zero, while a few reflect genuine visual preferences, such as a mild increase in contrast, which TID13 places at $-0.19$\,JOD.
All such values are retained in the UIB.

\paragraph{A zero at the reference} A dataset has a true zero when its scores place the undistorted reference at a known value: either because the reference was included among the scaled stimuli (TID13 and LIVE in UPIQ, RAID, PieAPP, KonFiG-IQA and CID:GD), or because the scores represent differences relative to the reference rated within the same session (CSIQ, LIVE in its original release of difference mean opinion scores (DMOS), and KADID-10k after subtracting its zero-amplitude distorted images).
Having a well-defined zero matters more than the unit, \new{because the zero is what makes a ratio meaningful~\cite{stevens1946theory}, such as the sensitivity of Sec.~\ref{sec:sensitivity}.}
Scales such as $9-\mathrm{MOS}$, where MOS is the mean opinion score, or Elo place the reference wherever the experiment happened to anchor its least distorted stimuli: with $9-\mathrm{MOS}$ the lowest level of TID13 already lies at about 4.5 of 9, \new{and a ratio to the amplitude would fall with the amplitude for that reason alone.}

\subsection{Datasets}
\label{sec:data}

\begin{table*}[t]
\centering\small
\setlength{\tabcolsep}{3.5pt}
\caption{Datasets of the UIB. Tier A: scores with a true zero at the reference across multiple distortion amplitudes, mapped onto the JOD scale of UPIQ via the scaling factor $\beta$ ($R = \beta\,s$, where $s$ is the score of the dataset, zero at the reference and growing with the distortion, Sec.~\ref{sec:scale}). Tier B: used for within-dataset orderings only. Protocols. Swiss: pairs chosen by a Swiss-system tournament. DCR and ACR: degradation and absolute category rating. MLDS: maximum-likelihood difference scaling. ppd: pixels per degree of the experiment (? = uncontrolled). All images are used as released, without resampling. $^1$ After subtracting, for each reference, the score of its zero-amplitude images. $^2$ References rated in the session. The factor $\beta$ is obtained through the rotation of RAID at equal rotation angle. $^3$ Assumed equal to TID13 (same laboratory and protocol), not documented. $^4$ Signed preference: an enhanced image can be preferred over its reference. $^5$ Proportion of ``same'' responses between the reference and the distorted image.}
\label{tab:databases}
\resizebox{\textwidth}{!}{\begin{tabular}{lcrrrllllccc}
\toprule
Dataset & Tier & Images & References & Types & Levels & Protocol & Observers & Score & Zero & ppd & $\beta$ \\
\midrule
TID13 & A & 3\,000 & 25 & 24 & 5 & pairs (Swiss) & lab+web & JOD (UPIQ) & yes & 31 & UPIQ \\
LIVE & A & 779 & 29 & 5 & 5--7 & single stimulus & lab & JOD (UPIQ) & yes & 30 & UPIQ \\
KADID-10k & A & 9\,805 & 81 & 25 & 5 & DCR & crowd & 5$-$DMOS & yes$^1$ & ? & 1.23 \\
CSIQ & A & 866 & 30 & 6 & 4--5 & multi-stimulus ordering & lab & DMOS & yes & 45 & 5.74 \\
RAID & A & 864 & 24 & 4 & 9 & MLDS quadruples & lab & MLDS $\psi/\sigma$ & yes & 63 & 0.85 \\
PieAPP (test) & A & 600 & 40 & 31 & 1--3 & pairs vs reference & crowd & Bradley--Terry & yes & ? & 0.73 \\
KonFiG-IQA & A & 1\,140 & 10 & 8 & 12--30 & boosted triplets & crowd & JND (Thurstone) & yes & ? & 0.99 \\
CID:GD & A & 392 & 49 & 4 & 2 & single stimulus (ACR) & lab & z-score & yes$^2$ & ? & 0.76 \\
TID08 & B & 1\,700 & 25 & 17 & 4 & pairs (Swiss) & lab+web & 9$-$MOS & no & 31$^3$ & -- \\
PIPAL & B & 23\,200 & 200 & 7 & 10--27 & pairs (Elo) & crowd & Elo & no & ? & -- \\
CID:IQ 50\,cm & B & 690 & 23 & 6 & 5 & categories & lab & MOS & no & 32 & -- \\
CID:IQ 100\,cm & B & 690 & 23 & 6 & 5 & categories & lab & MOS & no & 63 & -- \\
CIFAR-30 & B & 300 & 30 & 1 & 1 & quadruples & lab & wins (5 obs.) & no & ? & -- \\
CCEID & B & 104 & 26 & 4 & 1 & pairs & lab & z-score (signed) & no$^4$ & ? & -- \\
BAPPS 2AFC & B & 187\,744 & -- & 7 & -- & 2AFC triplets & crowd & fraction & no & ? & -- \\
BAPPS JND & B & 9\,600 & -- & 2 & -- & same/different & crowd & fraction & no$^5$ & ? & -- \\
\bottomrule
\end{tabular}}
\end{table*}

\begin{figure}[t]
\centering
\includegraphics[width=\linewidth]{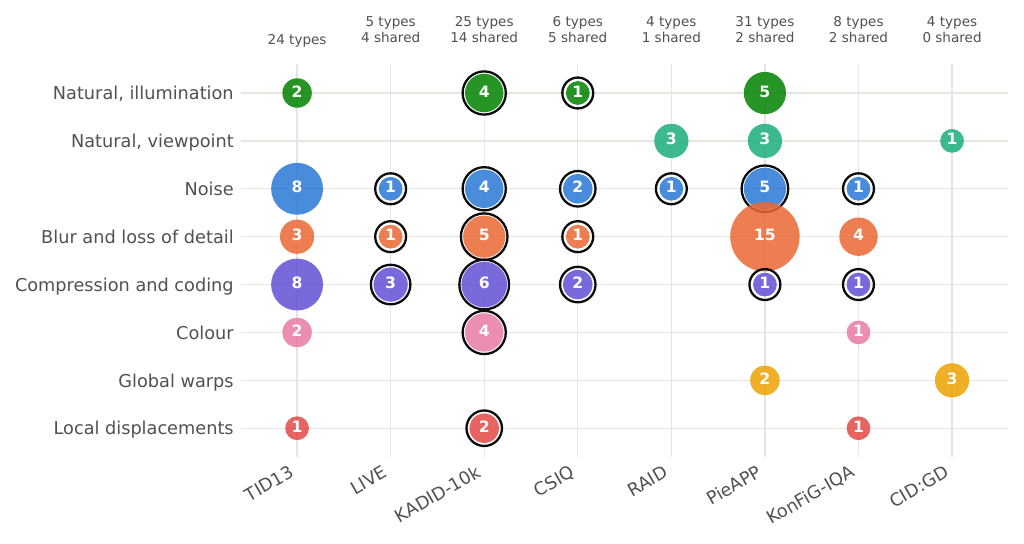}
\caption{Distortion types of each dataset of tier A, grouped into families.
The number is how many types of the family the dataset holds, and the ring marks the families with types shared with TID13, which fix the factor $\beta$ (Fig.~\ref{fig:anchors}).
Above: the total of types and of shared types of each dataset.}
\label{fig:types_db}
\end{figure}

We use fourteen datasets, sixteen sets when CID:IQ at its two viewing distances and the two tasks of BAPPS are counted separately.
Table~\ref{tab:databases} gives their size, protocol and score, and Fig.~\ref{fig:types_db} the distortion types of tier A, grouped into families.
All are 8-bit images shown on standard displays.
The HDR parts of UPIQ and the HDR quality datasets are excluded, because their stimuli are defined in absolute luminance and require a model of the display.
DiffIQA~\cite{chen2025afine}, built to train A-FINE, is not used either, because its observers are asked a different question: which of two images has the better quality, not how visible the difference from the reference is.
TID13~\cite{ponomarenko2015image} and LIVE~\cite{sheikh2006statistical} are used on the scale of UPIQ~\cite{mikhailiuk2022upiq} (Sec.~\ref{sec:jod}).
KADID-10k~\cite{lin2019kadid}, crowdsourced, uses $5-\mathrm{DMOS}$ minus, for each reference, the mean of that score over its four distorted images with zero amplitude (the weakest level of Gaussian blur, motion blur and a saturation change, and the null mean shift), whose pixels are identical to the reference.
These 320 distorted images are then excluded ($10\,125 - 320 = 9\,805$), and the one reference without them takes the mean of all 320.
CSIQ~\cite{larson2010most} uses its DMOS.
RAID~\cite{dauden2026raid} shows the Kodak references of TID13 at the same pixel scale behind a circular aperture, and its scores are the maximum-likelihood difference scaling (MLDS) scale~\cite{knoblauch2008mlds} in units of decision noise, refitted from the raw judgements.
PieAPP~\cite{prashnani2018pieapp} (test set) uses its Bradley--Terry scores as released, relative to the reference (zero at the reference, larger for larger distortions).
KonFiG-IQA~\cite{men2021subjective} (7 types at 12 levels designed 0.25 just-noticeable differences (JND) apart, and motion blur at 30 levels 0.1\,JND apart) releases raw triplet judgements, from which we rebuilt its plain Thurstonian scale in JND units, anchored at the source (\ref{app:databases}).
CID:GD~\cite{pedersen2021cidgd} (seam carving, lens distortion and rotation of 49 references, 23 of which are the CID:IQ references) gives z-scores per scene of single-stimulus ratings that include the references (larger is better), from which we use $s = z_{\mathrm{reference}} - z_{\mathrm{image}}$, and its authors have made it public on Zenodo\footnote{\url{https://doi.org/10.5281/zenodo.23878890}}.
TID08~\cite{ponomarenko2009tid2008}, PIPAL~\cite{jinjin2020pipal}, CID:IQ~\cite{liu2014cidiq} (the same distorted images seen at 50 and 100\,cm), CCEID~\cite{amirshahi2019cceid} (contrast enhancement), CIFAR-30 (30 CIFAR-10 images~\cite{krizhevsky2009learning} with noise of one RMSE~\cite{hepburn2026disentangling}) and BAPPS~\cite{zhang2018unreasonable} (64$\times$64 patches, 2AFC triplets and same/different judgements) complete the list.

\begin{figure}[t]
\centering
\includegraphics[width=\linewidth]{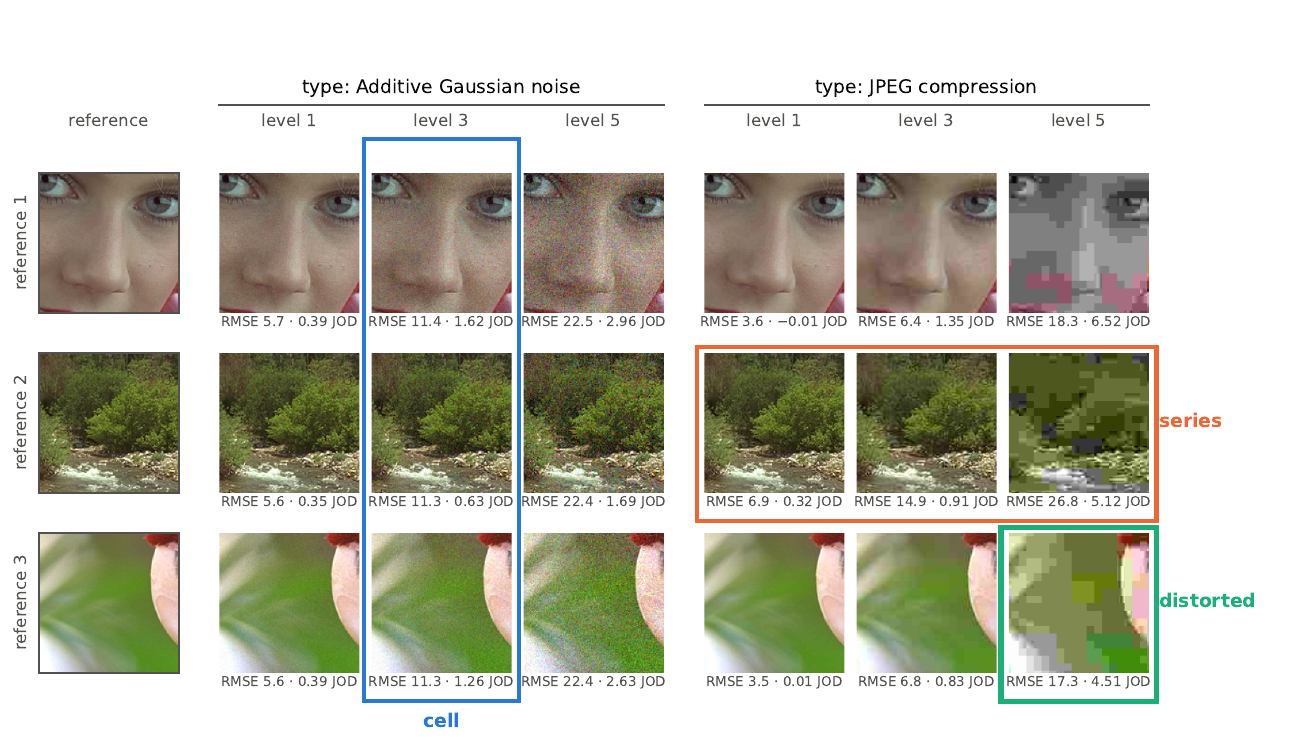}
\caption{The vocabulary of the paper on three references and two types of TID13 (central crops). A \emph{reference}
is the undistorted image. A \emph{distorted image} (green) is one distorted stimulus, with its amplitude (RMSE, 8-bit units)
and its perceived distortion $R$ (JOD, zero at the reference). A \emph{type} has several \emph{levels}. A \emph{cell}
(blue) is one type at one level, over references. A \emph{series} (orange) is the levels of one type on one reference.}
\label{fig:vocabulary}
\end{figure}

Figure~\ref{fig:vocabulary} illustrates the terms. The \emph{reference} is the undistorted
image and a \emph{distorted image} each distorted stimulus.
A \emph{type} is a kind of distortion (JPEG, Gaussian noise, rotation\dots) and a \emph{level} one of its amplitudes in
a dataset, a \emph{cell} is one type at one level, and a \emph{series} the levels of one type on one reference.
In the UIB the levels of the datasets that share a type are merged on the common scale (Sec.~\ref{sec:scale}), so that
a cell can hold distorted images of several datasets, and the part of a cell that belongs to one dataset is a
\emph{micro-cell}.
Within one dataset the two are the same.
Types that are the same in several datasets (additive Gaussian noise, JPEG2000, Gaussian blur, a shift of the
mean\dots) are mapped to one \emph{canonical type}, named as in TID13.
Fourteen canonical types appear in at least two of the datasets with a zero.
The amplitude of a change is its RMSE (Sec.~\ref{sec:response}), computed on the released pixels.

\subsection{Metrics and statistics}
\label{sec:metricsmethods}
To see how far current models are from the human data we evaluate 21 full-reference quality metrics that cover the main families: error-based, structural and gradient-based, information-theoretic, models of early vision and deep features (Table~\ref{tab:metrics}).
The table also gives which of them were trained or tuned on human data of the UIB (Sec.~\ref{sec:contamination}).

\begin{table}[!t]
\centering\scriptsize
\caption{The 21 full-reference metrics of the benchmark. Family: error-based (Error), structural and gradient-based (Structure), information-theoretic (Information), models of early vision (Vision) and deep features (Deep). Fitted on: the data behind their parameters. Flagged on: datasets of the UIB on which their results carry a star in every table and that they leave out when evaluated on the distorted images they did not see. The combinations trained in Sec.~\ref{sec:training} use the training split of tier A. Training on one split of an experiment counts as training on that dataset, for PieAPP and BAPPS 2AFC alike, because the other split shares its protocol, distortions and observers.}
\label{tab:metrics}
\begin{tabular}{@{}ll>{\raggedright\arraybackslash}p{0.33\linewidth}>{\raggedright\arraybackslash}p{0.3\linewidth}@{}}
\toprule
Metric & Family & Fitted on & Flagged on \\
\midrule
PSNR & Error & -- & -- \\
\midrule
SSIM~\cite{wang2004image} & Structure & -- & -- \\
MS-SSIM~\cite{wang2003multiscale} &  & -- & -- \\
CW-SSIM~\cite{sampat2009complex} &  & -- & -- \\
FSIM~\cite{zhang2011fsim} &  & 8 references of TID08 & TID08, TID13 \\
GMSD~\cite{xue2014gradient} &  & one constant, on LIVE, CSIQ, TID08 & TID08, TID13, LIVE, CSIQ \\
VSI~\cite{zhang2014vsi} &  & 8 references of TID08 & TID08, TID13 \\
\midrule
VIF~\cite{sheikh2006image} & Information & -- & -- \\
\midrule
NLPD (2016)~\cite{laparra2016perceptual} & Vision & natural images, no human data & -- \\
NLPD (2017)~\cite{laparra2017perceptually} &  & TID08 (stimuli of TID13) & TID08, TID13 \\
PerceptNet~\cite{hepburn2020perceptnet} &  & TID08 (stimuli of TID13) & TID08, TID13 \\
PerceptNet (bio)~\cite{hepburn2020perceptnet} &  & psychophysics & -- \\
ColorVideoVDP~\cite{mantiuk2024colorvideovdp} &  & UPIQ (TID13, LIVE), XR-DAVID & TID13, LIVE \\
MAD~\cite{larson2010most} &  & A57 (not in the UIB) & -- \\
\midrule
LPIPS~\cite{zhang2018unreasonable} & Deep & BAPPS 2AFC (training set) & BAPPS 2AFC \\
LPIPS-VGG~\cite{zhang2018unreasonable} &  & BAPPS 2AFC (training set) & BAPPS 2AFC \\
ST-LPIPS~\cite{ghildyal2022shift} &  & BAPPS 2AFC (training set) & BAPPS 2AFC \\
DISTS~\cite{ding2022image} &  & KADID-10k & KADID-10k \\
PieAPP (metric)~\cite{prashnani2018pieapp} &  & PieAPP (training split) & PieAPP \\
TOPIQ-FR~\cite{chen2024topiq} &  & KADID-10k & KADID-10k \\
A-FINE~\cite{chen2025afine} &  & TID13, KADID-10k, PIPAL, DiffIQA & TID13, TID08, KADID-10k, PIPAL \\
\bottomrule
\end{tabular}
\end{table}

Three come in two versions: NLPD fitted on undistorted natural images (2016) and fitted to TID08 on luminance (2017), which needs a display (that of ColorVideoVDP, sRGB with a 200\,cd/m$^2$ peak), LPIPS with AlexNet and VGG, and PerceptNet trained on TID08 and with parameters fixed from psychophysics (bio).
With a peak of 100 or 400\,cd/m$^2$, the correlations of NLPD (2017) change by at most 0.02.
ColorVideoVDP receives the display geometry of each experiment, and A-FINE sees the pair centre-cropped to a multiple of 32 pixels.
The UIB and its evaluation code are released so that other IQA metrics can be tested.
All but PerceptNet, NLPD (2017) and ColorVideoVDP are the implementations of the library pyiqa~\cite{chen2022pyiqa}, which we name because implementations differ (Sec.~\ref{sec:recommendations}).
Correlations are Spearman or Pearson on the raw scores, without the logistic fit customary in quality assessment (Sec.~\ref{sec:recommendations}).
Global correlations are also given with the same weight for every distortion type (weighted Spearman), so that the types
with many distorted images do not dominate (Sec.~\ref{sec:weights}).
Two metrics are compared by a paired bootstrap of the difference of their correlations over references (one-sided, Holm correction over the metrics, $\alpha=0.05$).
The \emph{best group} consists of the metrics not significantly worse than the best.

\subsection{Sensitivity}
\label{sec:sensitivity}
Sensitivity is classically defined as the inverse of a detection threshold, the smallest change that can be detected.
Above threshold, we use its natural extension: the perceived change per unit of physical change.
\new{With the response $R$ and the amplitude of Sec.~\ref{sec:response}, sensitivity} is $S = R/\mathrm{RMSE}$, expressed in JODs per unit of RMSE: it is high when a change is very visible relative to its energy, and low when the visual system discounts it.

Two observations show why this ratio is a useful way to read a quality dataset.
First, distortion amplitude alone goes a long way: PSNR (peak signal-to-noise ratio), which measures nothing else, orders the pooled distorted images of the benchmark with $\rho = 0.57$ (Sec.~\ref{sec:benchmark}).
Consequently, much of what a global correlation rewards is the size of the change rather than its visibility.
\new{Second, within one distortion type and level the amplitude varies much less than across the benchmark (a coefficient of variation of the RMSE of 0.27 within a cell, median over cells, against 0.86 over all the distorted images of tier A).
Ordering the distorted images of a cell by $R$ or by $S$ is therefore similar (Spearman 0.67, median over types of the median over the cells of each type), and what remains is mostly how sensitive each distorted image is.
The results of the paper are given for the response $R$, as usual in IQA, and the main ones are repeated for the sensitivity $S$ in the supplementary material.}
Figure~\ref{fig:sens_rmse_uib} plots every distorted image of the benchmark by RMSE (normalised to $[0, 1]$), response $R$ and sensitivity $S$.
This ratio is meaningful only if the response has a true zero at the reference and the datasets share a common unit, the two requirements that the common scale of Sec.~\ref{sec:scale} must meet.

\begin{figure*}[!tp]
\centering
\includegraphics[width=\linewidth]{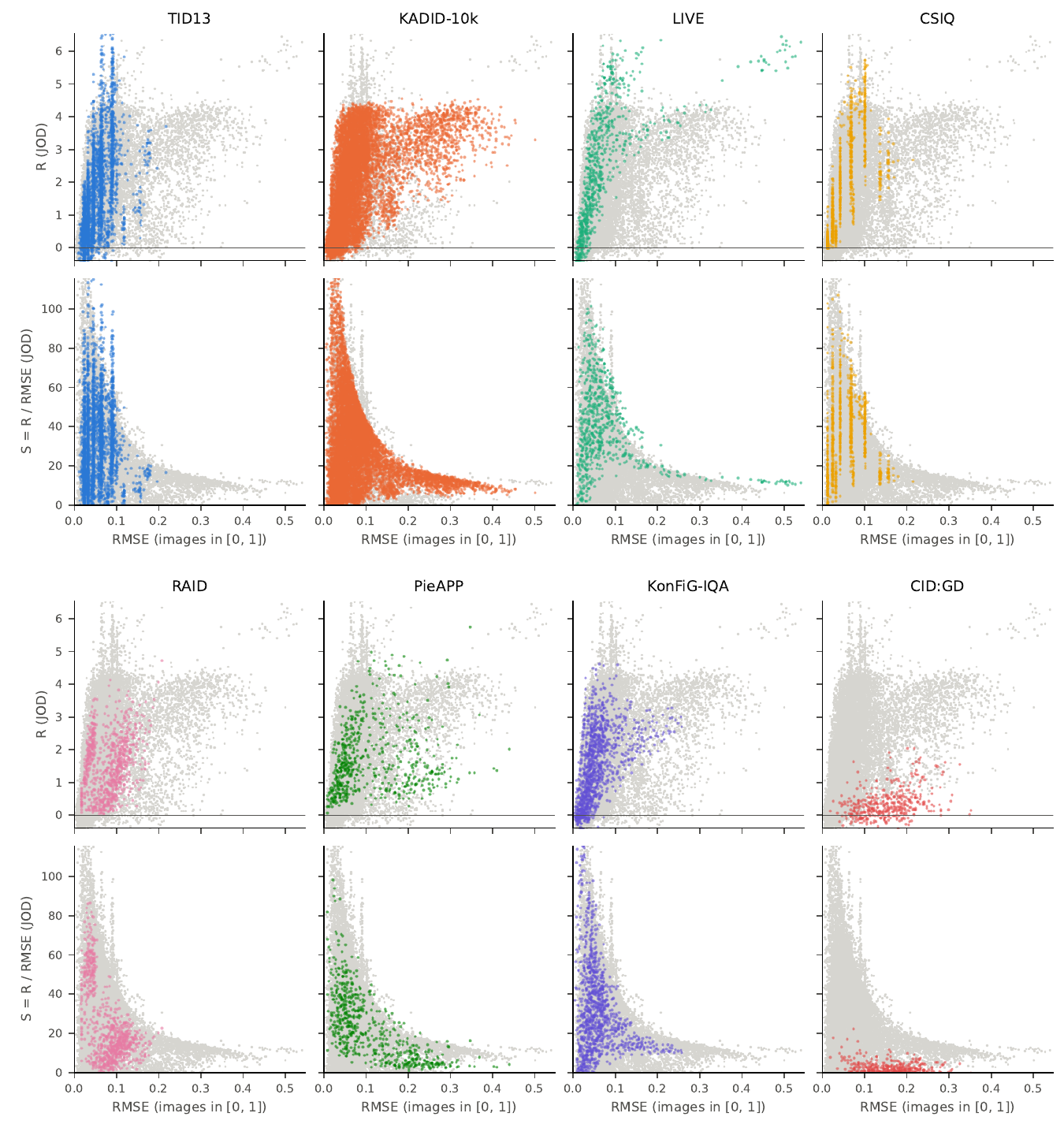}
\caption{Tier A of the UIB (17\,446 distorted images, eight datasets) on the common scale, against the RMSE of the released distorted images, normalised to $[0, 1]$ (linear axes), so $S$ is 255 times its value with the RMSE in 8-bit units.
Each dataset is shown in colour over all the distorted images (grey).
For each dataset, above: the perceived distortion $R$ in JOD, zero at the reference.
Below: the sensitivity $S = R/\mathrm{RMSE}$.
The most extreme 0.5\% of the points fall outside the axes.}
\label{fig:sens_rmse_uib}
\end{figure*}

\section{Design of the UIB}
\label{sec:design}
This section builds the benchmark: the scale on which the datasets are pooled, and the levels and cells that this scale
makes possible.

\subsection{A common scale}
\label{sec:scale}
Each dataset reports its scores in its own units and with its own origin: mean opinion scores on a scale of 1 to 9 or
1 to 5, differences with the reference, Thurstonian scales, Bradley--Terry or Elo scores.
To pool them, every score must be expressed as the same quantity, a perceived distortion with the reference at zero and
a common unit.
We do it in two steps: we keep apart the datasets that can only be trusted as orderings (two tiers), and convert the others to the JOD scale of UPIQ with one factor per dataset (one unit), without new experiments and with the distorted images and their RMSE as released.

\paragraph{Two tiers}
\label{sec:levels}
Tier A contains the datasets whose response has a zero at the reference and several amplitudes per reference (Table~\ref{tab:databases}, 17\,446 distorted images).
They are put on one scale and can be pooled.
Tier B contains the datasets whose responses can only be trusted as orderings within the dataset, because the reference was not rated, the scores have no zero or are signed preferences, or there is a single amplitude (Table~\ref{tab:databases}).
For CID:IQ the zero that its scores imply would leave about half of its responses negative.
The datasets of tier B are never pooled.

\begin{figure}[t]
\centering
\includegraphics[width=\linewidth]{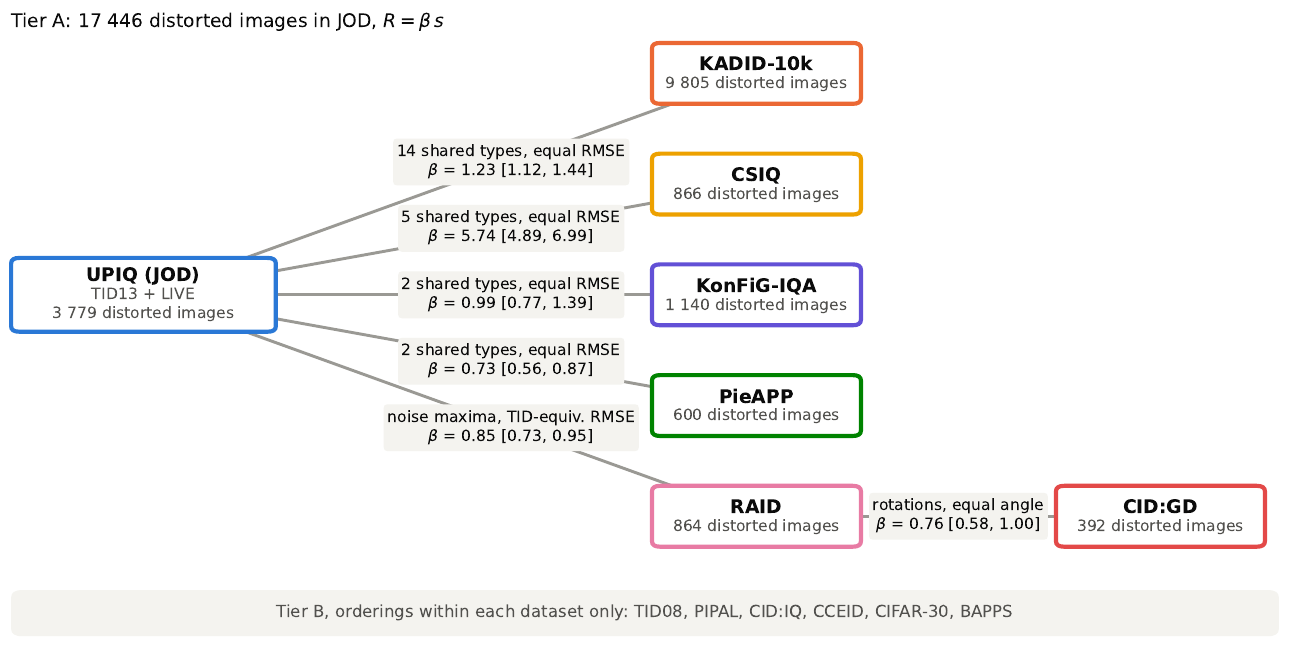}
\caption{How tier A reaches one scale. TID13 and LIVE are already in JOD in UPIQ. Every other dataset is converted by one factor, $R = \beta\,s$, fitted on what it shares with TID13 (95\% interval resampling references, for CID:GD combined with that of RAID): distortion types at equal RMSE, the strongest Gaussian noise of both at the TID-equivalent RMSE (RAID), or the rotations of RAID at equal angle (CID:GD).}
\label{fig:anchors}
\end{figure}

\paragraph{One unit} Tier A takes the JOD scale of UPIQ (Sec.~\ref{sec:jod}) as its anchor, and the 3\,779 distorted images of TID13 and LIVE keep their UPIQ values.
For the other six datasets of tier A the zero is already shared and only the unit differs, so one factor per dataset converts its released score $s$ into JOD, $R = \beta\,s$ (Fig.~\ref{fig:anchors}).
We fit $\beta$ on the distortion types that the dataset shares with TID13: at the same RMSE the two should give the same response to the same type, and $\beta$ is the median ratio over the shared types and amplitudes (Table~\ref{tab:databases}).
The factor is well determined for KADID-10k and CSIQ, which share 14 and five types with TID13, and less so for PieAPP and KonFiG-IQA, which share two (Fig.~\ref{fig:anchors} gives each factor with its 95\% interval resampling references).

RAID and CID:GD need another anchor, because for them equal RMSE does not mean equal amplitude.
RAID's strongest noise was chosen to look like the strongest noise of TID13~\cite{dauden2026raid}, but RAID was seen at twice the pixels per degree and that noise has about half the RMSE (11.9 against 22.4).
We therefore compare RAID with TID13 at the RMSE rescaled by the ratio of the two maxima, 1.89 (the \emph{TID-equivalent RMSE}), which only decides which distorted images are compared when fitting $\beta$ (at equal RMSE, $\beta$ would be 0.365 instead of 0.85).
CID:GD shares no type with TID13, and its rotations are aligned with those of RAID at equal angle, because the RMSE of a rotation reflects the size and content of the image more than the amplitude of the change.

Two checks suggest that the alignment is right in the ordering and within about 25\% in the unit.
KonFiG-IQA calls its unit a JND, but it is the Thurstonian unit of its quality triplets, defined at 75\% preference like the JOD, not a detection threshold (Sec.~\ref{sec:jod}), and its fitted factor is 0.99.
LIVE, aligned to TID13 by the same procedure as if UPIQ did not exist, orders its distorted images exactly as UPIQ does ($r = 0.99$), with a unit 25\% smaller than UPIQ's own conversion.
A single factor assumes that the score of a dataset is proportional to the JOD over its whole range, which a bounded rating scale could break at high amplitudes.
We tested it by fitting $\beta$ separately at the lowest and the highest RMSE that each dataset shares with TID13.
In KADID-10k, a rating scale, $\beta$ changes by 7\% across that range (1.29 and 1.20, 14 types), so its scale does not saturate where the two overlap, and in CSIQ it falls by 27\%.
The largest change is in PieAPP (+49\%), and KonFiG-IQA rises by 27\%, both scaled from comparisons and fitted on two types each.
Beyond the overlap, the top of the scale of KADID-10k (4.4\,JOD at most) may compress its strongest distortions, which one factor cannot correct, and their $S$ would then be underestimated.

\begin{figure}[t]
\centering
\includegraphics[width=\linewidth]{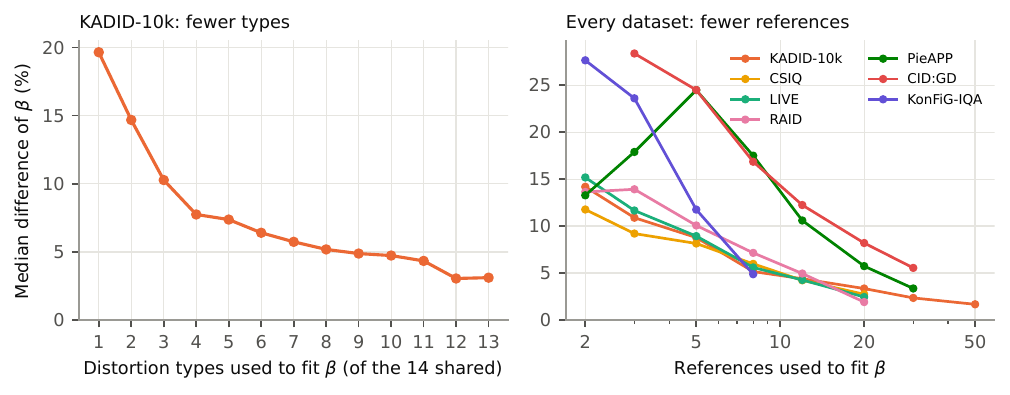}
\caption{Difference between the factor $\beta$ fitted with fewer anchors and its value with all of them (median over random subsets of the anchors).
Left: KADID-10k with fewer of the 14 types it shares with TID13.
Right: every dataset with fewer references.}
\label{fig:anchor_count}
\end{figure}

\paragraph{How many anchors} The factor of a dataset is fitted on what it shares with TID13, so it matters how much must be shared.
MOSAIQ finds that 25--35 anchor images per dataset are enough for its mappings~\cite{yang2026mosaiq}.
Our anchors are distortion types more than distorted images, and we refitted every factor on many random subsets with fewer types or fewer references (Fig.~\ref{fig:anchor_count}).
For each number of anchors we report how much the refitted factor differs from the one fitted with all of them, as the median over subsets.
The number of types matters most: fitted on a single one of the 14 types that KADID-10k shares with TID13, the factor typically differs by 20\% from the one fitted with all, and with eight by 5\%.
RAID is fitted on a single type, and CID:GD inherits that link and adds its own, through the rotation of RAID, so its unit carries about $\sqrt{2}\times 20\% \approx 30\%$ of uncertainty from the choice of types, beyond its interval in Fig.~\ref{fig:anchors}.
The number of references matters less: fitted on 20 references, it differs by at most 8\% (CID:GD) and by 2--3\% in most datasets.
However, more anchors do not make the types agree.
The response to a type left out of the fit is predicted with an error of 0.12--0.37 in $\log R$, the largest in KADID-10k and LIVE, however many types enter the fit.
That error is the disagreement between experiments of Sec.~\ref{sec:labs}.

\paragraph{Levels and cells of the UIB} Each experiment defines its own levels, but on the common scale a level is an
amplitude, and the levels of different datasets can be merged.
For every type shared by several datasets we order the levels of all of them by the median RMSE of their distorted images (RAID at its TID-equivalent RMSE), merge the levels of different datasets that have the same amplitude (within a factor of 1.2) and keep the others as intermediate levels.
Within a level the RMSE varies by a factor of about 2 between references, except in TID13 and CSIQ, which fix it, so the median places the level and not each distorted image.
Two levels of one dataset are never merged, so two datasets with five levels each give between five and ten.
The merged levels define the cells and micro-cells of Sec.~\ref{sec:data}: the 529 micro-cells of tier A form 430 cells, and 68 of them hold distorted images of two or more datasets (6\,794 images, 39\%
of tier A).

Merging makes sense if a cell behaves as one condition, and three checks say that it does.
In the 68 cells with several datasets, a median of 85\% of the variance of the response is between the distorted images of the
cell and 15\% between its datasets.
The datasets of a cell differ in their mean response by a median factor of 1.29, which is the disagreement between
experiments of Sec.~\ref{sec:labs} plus the tolerance of the merge, and less than the step between two adjacent levels
of one dataset (1.38).
And the metrics order the distorted images of a cell as they order those of a micro-cell (median Spearman of 0.41 against 0.40 for
DISTS, 0.39 for LPIPS in both, 0.11 for PSNR in both).

Figure~\ref{fig:sens_rmse_uib} gives an overview of tier A on the common scale, every distorted image placed by its RMSE,
its response and its sensitivity, one dataset per column.
Each dataset covers its own part of the plane.
KADID-10k fills most of it, TID13 and CSIQ sample a few fixed amplitudes (the vertical bands), and PieAPP and CID:GD
reach large RMSE with small responses.

\paragraph{Adding a dataset} Tier A is built by a procedure, and any dataset that meets its conditions can join it
without new experiments. The UIB is meant to grow in this way.
\begin{enumerate}[label=\arabic*.]
\item \textbf{A zero at the reference.} The reference must be one of the scaled stimuli, or the scores must be
differences with the reference rated in the same session. The zero that the scores imply is then checked: if it leaves
a large part of the responses negative, as for CID:IQ, the dataset goes to tier B.
\item \textbf{Several amplitudes per reference}, so that the response grows from the zero along each type.
\item \textbf{An anchor for the unit.} The factor $\beta$ is fitted on the distortion types shared with TID13 at the same
RMSE, at an equivalent amplitude when equal RMSE does not mean equal amplitude (RAID), or through another dataset of
tier A (CID:GD through RAID), and reported with its interval resampling references.
\item \textbf{A standard error per distorted image}, released, recomputed from the raw judgements, or imputed and
marked as imputed (Sec.~\ref{sec:noise}).
\item \textbf{The viewing geometry} of the experiment in pixels per degree, or a mark when it was not controlled.
\item \textbf{Its levels merged into the cells} with the same tolerance, checking that the merged cells still behave as
one condition.
\item \textbf{Its references assigned to the splits} by the same hash, so that a reference already in the UIB keeps
its side, and the metrics trained on it flagged.
\end{enumerate}
A dataset without a zero or with a single amplitude can still join tier B, as orderings within itself.

\section{Noise, ceilings and viewing geometry}
\label{sec:limits}
A benchmark is only as good as what its data allow. This section estimates the measurement error of every distorted image of the
UIB and how far two experiments that measured the same thing agree, and from both derives the ceilings that the UIB sets
for any model (Table~\ref{tab:human}). It ends with the viewing geometry, which the experiments did not share.

\subsection{Measurement noise}
\label{sec:noise}
Every score of a dataset is an estimate from a limited number of judgements, so it carries a measurement error.
We estimate a standard error for every distorted image, which bounds how well any model can correlate with the human scores in
a group of distorted images (Sec.~\ref{sec:ceilings}).
How the standard error is obtained depends on what each dataset releases, and the datasets fall into three groups.
All standard errors are expressed in JOD, multiplied by the factor $\beta$ of their dataset.

\paragraph{Standard errors provided with the dataset} TID13 is used on the JOD scale of UPIQ, which releases a standard
deviation of the JOD of each distorted image, and we take it as its standard error.
KADID-10k releases the variance of the 30 ratings of each distorted image, and the standard error is the square root of that
variance divided by 30, which assumes that the ratings are independent.
Subtracting the zero of each reference (a mean of four distorted images) adds variance that this standard error omits.
Including it would raise the median standard error by 8\% and leave the noise ceiling of KADID-10k at 0.99.
LIVE releases a standard deviation with its realigned DMOS whose meaning is not documented (\ref{app:databases}).
We read it as a standard error, the conservative reading, since as a spread over its observers it would give an error
about five times smaller, and convert it to JOD with the local slope of UPIQ's JOD on the DMOS (0.066).

\paragraph{Standard errors recomputed from the raw judgements} RAID releases its raw quadruple judgements.
We refit its MLDS scale on bootstrap samples of them, and the spread of the refitted scale is the standard error.
It includes the error of the decision noise $\sigma$, which scales a whole curve at once, so the errors of the levels
of one series are correlated (Sec.~\ref{sec:labs}).

\paragraph{Standard errors imputed} CSIQ, PieAPP, KonFiG-IQA and CID:GD do not provide one.
We impute it as $\kappa\,\mathrm{sd}(R)$, a fixed fraction of the spread of the responses of the dataset, with $\kappa
= 0.13$ the median of $\mathrm{se}/\mathrm{sd}(R)$ over the four datasets with an error (0.12 in TID13, 0.15 in
KADID-10k, 0.09 in LIVE and 0.26 in RAID).
This assumes that these datasets are as noisy, relative to their range, as the others: it is an assumption, not a
measurement, and their ceilings are marked with $\dagger$.
This assumption is coarse in two respects.
First, in the datasets that report standard errors, $\mathrm{se}/\mathrm{sd}(R)$ grows with $R$ (from 0.12 to 0.14 across the quartiles of $R$ in TID13, and from 0.16 to 0.41 in RAID), so a constant error overestimates the noise of small responses, near threshold, and underestimates that of large ones.
Second, $\kappa$ is estimated from datasets with 24--30 observers per score, so applying it to a dataset with fewer observers implies a lower inter-observer variability (Sec.~\ref{sec:ceilings}).
Fitting an error model that depends on $R$ across datasets is left for a future release of the UIB.

\begingroup\changecolor
\paragraph{Noise of the sensitivity} The RMSE is computed on the pixels and carries no noise, so the sensitivity $S = R/\mathrm{RMSE}$ of a distorted image carries the noise of its response divided by its RMSE.
Relative to the spread of $S$ this noise is about as large as relative to the spread of $R$, and the noise ceilings of the sensitivity stay close to those of the response (Sec.~S2 of the supplementary material).
\endgroup

\subsection{Experiments disagree beyond their noise}
\label{sec:labs}
Two experiments that measure the same thing do not agree as well as their noise predicts, and how much they disagree
depends on what is compared.
Several datasets measure the same thing: the same distorted images (TID08 and TID13), the same references with the same type
at different amplitudes (19 Kodak references in TID13, LIVE and RAID, five more in TID13 and RAID), or the same
type on different references (14 canonical types in two to six datasets).
Each such anchor isolates one part of the disagreement.
We compare the sensitivity of two datasets to a type at the same RMSE, and their image factors on the same reference
and type, and subtract from the variance of the differences what noise and the sampling of references explain.

\paragraph{The same distorted images, one protocol} Within one protocol the noise explains the replication.
TID08 and TID13 come from the same laboratory and protocol, with different sessions and observers, and 1\,599 of the
1\,700 distorted images of TID08 are pixel-identical to images of TID13.
They agree closely over all distorted images ($r = 0.975$).
Within one type and level the raw agreement drops to 0.53, but most of the difference (78\%) is a constant per
reference, a property of TID08, which did not rate the reference and scaled the distorted images of each reference
separately.
Once it is removed, the two experiments agree within a cell as well as their noise allows (0.85, against 0.86
predicted).

\begin{figure}[t]
\centering
\includegraphics[width=\linewidth]{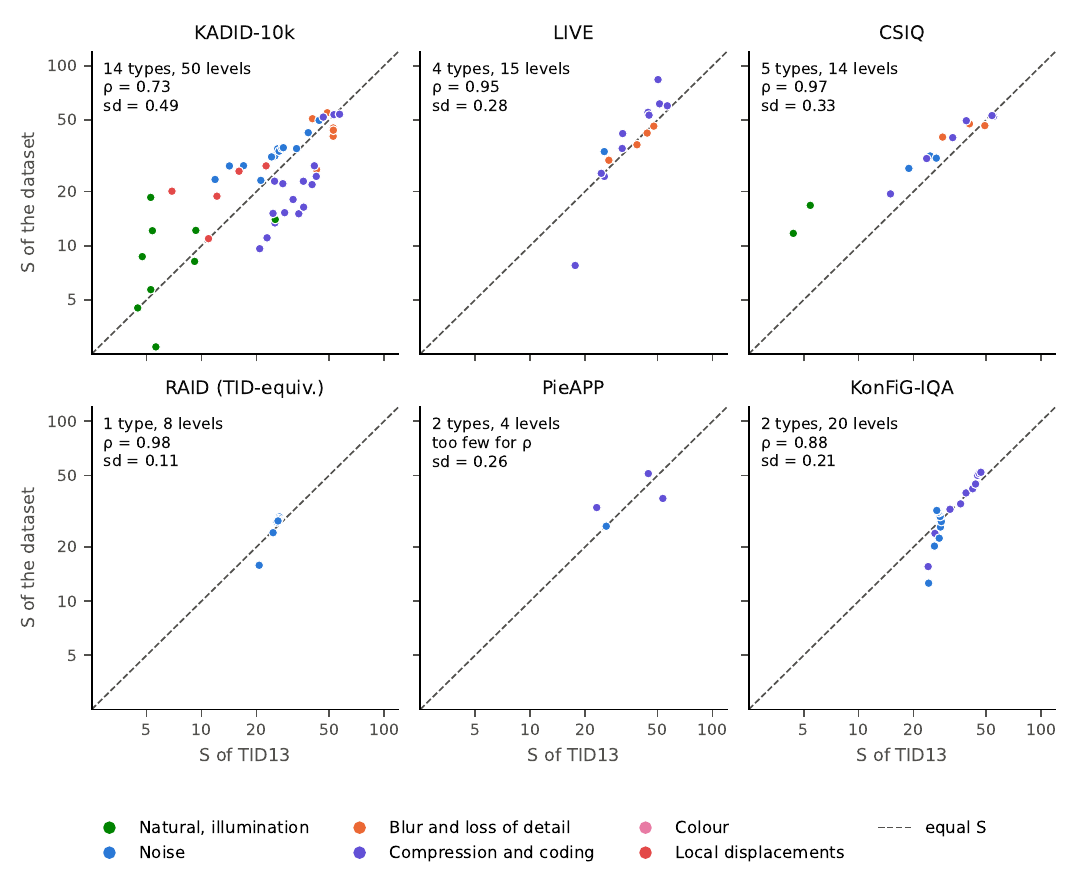}
\caption{Sensitivity of every dataset of tier A against that of TID13 on the canonical types they share, one point per level: $S = R/\mathrm{RMSE}$ in JOD on the common scale (geometric mean over references, distorted images with $R > 0$), with TID13 interpolated between its levels at the RMSE of the level.
RAID at its TID-equivalent RMSE (Sec.~\ref{sec:scale}). CID:GD is not shown because it shares no type with TID13.}
\label{fig:types}
\end{figure}

\paragraph{The same types, different experiments} Different experiments agree on which types are the most visible,
but not on how visible they are.
The ordering of the types replicates: against TID13 it agrees with $\rho = 0.73$ for KADID-10k (14 types), 0.80 for
LIVE and 1.00 for CSIQ, and between the other pairs it stays between 0.70 and 0.80.
Their level does not: after the scale factors, the sensitivity of a dataset to a type differs from that of the other
datasets by about 20\% (a standard deviation of 0.19 in $\log S$), beyond noise and the sampling of references, and no
factor per dataset, nor a monotonic mapping, removes it.
The 0.19 is the standard deviation, in natural logarithms, of each dataset around the type mean, after subtracting the sampling variance of that mean, which contains the measurement noise and the choice of references.
It is therefore smaller than the raw differences relative to TID13 in Fig.~\ref{fig:types}, which also include the noise, the sampling of the references and a factor $\sqrt{2}$ for the difference between two datasets.
Each experiment has its own sensitivity to each type.
Figure~\ref{fig:types} compares every dataset with TID13, level by level, at the same type and RMSE.
The points follow the diagonal, so on the common scale the datasets agree on the sensitivity to a type and amplitude
and not only on the ordering, but around it each dataset scatters by its own amount.
KADID-10k scatters most (a standard deviation of 0.49 in $\log S$), with compression less visible than in TID13 at most
levels.
RAID and KonFiG-IQA scatter least, partly by construction, since their scale factors were fitted on the same few types.

\paragraph{The same references, different experiments} On the same reference, two experiments disagree two to
three times more than two sessions of one experiment.
They order the references for Gaussian noise with $\rho = 0.42$--$0.61$ across the three pairs of TID13, LIVE and
RAID, and for blur, JPEG and JPEG2000 with 0.71--0.79 between TID13 and LIVE (0.78--0.86 corrected for noise).
What one experiment sees in a reference and the other does not has a standard deviation of 0.10--0.18 in $\log R$,
against 0.05 between the two sessions of TID08 and TID13.
The pairs with RAID are the least certain: the error of its decision noise scales all the levels of a curve at once, which makes
its image factors noisier than the errors per level suggest, and it was seen at twice the angular resolution, so part
of its disagreement may come from the angular size (Sec.~\ref{sec:geometry}).
That two subjective tests of the same stimuli differ by a gain and a shift even with the same method is known from video
quality~\cite{pinson2003comparing}, and in TID13 the observers of Ukraine, in the laboratory, and those of four other countries, mostly over the Internet, agree with a Spearman correlation of 0.955 against 0.989
expected from noise~\cite{ponomarenko2015image}, although across experiments the ordering is usually called
repeatable~\cite{pinson2012influence}, also across displays~\cite{youn2018perceptual}.
Across 88 pairs of laboratories that ran the same rating test, opposite orderings of significantly different stimuli
are rare but measurable, and their rate exposes differences of method, environment or
observers~\cite{pinson2023precision}, and near the threshold the protocol itself changes the scores across
laboratories~\cite{testolina2023performance}.
What is new here is the size of the disagreement once the noise is removed, separately for a type, a reference and a
distorted image.

\subsection{Ceilings}
\label{sec:ceilings}
A ceiling is the highest correlation that a model can reach with the human scores of a group of distorted images, given what
the data themselves leave unexplained.
It answers a question, and different questions give different ceilings: how well a model can follow the mean score of
one experiment, limited by its measurement noise, how well it can follow a repetition of the experiment elsewhere,
limited also by the disagreement between experiments, and how well a single human would do.
We give the three, for the same groups as the correlations of the benchmark (globally, within a type and within a type
and level), and leave it to each reader to choose the one that matches what a model is meant to do.
\ref{app:ceilings} gives the three for every distortion type, and Table~S1 of the supplementary material for every cell.

\paragraph{Against measurement noise} The noise bounds the correlation of any model with the mean score of an
experiment.
For a group of distorted images the reliability is $1-\overline{\mathrm{se}^2}/\mathrm{var}(R)$, the share of the variance of $R$
that is not noise, and no model can correlate with $R$ above $r_{\max} = \sqrt{\text{reliability}}$.
Over a whole dataset, or within a type, the noise is small next to the differences between distortions and levels,
and the ceiling is close to one (0.95--1.00, Table~\ref{tab:ceilings}).
Within one type and level, where the distorted images differ only through their content, it is not: the ceiling falls to 0.91 in
TID13, 0.88 in KADID-10k and 0.70 in RAID, where the best metric reaches 0.59, 0.79 (TOPIQ-FR, trained on KADID-10k)
and 0.23.
Such ceilings are standard for models of neural responses~\cite{lagecastellanos2019methods}.
In quality assessment they are seldom reported below the level of a whole dataset.

\paragraph{Against a different experiment} A model given only the pixels cannot know the conditions of each
experiment (display, viewing, protocol, observers), so it is also bounded by the disagreement between experiments:
even a model that reproduced one experiment exactly would differ from the next.
We model what another experiment would measure as $R\,e^{u+v}+b+e$, where $u$ is a gain per dataset and type (how
sensitive that experiment is to the type), $v$ a gain and $b$ a shift per dataset, reference and type, and $e$ the
measurement noise, so that the reliability is $1-\mathrm{E}[\mathrm{var}(R(e^{u+v}-1)+b+e)]/\mathrm{var}(R)$.
The anchors of Sec.~\ref{sec:labs} give its components: $\sigma_u = 0.19$ from the types, $\sigma_v = 0.085$ from the
references (the 0.10--0.18 between experiments and the 0.05 between the two sessions of TID, weighted by their number
of references and types), and $\sigma_b \approx 0$ from the identical distorted images, with nothing left for single distorted images.
The model passes the one test available: it predicts that two different experiments agree within a type at 0.94, just below the 0.97 observed between the two sessions of TID.
Those share the laboratory, the protocol and pixel-identical distorted images, so their agreement is an upper bound for different experiments rather than a measure of it.
This ceiling is lower than the noise ceiling everywhere, 0.92 for tier A pooled and 0.86 within a type and level
(Table~\ref{tab:ceilings}), and pooling datasets does not raise it: every dataset already spans the range of the JOD
scale, and because the disagreement is a gain, it grows with the response just as the differences between levels do.
The variance is taken over the distorted images of each group, at every level of aggregation, and all the components enter every group.
Within a type of one dataset $u$ is a single gain, which leaves the order unchanged but adds about 4\% of $\mathrm{var}(R)$ to the disagreement, so the ceiling within types and cells is conservative by about 0.02.
The form $\sqrt{1-x}$, with $x$ the expected disagreement relative to $\mathrm{var}(R)$, is also conservative: it is close to the correlation $1/\sqrt{1+x}$ of the true mean with another experiment when the disagreement is small (0.92 against 0.93 for tier A pooled), but lower when it is not (0.86 against 0.89 within a cell), and it reaches zero where that correlation would not.
The ceiling against a different experiment is therefore a lower bound, and we leave its exact form for a future release of the UIB.
A metric can exceed it on one dataset (LIVE and CSIQ globally, and KADID-10k in every group with TOPIQ-FR, trained on
it): it then follows what that experiment saw and another would not, and the bound is loosest there.

\begin{figure}[t]
\centering
\includegraphics[width=\linewidth]{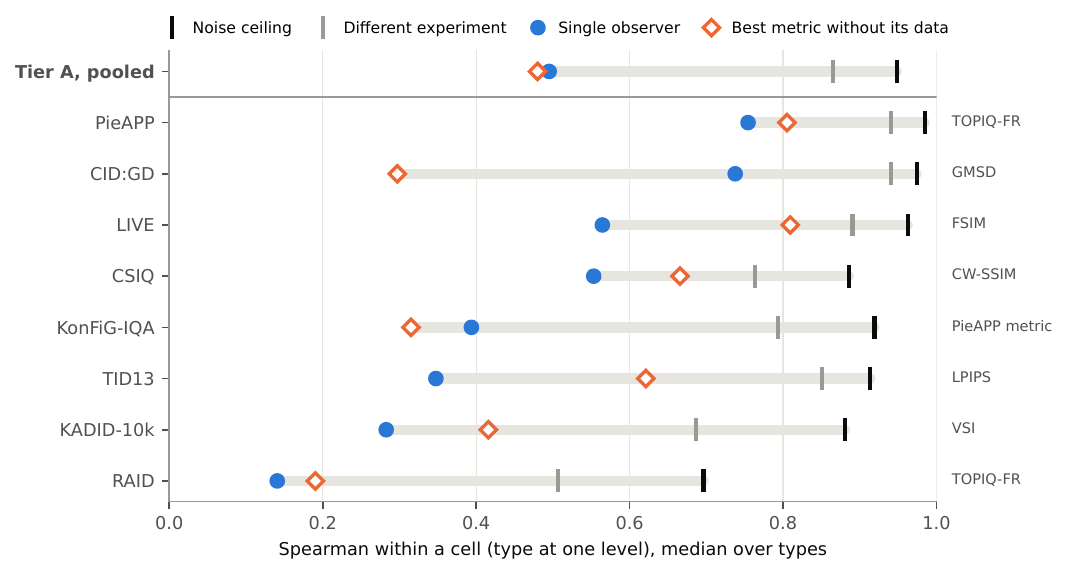}
\caption{Points of comparison within a cell (median over types of the median over the cells of each type, all distorted images) for each dataset of tier A and for tier A pooled: the noise ceiling, the ceiling against a different experiment, the single observer and the best metric not trained on that dataset (named on the right).
Datasets ordered by the single observer.
CSIQ, PieAPP, KonFiG-IQA and CID:GD have an imputed standard error (Sec.~\ref{sec:noise}), so their ceilings and their single observer are approximate.}
\label{fig:ceilings_db}
\end{figure}

\paragraph{Against a single observer} The third point of comparison is a single human.
The deviations of each observer from the mean are partly predictable from the distorted image, as consistent preferences~\cite{zhou2026gc360iq,yang2026mosaiq}, so a single observer is a model of a person and the mean a model of a population.
The human baseline is what one observer reaches against the mean of the others, and the ceiling of simulated observers~\cite{vilatomas2024parametric} is the agreement between two single observers, lower still.
Both need the noise of a single observer, which KADID-10k releases and which follows for the other datasets of ratings from the standard error and the number $n$ of observers behind each score, $n\,\mathrm{se}^2$ (\ref{app:databases}).
For PieAPP, KonFiG-IQA and RAID, scaled from comparisons, $n$ is imputed, so their single observer is only approximate.
In CSIQ and CID:GD $n$ is known but the standard error is imputed, so their single observer inherits that assumption: in CSIQ, with six observers behind each score, the imputed error implies observers about four times less variable than in the datasets that set $\kappa$, and its single observer over the whole dataset (0.94) is probably too high.
Within a cell a single observer is far below the noise ceiling, and the metrics that have not seen a dataset are close to it (Table~\ref{tab:human} and Fig.~\ref{fig:ceilings_db}), with TOPIQ-FR as the exception.
Observers in controlled experiments are better than crowdsourced ones: only RAID has a weaker single observer than KADID-10k.
The strongest single observers, in PieAPP and CID:GD, rest on imputed standard errors and should not be compared with those of TID13 and LIVE.
Cell by cell, in KADID-10k LPIPS is above the human baseline in 78\% of the 121 cells and PSNR in 48\%, and within a type even PSNR is above it in 80\% of the 25 types.
That says more about one crowdsourced rating than about the metrics: it includes the differences in how crowdsourced observers use the scale, so this human baseline is a lower bound.

\begingroup\changecolor
\paragraph{Ceilings of the sensitivity} With the sensitivity instead of the response, the ceilings from noise and from a different experiment hardly change, globally, within a type and within a cell.
The single observer changes more.
Within a cell it agrees with the others as well as with the response, but globally and within a type it falls, because part of its agreement on the response came from the amplitude of the changes, which every observer sees (Tables~S3, S4 and S6 of the supplementary material).
\endgroup
\begin{table}[t]
\centering\small
\setlength{\tabcolsep}{4pt}
\caption{Ceilings and human baselines of the correlation with human scores (all distorted images, median over groups, and for the cells median over types of the median over the cells of each type). Noise
ceiling: a model equal to the true mean against the released mean score. Different experiment: the same against
another experiment (Sec.~\ref{sec:labs}). Human baseline: a single observer against the mean of the others. Two
observers: their agreement, the simulated-observer ceiling of~\cite{vilatomas2024parametric}. The last two need the
noise of a single observer, $n\,\mathrm{se}^2$ with $n$ the observers behind each score (Sec.~\ref{sec:ceilings}).
$^\dagger$: with $n$ imputed for the three datasets scaled from comparisons. Metrics: Spearman, median over groups.
Best metric never trained on these data: the best of the metrics not trained or tuned on any dataset of the column (11 of the 21 for tier A, where it is LPIPS, and all but DISTS, TOPIQ-FR and A-FINE for KADID-10k).
It differs from the column Without its data of Table~\ref{tab:benchmark}, where each metric leaves out only its own training datasets and is evaluated on a different subset of distorted images, so some of those values are higher.}
\label{tab:human}
\begin{tabular}{lcccccc}
\toprule
 & \multicolumn{3}{c}{Tier A, pooled$^\dagger$} & \multicolumn{3}{c}{KADID-10k} \\
\cmidrule(lr){2-4}\cmidrule(lr){5-7}
 & Global & Type & Cell & Global & Type & Cell \\
\midrule
Noise ceiling (mean score) & 0.99 & 0.99 & 0.95 & 0.99 & 0.98 & 0.88 \\
Different experiment & 0.92 & 0.95 & 0.86 & 0.91 & 0.94 & 0.69 \\
Human baseline (one against the others) & 0.79 & 0.75 & 0.50 & 0.76 & 0.69 & 0.28 \\
Two observers & 0.64 & 0.57 & 0.29 & 0.59 & 0.49 & 0.10 \\
\midrule
Best metric never trained on these data & 0.76 & 0.83 & 0.48 & 0.87 & 0.90 & 0.40 \\
TOPIQ-FR (trained on KADID-10k) & 0.87 & 0.89 & 0.68 & 0.98 & 0.96 & 0.79 \\
\bottomrule
\end{tabular}
\end{table}

\subsection{Viewing geometry}
\label{sec:geometry}
The experiments were not seen at the same angular size: from about 31 to 63 pixels per degree (ppd) where it is known (Table~\ref{tab:databases}), and unknown for the crowdsourced datasets and those without a controlled geometry.
The UIB keeps every image as released and records the geometry of each experiment (Table~\ref{tab:databases}).
RMSE, scale factors and metrics are computed on the released pixels, and ColorVideoVDP, which takes the geometry as
input, receives that of the experiment (32\,ppd when unknown).
Resampling to one geometry would change the stimuli that the observers judged (halving RAID removes its noise above
16\,cycles/degree and halves its RMSE while the response stays), and would mix a model of vision into the data.
The price is that tier A pools experiments seen at different angular sizes, and which distorted images are sensitive depends on
it~\cite{liu2014cidiq,hammou2023comparison}.
How best to bring them to one geometry is left for future work.

\section{Testing models on the UIB}
\label{sec:testing}
This section proposes how a model can be tested on the UIB, uses that protocol to train combinations of metrics, and applies it
to 21 metrics and to the trained models.

\subsection{A test protocol}
\label{sec:protocol}
We propose a protocol for testing a model on the UIB.
It is a suggestion, not a requirement: a study can focus on any subset of the UIB (datasets, types, levels) or on any
of the components, and the protocol says what to report with it so that results stay comparable.
It has six parts: how the distorted images are split, which results are flagged, which components are reported, with which weights, a count against
a single observer, and an external test on the datasets that are not on the common scale.
Every subset comes with its ceilings (Sec.~\ref{sec:ceilings}).

\paragraph{Splits}
\label{sec:splits}
Random splits by distorted image leak the content of the test set into training and inflate the reported
performance~\cite{gotzhahn2022critical}.
Splits are by reference, not by distorted image: the same Kodak references appear in TID13, TID08, RAID and LIVE, and 23 of
the CID:GD references are those of CID:IQ.
Each reference goes to the same side (80\% train, 20\% test, from a hash of the reference).
BAPPS keeps its official split.
MOSAIQ splits its datasets with shared source images in the same way~\cite{yang2026mosaiq}.

\paragraph{Contamination}
\label{sec:contamination}
Benchmarks that are reused for years also become targets, and newer models fit them better
without generalising better~\cite{cao2024image}.
Several metrics were trained or tuned on human data of the UIB (Table~\ref{tab:metrics}), and their results on those datasets are flagged.
A flag on a dataset is not enough, because the same references appear in several of them (Sec.~\ref{sec:splits}).
We therefore also evaluate every metric on all the distorted images it did not see in training, without its datasets and without
their references wherever they appear, and all the metrics on the distorted images that none of them saw.
The same exclusion on the distorted test images alone separates the effect of the split from that of the training data (Table~\ref{tab:benchmark}, Test without its data).

\paragraph{Components}
\label{sec:components}
A single correlation over a benchmark mixes three questions: whether a model knows which distortions are more visible,
how the response grows with the amplitude, and which distorted images are more sensitive to a given change.
These are different questions, and a model can answer one well and another poorly.
We therefore propose to evaluate every model by components: over all the distorted images, between cells (the mean response of
each dataset, type and level, which carries the distortions and the amplitudes), within a type, and within a cell,
where only the reference changes.
Within a cell the evaluation asks what error consistency asks in classification~\cite{geirhos2020beyond}: whether a model
and the observers agree on the same distorted images, once the agreement due to what is easy to get right (here the distortion and
its amplitude) is discounted, since such easy items hide the differences between models~\cite{meding2022trivial}.
Pooled evaluation over several datasets is what Yang et al.~\cite{yang2026mosaiq} call inter-dataset evaluation, against the
usual mean of per-dataset correlations, and on a scale of absolute quality they find both similar on
full-reference datasets, with CW-SSIM as an exception.
The components add the comparison within each distortion, where the two can differ most.

\paragraph{Weights}
\label{sec:weights}
A pooled correlation also depends on how much each distorted image weighs, and the UIB is unbalanced: KADID-10k holds 9\,805 of
its 17\,446 distorted images, and its 79 distortion types range from 5 distorted images (a type of PieAPP) to 1\,055 (additive Gaussian
noise, shared by several datasets).
With the same weight for every distorted image, the default, the datasets and the types with many distorted images dominate.
With the same weight for every distortion type, each canonical type, or the type of its dataset when it has no
canonical one, counts once whatever its number of distorted images: this is the \emph{weighted} correlation of the tables.
Other weights, such as the same weight for every dataset or for every cell, answer other questions and can be computed
from the released labels.
The benchmark reports the first two.

\paragraph{A single observer, cell by cell} Within a cell the ceilings of Sec.~\ref{sec:ceilings} are medians, and
they hide where a model stands in each cell.
We therefore also count the cells in which the model reaches the single observer of that cell, a target that every cell
has, whatever its noise.
In a cell with several datasets the baseline uses, for every distorted image, the noise of a single observer of its own
experiment.

\paragraph{An external test on tier B} The datasets of tier B cannot be pooled, but they can test whether what is
learnt or selected on tier A holds on other scales, protocols and distortions.
We use them in two ways: the ranking of the metrics on tier A is compared with their ranking on each dataset of tier
B, and a model trained on tier A, without the references that a dataset of tier B shares with it, is tested on that
dataset as an ordering.

\subsection{Training under the protocol}
\label{sec:training}
\begin{figure*}[t]
\centering
\includegraphics[width=\linewidth]{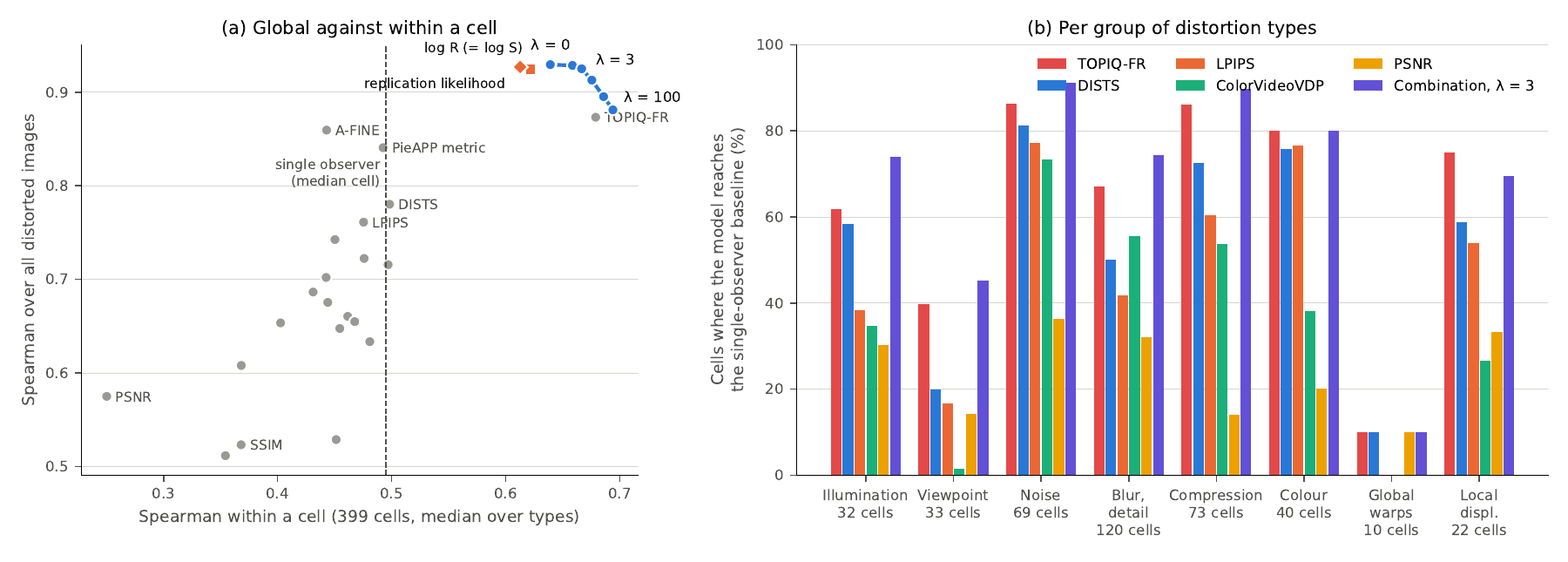}
\caption{Evaluation by components on tier A of the UIB. (a) Spearman correlation over all the distorted images against the median
within a cell, for every metric (grey) and for linear combinations of the 21 trained with least squares on $R$ plus
$\lambda$ times least squares within cells (blue, $\lambda$ from 0 to 100), on $\log R$ and with the replication
likelihood (orange). Dashed: the median single observer of a cell. (b) Percentage of the cells of each group of distortion
types in which a model reaches the single-observer baseline of that cell.}
\label{fig:objectives}
\end{figure*}

\textbf{Which component a model is good at depends on the objective it is trained with, and no objective wins in all
of them.}
To show it we trained linear combinations of the 21 metrics on tier A of the UIB, with the metrics transformed
to normal scores and predictions out of sample (five folds, grouped by reference), under four objectives:
least squares on $R$, as quality models are usually fitted, least squares on $\log R$, which is the same as least squares
on $\log S$ because $\log S = \log R - \log\mathrm{RMSE}$ and the RMSE is known, the likelihood of the replication model
of Sec.~\ref{sec:labs}, which weights every distorted image by how reliably another experiment would reproduce it, and least
squares within each cell only.
Table~\ref{tab:objectives} and Fig.~\ref{fig:objectives} give the result.
The first three objectives give the best combinations over all the distorted images ($\rho = 0.92$--$0.93$, against 0.87 for TOPIQ-FR alone), but within a cell they stay below TOPIQ-FR.
Training within cells reverses the trade-off: it gains within a cell and falls over all the distorted images to the level of TOPIQ-FR.
Mixing the two objectives traces a continuous trade-off (Fig.~\ref{fig:objectives}a), and a weight of 3 on the cells keeps the correlation over all the distorted images and gains part of the agreement within a cell.
The order in which a lasso adds the metrics tells the same story.
TOPIQ-FR enters first and alone gives the highest agreement within a cell, the correlation over all the distorted images keeps growing up to about nine metrics, and beyond the first few, metrics enter with negative weights that correct the level of one type against another rather than order its distorted images.

\begin{table}[t]
\centering\small
\setlength{\tabcolsep}{4pt}
\caption{Linear combinations of the 21 metrics defined on every distorted image of tier A, trained with different objectives on tier A of the UIB (predictions out of sample, five folds grouped by reference), and single metrics (DISTS and the best over all the distorted images). Spearman correlation over all the distorted images, between the mean responses of the cells, median within a type and within a cell, and percentage of the 399 cells with at least five distorted images in which the model reaches the single-observer baseline of the cell. $^*$ trained on datasets of tier A (Table~\ref{tab:benchmark}).}
\label{tab:objectives}
\begin{tabular}{lccccc}
\toprule
Objective & All distorted images & Between cells & Within type & Within cell & Cells $\geq$ observer \\
\midrule
Least squares on $R$ & \textbf{0.93} & \textbf{0.92} & 0.91 & 0.64 & 72\% \\
Least squares on $\log R$ ($= \log S$) & 0.92 & 0.92 & 0.89 & 0.62 & 68\% \\
Replication likelihood & 0.93 & 0.92 & 0.90 & 0.61 & \textbf{73\%} \\
Within cells only & 0.87 & 0.82 & 0.90 & \textbf{0.69} & 71\% \\
$R$ plus 3 $\times$ within cells & 0.93 & 0.91 & \textbf{0.91} & 0.67 & 73\% \\
\midrule
DISTS$^*$ alone & 0.78 & 0.77 & 0.83 & 0.50 & 56\% \\
TOPIQ-FR$^*$ alone & 0.87 & 0.81 & 0.89 & 0.68 & 68\% \\
\bottomrule
\end{tabular}
\end{table}

\begin{figure*}[t]
\centering
\includegraphics[width=\linewidth]{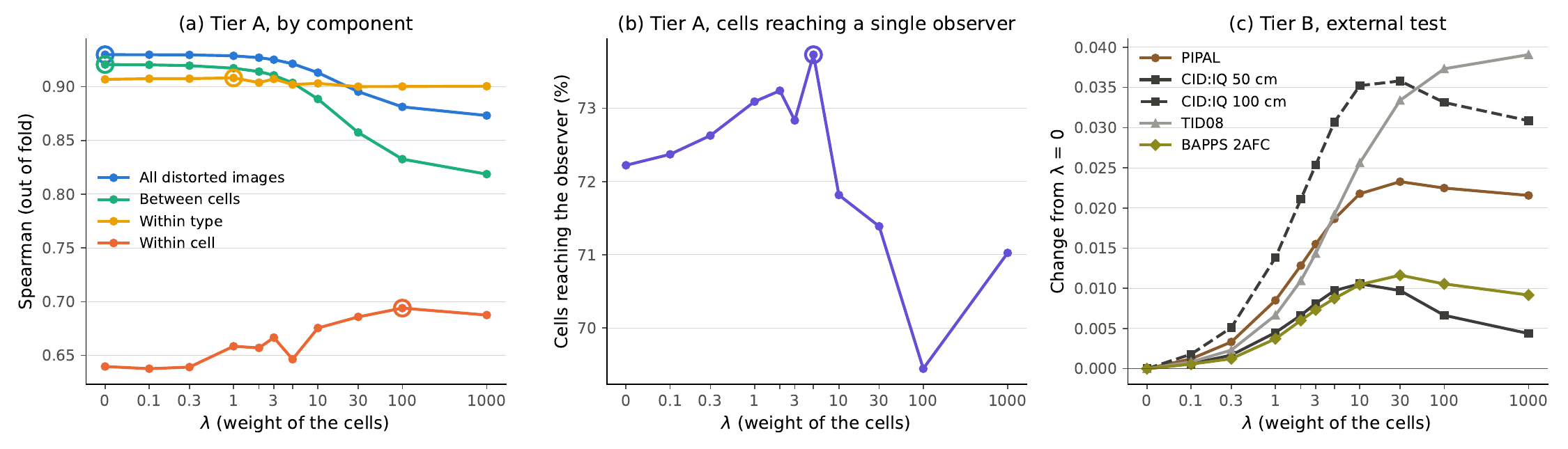}
\caption{Choosing the weight $\lambda$ of the cells in the mixed objective (least squares on $R$ plus $\lambda$ times
least squares within cells), linear combination of the 21 metrics. (a) Tier A, Spearman correlation of each
component, out of sample (five folds grouped by reference), circles at the maximum of each. (b) Percentage of the 399
cells in which the combination reaches the single-observer baseline. (c) Tier B as an external test: change of the
Spearman correlation (BAPPS: 2AFC agreement) with respect to $\lambda = 0$, combinations trained on tier A without the
references that each dataset shares with it and without the metrics trained on that dataset.}
\label{fig:lambda_cv}
\end{figure*}

\textbf{Cross-validation can choose the weight of the cells only once the component to maximise is chosen.}
Figure~\ref{fig:lambda_cv} traces every component along the weight $\lambda$ of the cells, and each has its optimum at a different weight.
The correlation over all the distorted images is highest with no weight on the cells, the agreement within a type peaks at a small weight, and the agreement within a cell keeps rising up to a large one.
The percentage of cells that reach the single observer barely moves along the whole range (69--74\%, Fig.~\ref{fig:lambda_cv}b).
Choosing the weight by nested cross-validation does not settle it, because it follows the component it is asked to maximise: no weight for the correlation over all the distorted images, a large weight for the agreement within a cell.
Tier B breaks the tie from outside.
On all its datasets a moderate weight of the cells improves the correlation with respect to no weight, by up to 0.04, also on PIPAL, whose distortions are new (Fig.~\ref{fig:lambda_cv}c).
A moderate weight of the cells is therefore the safe choice when the use of a model is not known in advance.

\textbf{Trained on tier A, the combinations carry to tier B, and the objective within cells carries best to new
distortions.}
Tier B gives the test that the folds of tier A cannot (Sec.~\ref{sec:protocol}).
We trained the combinations on tier A and used them as orderings on tier B (Table~\ref{tab:levelB}), each time without
the metrics trained on that dataset (17 metrics on BAPPS 2AFC, where MS-SSIM is undefined on its patches).
On CIFAR-30 they are retrained with the 16 metrics defined on its $32\times32$ images, and every dataset of tier B is used whole, not only its test split as in Table~\ref{tab:benchmark_b}.
The combination that weights the cells three times is better than every single metric on PIPAL, equal to the best or within 0.01 of it on CID:IQ and BAPPS 2AFC, below DISTS on the JND test of BAPPS (0.55 against 0.63), and below only PerceptNet on TID08, on which PerceptNet was trained.
On PIPAL, whose restoration and generative distortions are absent from tier A, the objective within cells ties with it, although it is the worst over the distorted images of tier A.
What is learnt from the order of the distorted images within a cell transfers to new distortions, while what is learnt from the level of each distortion stays with the distortions of tier A.
On the $32\times32$ images of CIFAR-30 every combination falls far below FSIM, and on CCEID no model orders the preferences.

\begin{table}[t]
\centering\small
\setlength{\tabcolsep}{4pt}
\caption{Tier B as an external test: Spearman correlation over all the distorted images of each dataset of tier B (BAPPS: 2AFC agreement and JND average precision, test sets), for linear combinations of metrics trained on tier A with three objectives, without the references that each dataset shares with tier A and without the metrics trained or tuned on that dataset (14 metrics on TID08, 19 on PIPAL and 17 on BAPPS 2AFC), and on CIFAR-30 with only the 16 metrics defined on its $32\times32$ images, so they are not the fixed combinations of 20 metrics of Tables~\ref{tab:app_resp} and~\ref{tab:benchmark_b}, undefined on CIFAR-30, and for single metrics. Best single: the best metric on that dataset. All the distorted images of each dataset, not only the test split of Table~\ref{tab:benchmark_b}, so single metrics differ from there (FSIM on CIFAR-30, TOPIQ-FR on PIPAL). $^*$ trained or tuned on that dataset.}
\label{tab:levelB}
\resizebox{\linewidth}{!}{\begin{tabular}{lccccccc}
\toprule
 & TID08 & PIPAL & CID:IQ 50 & CID:IQ 100 & CIFAR-30 & 2AFC & JND \\
\midrule
Least squares on $R$ & 0.87 & 0.71 & 0.91 & 0.83 & 0.23 & 0.68 & 0.50 \\
$R$ plus 3 $\times$ within cells & 0.89 & 0.73 & \textbf{0.92} & 0.86 & 0.33 & 0.69 & 0.55 \\
Within cells only & 0.91 & \textbf{0.73} & 0.92 & 0.86 & 0.42 & 0.69 & 0.57 \\
\midrule
DISTS & 0.66 & 0.58 & 0.78 & 0.60 & 0.60 & 0.69 & \textbf{0.63} \\
LPIPS & 0.72 & 0.59 & 0.79 & 0.64 & 0.38 & \textbf{0.70}$^*$ & 0.59 \\
Best single & \textbf{0.92}$^*$ & 0.71 & 0.92 & \textbf{0.87} & \textbf{0.81} & \textbf{0.70}$^*$ & \textbf{0.63} \\
 & PerceptNet & TOPIQ-FR & TOPIQ-FR & TOPIQ-FR & FSIM & LPIPS & DISTS \\
\bottomrule
\end{tabular}}
\end{table}

\subsection{Benchmark}
\label{sec:benchmark}
The 21 metrics were computed on every pair of the UIB, and the three combinations of Sec.~\ref{sec:training},
trained on the training split of tier A on the 20 metrics also defined on the patches of BAPPS (all but MS-SSIM), are
evaluated with them.
Large comparisons of full-reference metrics evaluate each dataset separately~\cite{athar2019comprehensive,ding2021comparison},
and the closest to ours pools datasets on a scale of absolute quality~\cite{yang2026mosaiq}.
The metrics are evaluated with the protocol of Sec.~\ref{sec:protocol}.
Tables~\ref{tab:benchmark} and~\ref{tab:benchmark_b} give the test split, and
\ref{app:benchmark} gives all the distorted images, with the same ranking, together with the correlation with the
sensitivity and with Pearson instead of Spearman.

\begin{table}[!tp]
\centering\small
\setlength{\tabcolsep}{3pt}
\caption{Tier A of the UIB, test split: Spearman / Pearson with the response in JOD (no logistic fit). Global: all distorted images, each with the same weight. Weighted: the same Spearman with the same weight for every distortion type (canonical type, or the type of its dataset), so that the types with many distorted images do not dominate (Sec.~\ref{sec:weights}). Type: within each distortion type, median over types. Cell: within type $\times$ level, median over types of the median over the cells of each type, so that every type weighs the same. Obs.: percentage of the cells (more than four distorted test images, every type with the same weight) in which the metric reaches the single observer of the cell, both computed on the distorted test images (Sec.~\ref{sec:protocol}), resampling cells for its bold. Test without its data: global / cell Spearman and Obs. on the distorted test images that the metric did not use for training or tuning, without those datasets and without their references wherever they appear, with the number of cells of more than four such images in brackets (174 for the metrics with no training data in tier A). Without its data: global / cell Spearman and Obs. on all the distorted images of tier A, not only the test split, that the metric did not use for training or tuning, without those datasets and without their references wherever they appear (from 3\,265 distorted images for A-FINE to all 17\,446, cells in brackets). In these two groups of columns each metric is evaluated on its own distorted images. Common: global / cell Spearman on the 1\,532 distorted images (59 references of KonFiG-IQA and CID:GD) that no metric used, the same images for every metric. In the last five columns the trained combinations use only the 430 distorted test images of the common set. Interval: 95\%, resampling references. Ceilings: $\sqrt{\text{reliability}}$ from measurement noise, and against a different experiment (Sec.~\ref{sec:labs}). Rows: published metrics ordered by their global Spearman, best last, then the trained combinations. Bold: published metrics whose Spearman is indistinguishable from the best published metric of the column, the trained combinations not counted (paired bootstrap of the difference, resampling references, or cells for Obs., one-sided, Holm, $\alpha = 0.05$). $^*$ trained or calibrated on human data that include some of these datasets. Trained: linear combinations of the 20 metrics defined on every distorted image of tier A and of BAPPS (all but MS-SSIM) trained on the training split of tier A with three objectives (Sec.~\ref{sec:training}).}
\label{tab:benchmark}
\resizebox{\textwidth}{!}{\begin{tabular}{lccccccccccc}
\toprule
 & & & & & & & \multicolumn{2}{c}{Test without its data} & \multicolumn{2}{c}{Without its data} & \\
\cmidrule(lr){8-9}\cmidrule(lr){10-11}
Metric & Global & 95\% CI & Weighted & Type & Cell & Obs. & Global / Cell & Obs. & Global / Cell & Obs. & Common \\
\emph{Ceiling, noise} & 0.99 & & & 0.99 & 0.94 & & & & & & \\
\emph{Ceiling, noise and experiments} & 0.92 & & & 0.95 & 0.83 & & & & & & \\
\midrule
CW-SSIM & 0.50 / 0.27 & [0.41, 0.55] & 0.35 & 0.77 / 0.68 & 0.26 / 0.31 & 37\% & 0.50 / 0.26 & 37\% (174) & 0.51 / 0.35 & 30\% (399) & 0.03 / -0.03 \\
SSIM & 0.51 / 0.48 & [0.45, 0.56] & 0.38 & 0.81 / 0.79 & 0.36 / 0.35 & 36\% & 0.51 / 0.36 & 36\% (174) & 0.52 / 0.37 & 34\% (399) & 0.07 / 0.03 \\
VIF & 0.51 / 0.51 & [0.44, 0.57] & 0.33 & 0.86 / 0.84 & 0.39 / 0.46 & 54\% & 0.51 / 0.39 & 54\% (174) & 0.53 / 0.45 & 46\% (399) & -0.07 / 0.00 \\
PSNR & 0.57 / 0.55 & [0.49, 0.61] & 0.43 & 0.79 / 0.79 & 0.30 / 0.31 & 33\% & 0.57 / 0.30 & 33\% (174) & 0.57 / 0.25 & 26\% (399) & 0.10 / 0.07 \\
NLPD (2017)$^*$ & 0.60 / 0.35 & [0.52, 0.66] & 0.41 & 0.86 / 0.87 & 0.45 / 0.48 & 47\% & 0.59 / 0.40 & 46\% (159) & 0.64 / 0.48 & 48\% (299) & 0.01 / 0.10 \\
PerceptNet (bio) & 0.60 / 0.37 & [0.53, 0.66] & 0.38 & 0.75 / 0.77 & 0.28 / 0.32 & 36\% & 0.60 / 0.28 & 36\% (174) & 0.61 / 0.37 & 25\% (399) & -0.01 / -0.05 \\
NLPD (2016) & 0.61 / 0.38 & [0.54, 0.68] & 0.42 & 0.83 / 0.85 & 0.41 / 0.42 & 42\% & 0.61 / 0.41 & 42\% (174) & 0.65 / 0.45 & 43\% (399) & 0.03 / 0.12 \\
MS-SSIM & 0.64 / 0.29 & [0.55, 0.71] & 0.46 & 0.86 / 0.81 & 0.44 / 0.46 & 51\% & 0.64 / 0.44 & 51\% (174) & 0.66 / 0.46 & 43\% (399) & 0.04 / 0.01 \\
PerceptNet$^*$ & 0.65 / 0.44 & [0.57, 0.71] & 0.44 & 0.82 / 0.83 & 0.43 / 0.44 & 52\% & 0.64 / 0.41 & 50\% (159) & 0.68 / 0.42 & 34\% (299) & 0.02 / 0.04 \\
LPIPS-VGG$^*$ & 0.65 / 0.69 & [0.60, 0.70] & 0.56 & 0.86 / 0.86 & 0.42 / 0.53 & 58\% & 0.65 / 0.42 & 58\% (174) & 0.65 / 0.47 & 53\% (399) & 0.26 / 0.13 \\
MAD & 0.65 / 0.65 & [0.59, 0.70] & 0.53 & 0.80 / 0.82 & 0.44 / 0.44 & 46\% & 0.65 / 0.44 & 46\% (174) & 0.65 / 0.40 & 48\% (399) & 0.19 / 0.21 \\
GMSD$^*$ & 0.65 / 0.57 & [0.57, 0.72] & 0.48 & 0.86 / 0.86 & 0.41 / 0.50 & 48\% & 0.60 / 0.40 & 49\% (139) & 0.67 / 0.41 & 43\% (272) & 0.06 / 0.12 \\
FSIM$^*$ & 0.67 / 0.50 & [0.58, 0.73] & 0.47 & 0.86 / 0.83 & 0.41 / 0.46 & 50\% & 0.65 / 0.40 & 49\% (159) & 0.69 / 0.44 & 46\% (299) & 0.09 / 0.19 \\
ColorVideoVDP$^*$ & 0.68 / 0.62 & [0.60, 0.74] & 0.51 & 0.83 / 0.86 & 0.40 / 0.42 & 56\% & 0.66 / 0.38 & 53\% (157) & 0.71 / 0.43 & 42\% (289) & 0.09 / 0.12 \\
VSI$^*$ & 0.70 / 0.48 & [0.61, 0.76] & 0.51 & 0.86 / 0.84 & 0.48 / 0.48 & 47\% & 0.69 / 0.43 & 46\% (159) & 0.73 / 0.45 & 42\% (299) & 0.12 / 0.16 \\
ST-LPIPS$^*$ & 0.75 / 0.71 & [0.70, 0.78] & 0.70 & 0.86 / 0.84 & 0.40 / 0.39 & 45\% & 0.75 / 0.40 & 45\% (174) & 0.74 / 0.45 & 48\% (399) & 0.53 / 0.11 \\
LPIPS$^*$ & 0.75 / 0.74 & [0.69, 0.79] & 0.66 & 0.87 / 0.86 & 0.47 / 0.48 & 64\% & 0.75 / 0.47 & 64\% (174) & 0.76 / 0.48 & 48\% (399) & 0.44 / 0.13 \\
DISTS$^*$ & 0.78 / 0.80 & [0.74, 0.81] & 0.73 & 0.88 / 0.89 & 0.52 / 0.57 & 64\% & 0.78 / 0.69 & 53\% (72) & 0.78 / 0.51 & 49\% (328) & 0.75 / 0.10 \\
PieAPP (metric)$^*$ & \textbf{0.83 / 0.78} & [0.80, 0.86] & \textbf{0.80} & 0.86 / 0.84 & 0.37 / 0.47 & 50\% & 0.83 / 0.32 & 50\% (164) & 0.84 / 0.38 & 50\% (362) & 0.73 / 0.19 \\
TOPIQ-FR$^*$ & \textbf{0.83 / 0.83} & [0.76, 0.88] & 0.71 & \textbf{0.91 / 0.92} & \textbf{0.72 / 0.76} & \textbf{76\%} & 0.74 / 0.71 & 58\% (72) & 0.75 / 0.57 & 60\% (328) & 0.35 / 0.16 \\
A-FINE$^*$ & \textbf{0.84 / 0.78} & [0.79, 0.88] & \textbf{0.76} & 0.83 / 0.83 & 0.45 / 0.48 & 51\% & 0.75 / 0.52 & 32\% (50) & 0.73 / 0.48 & 28\% (199) & 0.63 / -0.04 \\
Trained, $R$$^*$ & 0.91 / 0.90 & [0.88, 0.94] & 0.86 & 0.91 / 0.91 & 0.68 / 0.72 & 78\% & 0.68 / 0.23 & 12\% (8) & 0.68 / 0.23 & 12\% (8) & 0.68 / 0.23 \\
Trained, $R$ + 3 cells$^*$ & 0.90 / 0.90 & [0.86, 0.93] & 0.84 & 0.91 / 0.91 & 0.68 / 0.74 & 75\% & 0.63 / 0.33 & 12\% (8) & 0.63 / 0.33 & 12\% (8) & 0.63 / 0.33 \\
Trained, cells$^*$ & 0.84 / 0.84 & [0.76, 0.88] & 0.73 & 0.92 / 0.91 & 0.71 / 0.76 & 78\% & 0.34 / 0.27 & 12\% (8) & 0.34 / 0.27 & 12\% (8) & 0.34 / 0.27 \\
\bottomrule
\end{tabular}}
\end{table}

\begin{figure}[t]
\centering
\includegraphics[width=\linewidth]{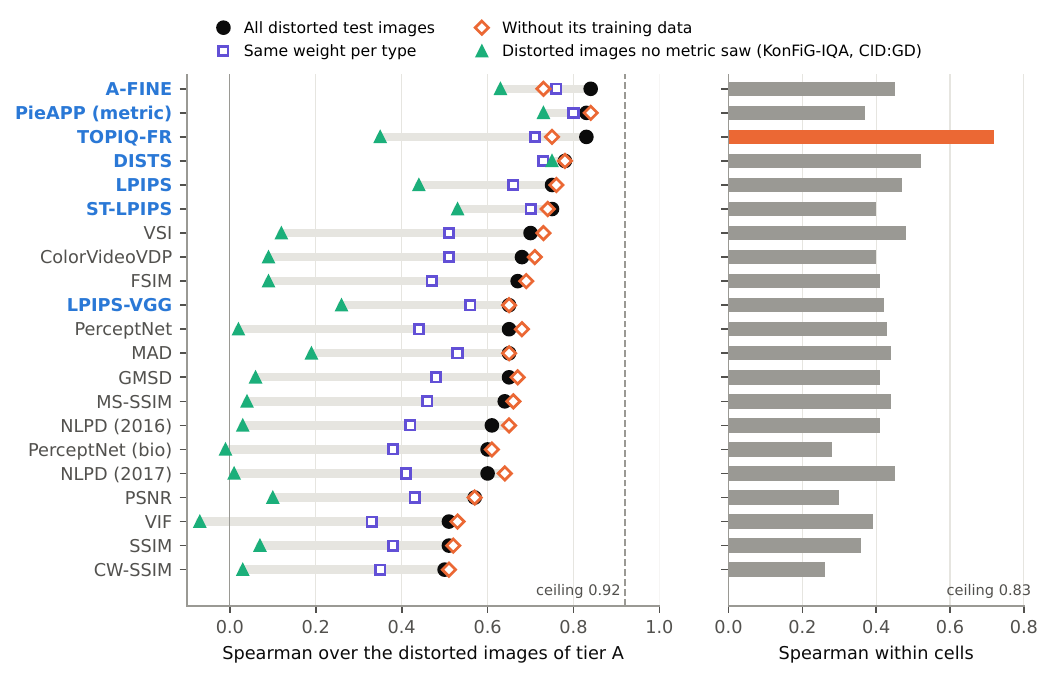}
\caption{Spearman correlation of the 21 metrics on tier A (Table~\ref{tab:benchmark}).
Left: over all the distorted test images, with the same weight for every distortion type, over all the distorted images that the metric did not use in training (Without its data) and over the 1\,532 distorted images that no metric used (Common).
Right: within cells, on the test split.
Dashed: the ceiling against a different experiment.
Names in blue: the deep-feature metrics (Sec.~\ref{sec:metricsmethods}).}
\label{fig:benchmark_drop}
\end{figure}

\paragraph{Tier A, by family} Pooling the datasets makes the benchmark harder than any of them, and separates the metrics that are stable across datasets (Fig.~\ref{fig:benchmark_drop}).
Over all the distorted test images the classical families overlap and most deep-feature metrics lead.
PSNR reaches 0.57, the structural metrics range from about 0.50 for SSIM and CW-SSIM to 0.70 for VSI, VIF reaches 0.51, and the models of early vision reach 0.60--0.68, whether fitted to human data or not.
Among the deep-feature metrics, LPIPS, ST-LPIPS and DISTS reach 0.75--0.78 (LPIPS-VGG 0.65), and A-FINE, TOPIQ-FR and the PieAPP metric 0.83--0.84, against a ceiling of 0.92.
These three were trained on datasets of tier A.
On the distorted images that no metric used (all those of KonFiG-IQA and CID:GD) only the deep features hold, while the rest fall below 0.20, because the geometric distortions of CID:GD lower the error far more than the response.
Several of the classical metrics are monotonic but strongly non-linear in JOD across datasets, which a Pearson correlation exposes (MS-SSIM 0.64 with Spearman and 0.29 with Pearson).

\paragraph{Trained models} The combinations keep the trade-off of Sec.~\ref{sec:training}.
Trained by least squares on $R$, the combination is the best model over all the distorted test images (0.91, against a ceiling of 0.92) and reaches 0.68 within a cell, below TOPIQ-FR.
Trained within cells, it reaches 0.71 within a cell and the observer of the cell in 78\% of the cells.
Within types and within cells the 50 test references are too few to separate the combinations from TOPIQ-FR, and on PIPAL all three are above every published metric (Table~\ref{tab:benchmark_b}).

\paragraph{Within a type and within a cell} Most of what the metrics do pooled is ordering the levels of each type, and within a cell they capture little of the effect of the reference.
Once the type of distortion is known, all metrics but PerceptNet (bio) and CW-SSIM reach 0.79--0.91 against a ceiling of 0.95.
Within one type and level, where only the reference changes, the families are no longer ordered, and most metrics reach 0.36--0.52 against a ceiling of 0.83, about half of what is reachable.
TOPIQ-FR is the exception, with 0.72 on the test split, but most of those cells come from KADID-10k, on which it was trained.
On all the distorted images it did not use, it reaches 0.57 (ceiling 0.89) and a single observer in 60\% of the cells, and the other metrics 0.25--0.51.
A recent study reports the same gap in TID13 alone~\cite{zhang2026causal}, in KADID-10k performance varies strongly between types and levels~\cite{varga2019comprehensive}, and in the range of one just-noticeable difference the correlations of most metrics drop~\cite{mohammadi2026evaluation}.
Coarse differences between distorted images mask the fine ones on which models fail~\cite{zhang2022fine}, and the ceilings show that the gap within a cell is not the noise of the data.

\paragraph{Per dataset} The same metrics evaluated within each dataset, and a check of the role of the viewing
geometry on TID13 and RAID, are in \ref{app:perdb}.
Deep-feature metrics work best with the images smaller than the observers saw them, while models calibrated in visual
degrees peak near the true geometry.

\begin{figure}[t]
\centering
\includegraphics[width=\linewidth]{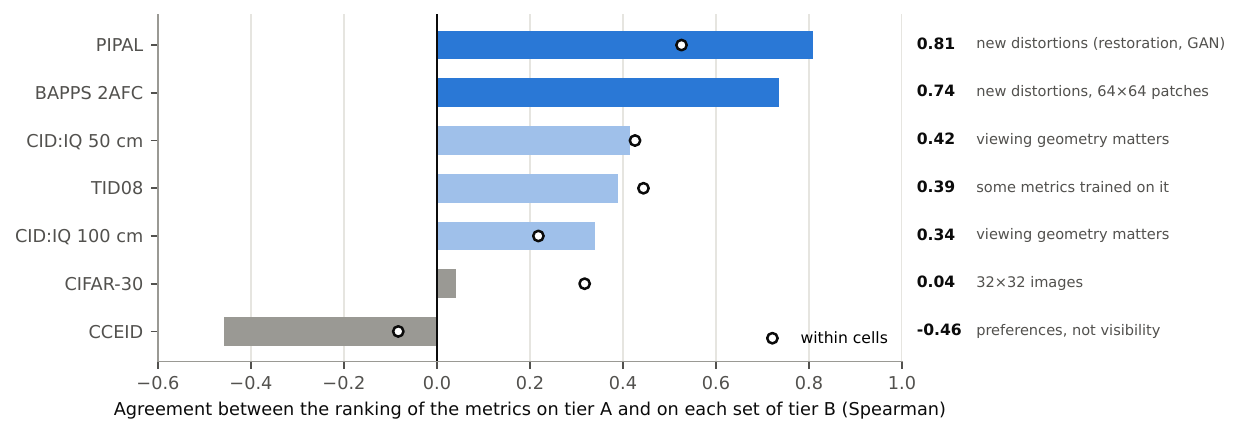}
\caption{Tier A as a guide to tier B: Spearman correlation, over the metrics defined on both (21, 20 on BAPPS 2AFC and 16 on CIFAR-30), between their ranking on tier A and their ranking on each set of tier B, over all the distorted images (bars, value on the right) and within cells (circles).
On the right, what sets each dataset apart from tier A.}
\label{fig:tierB}
\end{figure}

\paragraph{Tier A as a guide to tier B} The ranking of the metrics on tier A predicts their ranking on the datasets of tier B with new distortions, PIPAL (0.81) and BAPPS, less well on TID08 and CID:IQ, and not at all on CIFAR-30 and CCEID (Fig.~\ref{fig:tierB}).
A benchmark on tier A thus says which metrics will rank well on new distortions of natural images seen at a similar size, and not on new tasks such as preference or on very small images.

\paragraph{Cell by cell} \textbf{Counted per cell, the best metrics reach a single observer in most cells of the distortions defined on the pixels, and in few of the geometric ones.}
On the test split TOPIQ-FR reaches the observer of the cell in 76\% of the 174 cells, DISTS in 64\% and PSNR in 33\% (Table~\ref{tab:benchmark}).
The count depends on the kind of distortion more than on the metric (Fig.~\ref{fig:objectives}b): the best metrics reach the observer in most cells of noise, blur, compression and colour, and for global warps no metric reaches it in more than one of the ten cells.

\begingroup\changecolor
\paragraph{With the sensitivity} Repeating Table~\ref{tab:benchmark} with the sensitivity (Table~S2 of the supplementary material) separates two parts of what the correlations reward.
Within a cell, where the amplitude varies little, the results barely change and the best metrics stay the best.
Globally and within a type the metrics fall markedly while the ceilings stay where they were, so the distance between the metrics and what the data allow grows: much of their agreement with the response comes from ordering the amplitude of the changes.
PSNR, which measures only the amplitude, orders nothing at all.
TOPIQ-FR loses least and stays the best published metric, and the combinations trained on the sensitivity remain above the published metrics globally but not within a cell.
\endgroup

\section{Discussion and recommendations}
\label{sec:recommendations}
\label{sec:discussion}
Below we provide eight recommendations for building and using quality benchmarks that we identified during the process of establishing the UIB. 
After that, we place the UIB next to absolute quality scales and state its limits.

\subsection{Recommendations}
\begin{enumerate}[label=\arabic*.]
\item \textbf{Evaluate by components, next to their ceilings, not only over all the distorted images.} Global correlations
are dominated by the distortion and the level (Sec.~\ref{sec:components}), and a metric that only recognises the
distortion scores well there.
It is worth reporting the agreement over all the distorted images, between cells, within a type and within a cell (type $\times$ level), and
counting the cells in which the model reaches a single observer.
The objective a model is trained with moves it along a trade-off between these components, which a single correlation
hides.
\item \textbf{Do not fit a logistic function} to compare metrics: it adapts to each test set and hides how the metric
scales with the amplitude~\cite{krasula2016accuracy}, and its fits are poorly reproducible across
studies~\cite{kastryulin2022pytorch}. Compare metrics with tests whose assumptions hold~\cite{narwaria2018data}.
\item \textbf{Take the viewing geometry into account as far as possible.} Which distorted images are sensitive depends on the
angular size (Sec.~\ref{sec:geometry}), and metrics differ in the scale at which they work best.
Record the geometry of each experiment, give it to the metrics that take it as input, and keep in mind that datasets
seen at different angular sizes are not directly comparable.
\item \textbf{Name the implementation of each metric and how its input is prepared.} The same metric gives different
results in different libraries~\cite{kastryulin2022pytorch}: on all the distorted images of TID13 at their released size, DISTS orders them with
$\rho = 0.73$ in pyiqa and 0.83 in piq, and with 0.85 in pyiqa when the images are first resized to a shorter side of
256 pixels.
The authors' original code gives 0.73 at the released size and 0.85 with the resizing to 256 pixels that their paper
prescribes~\cite{ding2022image}, so pyiqa reproduces it and the difference is the size of the input.
The UIB uses the images as released (Sec.~\ref{sec:geometry}).
Differences of this size are larger than most differences between metrics in Table~\ref{tab:benchmark}.
\item \textbf{Split the distorted images into training and test sets by reference, across datasets}, when a metric is trained
or selected on the data.
The same references appear in several datasets, so each reference has to go to the same side in all of them (Sec.~\ref{sec:splits}).
\item \textbf{Declare the data used to train a metric, and do not evaluate it on them.}
This includes the data used to tune a few parameters or to choose between versions, not only the training set, and
their references, which reappear in other datasets.
For many metrics it is not stated clearly, and we had to reconstruct it from the methods of each paper: FSIM and VSI
tuned their parameters on eight references of TID08, the only constant of GMSD was chosen on LIVE, CSIQ and TID08,
and ColorVideoVDP was trained on UPIQ, which contains the scores of TID13 and LIVE (Sec.~\ref{sec:contamination}).
\item \textbf{Give several ceilings, each with its question, and aim at the one against a different experiment} (Sec.~\ref{sec:ceilings}).
They can differ by a factor of three within a distortion and level.
A model should not be expected to agree with one experiment beyond what another experiment would.
Training on several datasets at once mixes these disagreements, and only a common scale and this ceiling tell whether a
gain is real.
\item \textbf{Pool datasets only on a common scale with a zero at the reference, and use the others as an external
test.} The datasets that share the scale form tier A.
The others keep their orderings within each dataset (tier B), and a model trained or selected on tier A should be
checked on them, with their other scales, protocols and distortions (Sec.~\ref{sec:benchmark} and
Table~\ref{tab:levelB}).
State how the units were aligned and at which geometry (Sec.~\ref{sec:scale}).
\end{enumerate}

\subsection{Fidelity and absolute quality}
A common scale can be built in two ways, and they measure different things.
MOSAIQ rates images without the reference, which also covers datasets of authentic distortions, and its scale explains
little of the scores of the largest full-reference datasets~\cite{yang2026mosaiq}.
Monotonic mappings to it explain 32\% of the variance of KADID-10k and 45\% of that of TID13, against 75\% on average over its datasets.
A full-reference score is a visible difference from the reference, not an absolute quality.
The UIB keeps the reference at zero, which is what a full-reference metric predicts and what a sensitivity needs, and
is limited to datasets that rated or scaled the reference.
The two are complementary, and the ceilings and the components proposed here apply to any common scale.

\subsection{Limits}
The benchmark inherits the limits of its sources.
Few observers judged each distorted image, and the crowdsourced datasets did not control how far from the screen the observers
sat.
Where a dataset shares few types with TID13 its factor is uncertain, and the model of the disagreement between
experiments was estimated on 14 shared types, mostly on Kodak references.
The single-observer baseline is imputed for the datasets scaled from comparisons, and high dynamic range is not
covered.

\section{Conclusions}
Quality datasets can be used together, provided that they are read as measurements.
The main conclusions are:
\begin{itemize}
\item \textbf{A common scale is possible without new experiments.} Eight datasets (17\,446 distorted images) share the JOD
scale of UPIQ, with a zero at the reference, each converted by one factor fitted on the types it shares with TID13,
and their levels merge into common cells (tier A).
Six more datasets keep their orderings (tier B) and serve as an external test: the ranking of the metrics on tier A predicts their ranking on new distortions (0.81 on PIPAL), but not on very small images or preferences.
\item \textbf{Global correlations measure mostly which distortion is present.} Over a whole dataset the noise ceiling
is 0.95--1.00, and within a distortion type and level, where only the reference changes, it falls to 0.70--0.99.
\item \textbf{Experiments disagree beyond their noise}, by about 20\% on how visible a distortion type is and by
0.10--0.18 in $\log R$ on a reference.
The noise of one dataset is therefore not the target, and every subset needs three points of comparison: the noise ceiling, a
ceiling against a different experiment and a single observer.
\item \textbf{Current metrics are close to the ceiling over all the distorted images and far from it within a cell.}
On a single dataset some metrics exceed the ceiling against a different experiment, following the conditions of that experiment, but on the UIB none reaches it.
On the test split the best of 21 metrics reach $\rho = 0.83$--$0.84$ over all distorted images (ceiling 0.92).
Within a cell, on the distorted images each metric was not trained on, the best, TOPIQ-FR, reaches 0.57 (ceiling 0.89) and a single observer in 60\% of the cells, and the other metrics 0.25--0.51.
On the test split TOPIQ-FR reaches 0.72 within a cell, but most of those cells come from KADID-10k, its training dataset.
\item \new{\textbf{The sensitivity is a more demanding test than the response.} Dividing the response and each metric by the RMSE removes the amplitude of the change, which a correlation with the response largely rewards.
Over all the distorted images and within a type the metrics fall markedly (DISTS from 0.78 to 0.60 over all the distorted test images), while the ceilings barely move, so the distance between the metrics and what the data allow grows.
Within a cell, where the amplitude varies little, the two give similar results, and PSNR, which measures only the amplitude, orders nothing (Sec.~S2 of the supplementary material).}
\item \textbf{Improving one component by training costs another.} Combinations of metrics trained with different
objectives move along a trade-off between the components that a single correlation hides, and tier B favours a moderate weight on cells.
\item \textbf{How a metric is run changes its score as much as which metric it is.} The implementation and the size of
the input change a correlation by more than most differences between metrics, and random splits by distorted image and testing on
the training datasets inflate it.
\end{itemize}
The labels, the splits and the code are released at \url{https://github.com/Rietta5/uib-benchmark}.

\section*{Supplementary material}
Table~S1 of the supplementary material gives the three ceilings, with the best and the median Spearman of the 21 metrics, within each of the 399 cells of tier A with more than four distorted images, ordered by amplitude and with the datasets that contribute to each cell.
It shows at which distortions and amplitudes the metrics are still far from what the data allow, and where the human scores themselves leave nothing to explain (\ref{app:ceilings}).
\new{Its Section~S2 repeats the results of tier A for the sensitivity $S = R/\mathrm{RMSE}$ instead of the response: the benchmark, the ceilings, the human baselines and the trained combinations (Tables~S2--S7 and Figs.~S1--S3).}

\section*{Acknowledgments}
This work was supported in part by MICINN/FEDER/UE under Grants PID2020-118071GB-I00, PDC2021-121522-C21 and PID2023-152133NB-I00, in part by the BBVA under the grant Vision for Neural Networks (VIS4NN), Programa Fundamentos de la ciencia 2022, and in part by Generalitat Valenciana under Projects GV/2021/074, CIPROM/2021/056, CIAPOT/2021/9 and CIACIF/2023/223.
Some computer resources were provided by Artemisa, funded by the European Union ERDF and Comunitat Valenciana, with the technical support of the Instituto de Física Corpuscular, IFIC (CSIC-UV).

\appendix
\section{Benchmark on all the distorted images}
\label{app:benchmark}
Tables~\ref{tab:app_resp}, \ref{tab:app_resp_pearson} and~\ref{tab:app_sens} evaluate the 21 metrics on all the distorted images, not only the test split: the single metrics are not trained on our splits, and the test split leaves only 3--5 references in
several datasets, too few to test differences between metrics.
On tier A these tables include the distorted training images of the trained combinations, which are marked as trained.
Table~\ref{tab:app_resp} is the correlation with the response on the pooled columns of tier A and B, Table~\ref{tab:app_sens} the correlation with the
sensitivity ($D/\mathrm{RMSE}$ of the metric against $S = R/\mathrm{RMSE}$), which asks whether a metric is sensitive to
the same changes per unit of energy, and Table~\ref{tab:app_resp_pearson} the correlation with the response with Pearson
instead of Spearman.
The sensitivity needs a metric that is zero for identical images.
A-FINE has no such zero and is left out of Table~\ref{tab:app_sens}.
The trained combinations have none either: they are sums of metrics transformed to normal scores, A-FINE among them, with a constant, so their $D$ has an arbitrary level and their rows in Table~\ref{tab:app_sens} are given only for completeness and should not be read as a sensitivity.
The orderings within each dataset are given once, on the test split, in Table~\ref{tab:benchmark_b}, and the correlation with the sensitivity is given per dataset here because it has no counterpart in the main text.

\begin{table}[p]
\centering\footnotesize
\caption{Correlation with the response. Spearman between metric and response over the distorted images of each dataset. UIB A: tier A pooled on the JOD scale. A$_w$: the same with the same weight for every distortion type. B: mean of the correlations within each dataset of the table, of both tiers (never pooled), so it includes PieAPP but not BAPPS, which is scored by agreement with its judges (Table~\ref{tab:benchmark_b}). Rows: published metrics ordered by UIB A, best last, then the trained combinations. Bold: published metrics indistinguishable from the best published metric of the column, the trained combinations not counted (paired bootstrap over references, or BAPPS triplets and pairs, one-sided, Holm correction, $\alpha = 0.05$). $^*$: trained or tuned on that dataset or on one inside the column, also when only on a split disjoint from the one used here (PieAPP, BAPPS 2AFC, Sec.~\ref{sec:contamination}). Trained: the combinations of Sec.~\ref{sec:training}, trained on the training split of tier A, so on tier A these columns include their distorted training images. The orderings within each dataset are in Table~\ref{tab:benchmark_b} (test split). Images as released. ColorVideoVDP with the geometry of each experiment.}
\label{tab:app_resp}
\begin{tabular}{lccc}
\toprule
Metric & UIB A & UIB A$_w$ & UIB B \\
\midrule
CW-SSIM & 0.51 & 0.30 & 0.51 \\
SSIM & 0.52 & 0.34 & 0.54 \\
VIF & 0.53 & 0.28 & 0.57 \\
PSNR & 0.57 & 0.38 & 0.48 \\
PerceptNet (bio) & 0.61 & 0.33 & 0.54 \\
NLPD (2017) & 0.63$^*$ & 0.36$^*$ & 0.62$^*$ \\
NLPD (2016) & 0.65 & 0.37 & 0.61 \\
MAD & 0.65 & 0.47 & 0.59 \\
LPIPS-VGG & 0.65 & 0.53 & 0.62 \\
MS-SSIM & 0.66 & 0.40 & 0.63 \\
PerceptNet & 0.68$^*$ & 0.40$^*$ & 0.59$^*$ \\
GMSD & 0.69$^*$ & 0.41$^*$ & 0.63$^*$ \\
FSIM & 0.70$^*$ & 0.41$^*$ & 0.66$^*$ \\
ColorVideoVDP & 0.72$^*$ & 0.46$^*$ & 0.65$^*$ \\
VSI & 0.72$^*$ & 0.46$^*$ & 0.64$^*$ \\
ST-LPIPS & 0.74 & 0.67 & 0.65 \\
LPIPS & 0.76 & 0.63 & 0.66 \\
DISTS & 0.78$^*$ & 0.72$^*$ & 0.67$^*$ \\
PieAPP (metric) & 0.84$^*$ & \textbf{0.80$^*$} & \textbf{0.73$^*$} \\
A-FINE & \textbf{0.86$^*$} & 0.77$^*$ & 0.62$^*$ \\
TOPIQ-FR & \textbf{0.87$^*$} & 0.69$^*$ & \textbf{0.71$^*$} \\
Trained, $R$ & 0.93$^*$ & 0.87$^*$ & 0.78$^*$ \\
Trained, $R$ + 3 cells & 0.93$^*$ & 0.85$^*$ & 0.78$^*$ \\
Trained, cells & 0.87$^*$ & 0.71$^*$ & 0.77$^*$ \\
\bottomrule
\end{tabular}
\end{table}

\begin{table}[p]
\centering\footnotesize
\caption{Correlation with the response, Pearson. Pearson correlation, without any fit (linear in the raw values of the metric), instead of Spearman. Everything else as in Table~\ref{tab:app_resp}. UIB A: tier A pooled on the JOD scale. A$_w$: the same with the same weight for every distortion type (weighted Pearson). B: mean of the correlations within each dataset of the table, of both tiers (never pooled), so it includes PieAPP but not BAPPS, which is scored by agreement with its judges (Table~\ref{tab:benchmark_b}). Rows: published metrics ordered by UIB A, best last, then the trained combinations. Bold: published metrics indistinguishable from the best published metric of the column, the trained combinations not counted (paired bootstrap over references, or BAPPS triplets and pairs, one-sided, Holm correction, $\alpha = 0.05$). $^*$: trained or tuned on that dataset or on one inside the column, also when only on a split disjoint from the one used here (PieAPP, BAPPS 2AFC, Sec.~\ref{sec:contamination}). Trained: the combinations of Sec.~\ref{sec:training}, trained on the training split of tier A, so on tier A these columns include their distorted training images. The orderings within each dataset are in Table~\ref{tab:benchmark_b} (test split). Images as released. ColorVideoVDP with the geometry of each experiment.}
\label{tab:app_resp_pearson}
\begin{tabular}{lccc}
\toprule
Metric & UIB A & UIB A$_w$ & UIB B \\
\midrule
CW-SSIM & 0.29 & 0.10 & 0.45 \\
MS-SSIM & 0.33 & 0.08 & 0.53 \\
NLPD (2017) & 0.40$^*$ & 0.11$^*$ & 0.58$^*$ \\
PerceptNet (bio) & 0.40 & 0.13 & 0.51 \\
NLPD (2016) & 0.43 & 0.13 & 0.57 \\
SSIM & 0.49 & 0.29 & 0.50 \\
PerceptNet & 0.49$^*$ & 0.19$^*$ & 0.57$^*$ \\
VSI & 0.52$^*$ & 0.32$^*$ & 0.54$^*$ \\
VIF & 0.53 & 0.30 & 0.56 \\
FSIM & 0.54$^*$ & 0.30$^*$ & 0.59$^*$ \\
PSNR & 0.55 & 0.37 & 0.47 \\
GMSD & 0.61$^*$ & 0.33$^*$ & 0.59$^*$ \\
MAD & 0.63 & 0.46 & 0.58 \\
ColorVideoVDP & 0.66$^*$ & 0.41$^*$ & 0.59$^*$ \\
LPIPS-VGG & 0.68 & 0.56 & 0.63 \\
ST-LPIPS & 0.71 & 0.67 & 0.61 \\
LPIPS & 0.73 & 0.65 & 0.63 \\
PieAPP (metric) & 0.77$^*$ & 0.76$^*$ & 0.69$^*$ \\
A-FINE & 0.77$^*$ & 0.55$^*$ & 0.55$^*$ \\
DISTS & 0.79$^*$ & 0.73$^*$ & 0.68$^*$ \\
TOPIQ-FR & 0.87$^*$ & 0.70$^*$ & 0.72$^*$ \\
Trained, $R$ & \textbf{0.92$^*$} & \textbf{0.86$^*$} & 0.77$^*$ \\
Trained, $R$ + 3 cells & 0.91$^*$ & 0.85$^*$ & \textbf{0.78$^*$} \\
Trained, cells & 0.87$^*$ & 0.73$^*$ & 0.76$^*$ \\
\bottomrule
\end{tabular}
\end{table}

\begin{table}[p]
\centering\scriptsize
\setlength{\tabcolsep}{2.6pt}
\caption{Correlation with the sensitivity. Spearman between the sensitivity of the metric, $D/\mathrm{RMSE}$, and the human one, $S = R/\mathrm{RMSE}$ (RMSE of the released distorted images), over the distorted images of each dataset. $D$ is the metric as a distance that is zero for identical images: $1-x$ for SSIM, MS-SSIM, FSIM, VIF, VSI, CW-SSIM and TOPIQ-FR, $10-\mathrm{JOD}$ for ColorVideoVDP. PSNR: $D=\mathrm{RMSE}$, constant sensitivity. A-FINE has no zero for identical images (most of its values are negative), so it has no sensitivity. Grey: datasets without a zero at the reference, where $S$ has no meaning. CIFAR-30 has one nominal RMSE (close to the response). BAPPS has no response per image. UIB A: tier A pooled on the JOD scale. A$_w$: the same with the same weight for every distortion type. B: mean over the nine datasets with a zero at the reference, the eight of tier A and CIFAR-30. Rows: published metrics ordered by UIB A, best last, then the trained combinations. Bold: published metrics indistinguishable from the best published metric of the column, the trained combinations not counted (paired bootstrap over references, or BAPPS triplets and pairs, one-sided, Holm correction, $\alpha = 0.05$). $^*$: trained or tuned on that dataset or on one inside the column, also when only on a split disjoint from the one used here (PieAPP, BAPPS 2AFC, Sec.~\ref{sec:contamination}). Trained: the combinations of Sec.~\ref{sec:training}, trained on the training split of tier A, so on tier A these columns include their distorted training images. Images as released. ColorVideoVDP with the geometry of each experiment.}
\label{tab:app_sens}
\resizebox{\textwidth}{!}{\begin{tabular}{lccc|cccccccccccccc}
\toprule
Metric & \multicolumn{3}{c}{UIB} & TID13 & LIVE & KADID & CSIQ & RAID & PieAPP & KonFiG & CID:GD & TID08 & PIPAL & CID:IQ$_{50}$ & CID:IQ$_{100}$ & CIFAR & CCEID \\ \cmidrule(lr){2-4}
 & A & A$_w$ & B & & & & & & & & & & & & & & \\
\midrule
CW-SSIM & 0.15 & -0.11 & 0.19 & 0.55 & 0.43 & 0.19 & 0.44 & -0.09 & -0.53 & 0.25 & 0.27 & \textcolor{gray}{0.20} & \textcolor{gray}{-0.04} & \textcolor{gray}{0.01} & \textcolor{gray}{0.01} & -- & \textcolor{gray}{\textbf{0.18}} \\
PerceptNet (bio) & 0.35 & 0.16 & 0.23 & 0.54 & 0.47 & 0.51 & 0.62 & -0.26 & 0.00 & 0.12 & 0.05 & \textcolor{gray}{0.66} & \textcolor{gray}{0.26} & \textcolor{gray}{-0.52} & \textcolor{gray}{-0.54} & 0.04 & \textcolor{gray}{\textbf{0.17}} \\
MS-SSIM & 0.38 & 0.06 & 0.29 & 0.66 & 0.63 & 0.56 & 0.59 & -0.31 & -0.34 & 0.47 & 0.06 & \textcolor{gray}{0.29} & \textcolor{gray}{-0.11} & \textcolor{gray}{\textbf{0.37}} & \textcolor{gray}{\textbf{0.34}} & -- & \textcolor{gray}{0.13} \\
NLPD (2016) & 0.39 & 0.20 & 0.33 & 0.57 & 0.52 & 0.57 & 0.66 & -0.55 & 0.11 & 0.46 & -0.04 & \textcolor{gray}{0.70} & \textcolor{gray}{0.45} & \textcolor{gray}{-0.52} & \textcolor{gray}{-0.55} & \textbf{0.67} & \textcolor{gray}{0.01} \\
SSIM & 0.40 & 0.33 & 0.39 & 0.42 & 0.67 & 0.45 & 0.45 & 0.16 & 0.38 & \textbf{0.46} & -0.04 & \textcolor{gray}{0.25} & \textcolor{gray}{0.02} & \textcolor{gray}{0.09} & \textcolor{gray}{0.02} & \textbf{0.60} & \textcolor{gray}{\textbf{0.34}} \\
NLPD (2017) & 0.41$^*$ & 0.20$^*$ & 0.32$^*$ & 0.63$^*$ & 0.56 & 0.58 & 0.65 & -0.45 & 0.05 & 0.48 & 0.05 & \textcolor{gray}{0.70$^*$} & \textcolor{gray}{0.40} & \textcolor{gray}{-0.51} & \textcolor{gray}{-0.54} & -- & \textcolor{gray}{0.02} \\
VSI & 0.43$^*$ & 0.25$^*$ & 0.42$^*$ & 0.75$^*$ & 0.58 & 0.57 & 0.65 & -0.37 & 0.33 & 0.52 & 0.16 & \textcolor{gray}{0.31$^*$} & \textcolor{gray}{-0.05} & \textcolor{gray}{\textbf{0.39}} & \textcolor{gray}{\textbf{0.41}} & 0.56 & \textcolor{gray}{0.07} \\
FSIM & 0.46$^*$ & 0.29$^*$ & 0.48$^*$ & 0.72$^*$ & 0.75 & 0.58 & 0.65 & -0.47 & 0.56 & \textbf{0.52} & 0.21 & \textcolor{gray}{0.38$^*$} & \textcolor{gray}{0.26} & \textcolor{gray}{\textbf{0.29}} & \textcolor{gray}{\textbf{0.30}} & \textbf{0.81} & \textcolor{gray}{0.11} \\
PerceptNet & 0.46$^*$ & 0.31$^*$ & 0.31$^*$ & 0.66$^*$ & 0.53 & 0.61 & 0.69 & -0.27 & 0.23 & 0.29 & 0.05 & \textcolor{gray}{\textbf{0.77$^*$}} & \textcolor{gray}{0.54} & \textcolor{gray}{-0.61} & \textcolor{gray}{-0.64} & 0.01 & \textcolor{gray}{0.00} \\
VIF & 0.47 & 0.47 & 0.43 & 0.48 & 0.59 & 0.53 & 0.66 & 0.18 & 0.65 & 0.42 & -0.02 & \textcolor{gray}{0.70} & \textcolor{gray}{\textbf{0.77}} & \textcolor{gray}{-0.44} & \textcolor{gray}{-0.48} & -- & \textcolor{gray}{\textbf{0.30}} \\
MAD & 0.50 & 0.56 & 0.45 & 0.48 & 0.63 & 0.49 & 0.59 & 0.51 & 0.70 & \textbf{0.51} & 0.05 & \textcolor{gray}{0.67} & \textcolor{gray}{0.61} & \textcolor{gray}{-0.43} & \textcolor{gray}{-0.46} & 0.09 & \textcolor{gray}{0.03} \\
LPIPS-VGG & 0.53 & 0.58 & 0.59 & 0.52 & 0.50 & 0.54 & 0.62 & \textbf{0.83} & 0.75 & 0.55 & 0.22 & \textcolor{gray}{0.56} & \textcolor{gray}{0.63} & \textcolor{gray}{-0.41} & \textcolor{gray}{-0.47} & \textbf{0.76} & \textcolor{gray}{\textbf{0.22}} \\
GMSD & 0.57$^*$ & 0.40$^*$ & 0.45$^*$ & 0.69$^*$ & \textbf{0.82$^*$} & 0.72 & \textbf{0.77$^*$} & -0.53 & 0.33 & \textbf{0.57} & 0.01 & \textcolor{gray}{0.50$^*$} & \textcolor{gray}{0.17} & \textcolor{gray}{0.06} & \textcolor{gray}{0.05} & 0.63 & \textcolor{gray}{0.15} \\
ST-LPIPS & 0.57 & 0.58 & 0.56 & 0.59 & 0.66 & 0.54 & 0.63 & \textbf{0.86} & 0.58 & 0.57 & \textbf{0.29} & \textcolor{gray}{0.23} & \textcolor{gray}{0.21} & \textcolor{gray}{\textbf{0.33}} & \textcolor{gray}{0.27} & 0.34 & \textcolor{gray}{0.09} \\
ColorVideoVDP & 0.61$^*$ & 0.57$^*$ & 0.50$^*$ & 0.71$^*$ & \textbf{0.79$^*$} & 0.72 & 0.75 & -0.44 & 0.66 & \textbf{0.61} & 0.03 & \textcolor{gray}{0.62} & \textcolor{gray}{0.41} & \textcolor{gray}{-0.09} & \textcolor{gray}{0.22} & \textbf{0.63} & \textcolor{gray}{-0.09} \\
DISTS & 0.63$^*$ & 0.70$^*$ & 0.63$^*$ & 0.51 & 0.67 & 0.64$^*$ & 0.68 & \textbf{0.85} & \textbf{0.80} & 0.47 & \textbf{0.44} & \textcolor{gray}{0.54} & \textcolor{gray}{0.70} & \textcolor{gray}{-0.39} & \textcolor{gray}{-0.45} & 0.60 & \textcolor{gray}{\textbf{0.11}} \\
LPIPS & 0.64 & 0.62 & 0.61 & 0.62 & 0.75 & 0.66 & \textbf{0.75} & 0.82 & 0.61 & 0.56 & \textbf{0.34} & \textcolor{gray}{0.41} & \textcolor{gray}{0.36} & \textcolor{gray}{-0.04} & \textcolor{gray}{-0.10} & 0.37 & \textcolor{gray}{\textbf{0.33}} \\
PieAPP (metric) & 0.74$^*$ & \textbf{0.78$^*$} & \textbf{0.68$^*$} & 0.76 & 0.74 & 0.73 & 0.62 & \textbf{0.82} & \textbf{0.84$^*$} & \textbf{0.59} & \textbf{0.33} & \textcolor{gray}{0.51} & \textcolor{gray}{0.54} & \textcolor{gray}{0.00} & \textcolor{gray}{-0.03} & -- & \textcolor{gray}{\textbf{-0.03}} \\
TOPIQ-FR & \textbf{0.82$^*$} & \textbf{0.79$^*$} & \textbf{0.65$^*$} & \textbf{0.84} & \textbf{0.79} & \textbf{0.90$^*$} & \textbf{0.80} & \textbf{0.81} & \textbf{0.83} & \textbf{0.53} & 0.20 & \textcolor{gray}{0.67} & \textcolor{gray}{0.52} & \textcolor{gray}{-0.34} & \textcolor{gray}{-0.39} & 0.18 & \textcolor{gray}{-0.06} \\
Trained, $R$ & 0.85$^*$ & 0.82$^*$ & 0.75$^*$ & 0.84$^*$ & 0.90$^*$ & 0.91$^*$ & 0.86$^*$ & 0.86$^*$ & 0.77$^*$ & 0.54$^*$ & 0.38$^*$ & \textcolor{gray}{0.66} & \textcolor{gray}{0.53} & \textcolor{gray}{0.03} & \textcolor{gray}{-0.04} & -- & \textcolor{gray}{-0.04} \\
Trained, $R$ + 3 cells & 0.84$^*$ & 0.82$^*$ & 0.75$^*$ & 0.83$^*$ & 0.89$^*$ & 0.90$^*$ & 0.86$^*$ & 0.87$^*$ & 0.78$^*$ & 0.53$^*$ & 0.37$^*$ & \textcolor{gray}{0.68} & \textcolor{gray}{0.56} & \textcolor{gray}{-0.04} & \textcolor{gray}{-0.06} & -- & \textcolor{gray}{-0.05} \\
Trained, cells & 0.54$^*$ & 0.35$^*$ & 0.48$^*$ & 0.69$^*$ & 0.72$^*$ & 0.61$^*$ & 0.64$^*$ & 0.11$^*$ & 0.06$^*$ & 0.65$^*$ & 0.37$^*$ & \textcolor{gray}{0.08} & \textcolor{gray}{-0.23} & \textcolor{gray}{0.84} & \textcolor{gray}{0.83} & -- & \textcolor{gray}{0.21} \\
\bottomrule
\end{tabular}}
\end{table}

\clearpage

\section{Results per dataset}
\label{app:perdb}
\begin{figure}[t]
\centering
\includegraphics[width=\linewidth]{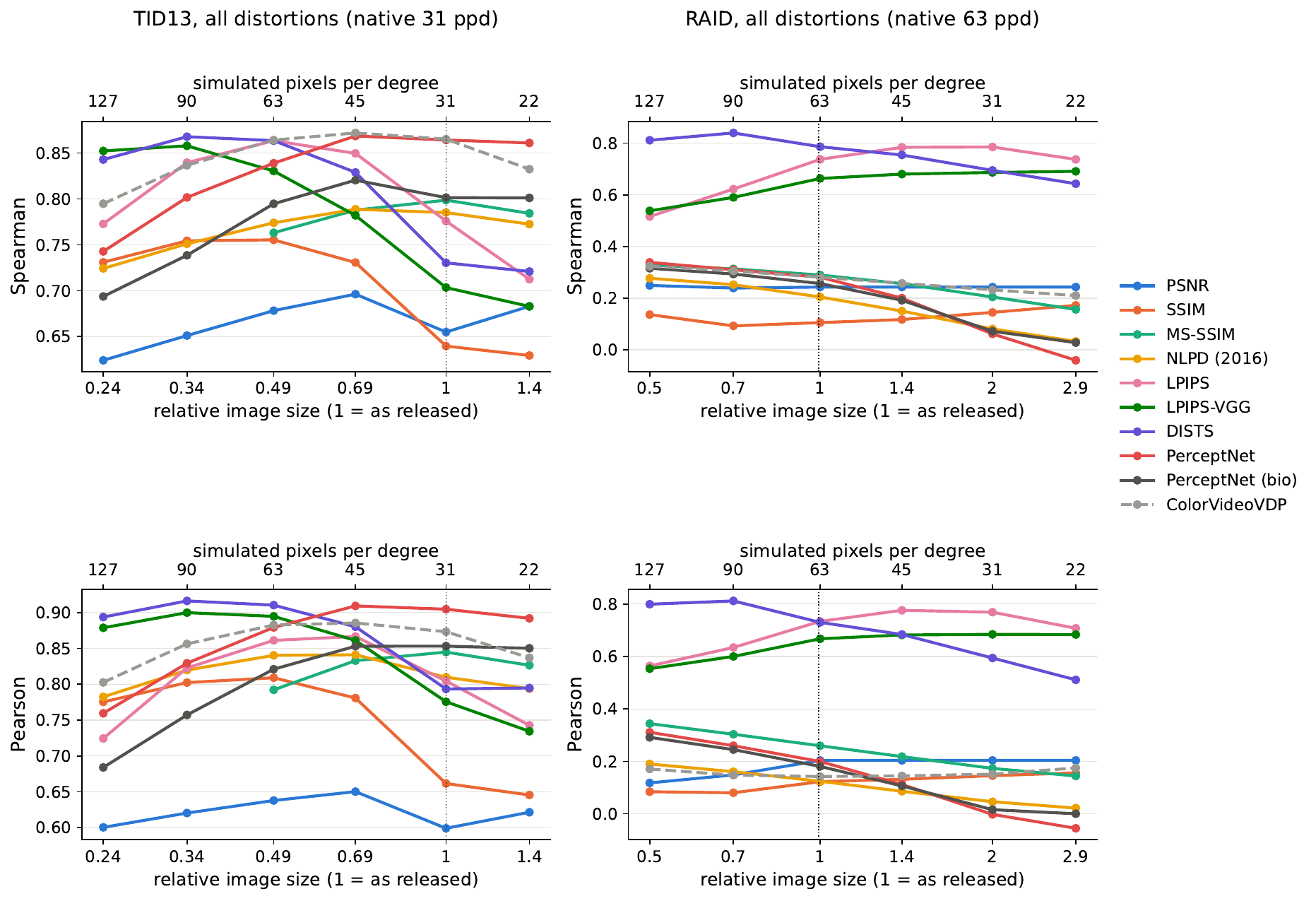}
\caption{Correlation of the metrics with human scores as a function of simulated viewing distance, all distortions.
Bottom axis: relative image size (1 = as released), top axis: simulated pixels per degree.
Top row Spearman, bottom row Pearson.
ColorVideoVDP (dashed) is not resampled: it receives the display geometry.}
\label{fig:scale_sweep}
\end{figure}

Table~\ref{tab:ceilings} gives the ceilings and the best metric of every dataset of tier A.
Four datasets of tier A were seen at a known angular size: LIVE (30\,ppd), TID13 (31\,ppd), CSIQ (45\,ppd) and RAID (63\,ppd).
Figure~\ref{fig:scale_sweep} checks how the angular size changes the metrics on TID13 and RAID, which add Gaussian noise to the same references at angular sizes that differ by a factor of two.
Table~\ref{tab:benchmark_b} then gives the orderings within every dataset, of both tiers.

\begin{table}[t]
\centering\small
\caption{Ceilings of the correlation with the response ($r_{\max}$, median over groups) and, in brackets, the best of the 21 metrics in the same groups (Spearman, median over groups), tier A of the UIB, all distorted images (metrics trained on a dataset included, the combinations trained on tier A excluded). Ceiling from measurement noise / against a different experiment (adding the disagreement between experiments measured on every anchor between datasets, Sec.~\ref{sec:labs}), for one dataset as for several. $\dagger$: standard errors imputed (Sec.~\ref{sec:noise}).}
\label{tab:ceilings}
\begin{tabular}{lccc}
\toprule
 & Global & Within type & Within type $\times$ level \\
\midrule
Tier A, pooled & 0.99/0.92 (0.87) & 0.99/0.95 (0.89) & 0.95/0.86 (0.68) \\
\midrule
TID13 & 0.99/0.94 (0.93) & 0.99/0.95 (0.93) & 0.91/0.85 (0.62) \\
KADID-10k & 0.99/0.91 (0.98) & 0.98/0.94 (0.96) & 0.88/0.69 (0.81) \\
LIVE & 1.00/0.94 (0.98) & 1.00/0.97 (0.97) & 0.96/0.89 (0.81) \\
CSIQ$^\dagger$ & 0.99/0.93 (0.97) & 0.99/0.96 (0.97) & 0.89/0.76 (0.67) \\
RAID & 0.95/0.87 (0.82) & 0.95/0.92 (0.88) & 0.70/0.51 (0.19) \\
PieAPP$^\dagger$ & 0.99/0.90 (0.81) & 0.99/0.94 (0.83) & 0.98/0.94 (0.81) \\
KonFiG-IQA$^\dagger$ & 0.99/0.92 (0.76) & 0.99/0.96 (0.86) & 0.92/0.79 (0.32) \\
CID:GD$^\dagger$ & 0.99/0.95 (0.54) & 0.98/0.95 (0.46) & 0.97/0.94 (0.30) \\
\bottomrule
\end{tabular}
\end{table}

\paragraph{Metrics and the angular size} Deep-feature metrics work best at a smaller image size than the one the
observers saw.
We simulated viewing TID13 (31\,ppd) and RAID (63\,ppd) from 22 to 127\,ppd by resampling both images, while
ColorVideoVDP receives the display geometry with the native images (Fig.~\ref{fig:scale_sweep}).
Models calibrated in visual degrees (PerceptNet, ColorVideoVDP) correlate best with TID13 near its true geometry,
whereas LPIPS and DISTS peak with the images reduced to 0.3--0.5 of their size (DISTS: Spearman 0.73 over all the distorted images at the released size,
0.86 at 63\,ppd, Fig.~\ref{fig:scale_sweep}).
LPIPS was trained on 64$\times$64 patches~\cite{zhang2018unreasonable}, which may set the scale at which it works best.
The advantage of the deep-feature metrics on RAID (LPIPS, LPIPS-VGG, DISTS, ST-LPIPS, the PieAPP metric and TOPIQ-FR, 0.66--0.82 in
Table~\ref{tab:benchmark_b}, against 0.21--0.58 for the others, A-FINE among them at 0.39)
holds at every simulated distance: it comes from RAID's geometric distortions, not from its viewing geometry.
For Gaussian noise alone most metrics lie between 0.85 and 0.93 at most sizes, and the bio-fitted PerceptNet lower (0.68--0.78).

\begin{table*}[t]
\centering\scriptsize
\setlength{\tabcolsep}{2.6pt}
\caption{Orderings within each dataset, test split: Spearman between metric and response over all the distorted images of the dataset, each with the same weight (Sec.~\ref{sec:weights}). For tier-A datasets the response is that of the UIB, whose factor $\beta$ does not change an ordering. BAPPS: 2AFC agreement with the judges averaged over the six validation sets (human ceiling 0.74) and average precision of the JND test. $^*$ the metric was trained or tuned on that dataset (LPIPS, LPIPS-VGG and ST-LPIPS on BAPPS, DISTS and TOPIQ-FR on KADID-10k, PerceptNet and NLPD (2017) on TID08, FSIM and VSI tuned on part of TID08, the constant of GMSD chosen on LIVE, CSIQ and TID08, ColorVideoVDP on UPIQ, which contains TID13 and LIVE, A-FINE on TID13, KADID-10k and PIPAL, PieAPP on the training split of PieAPP, and the stimuli of TID08 are in TID13). Trained: combinations of 20 metrics trained on the training split of tier A, undefined on CIFAR-30, where some of those metrics are not defined. Rows: published metrics ordered by their mean over the datasets, best last, then the trained combinations. Bold: published metrics indistinguishable from the best published metric of the column, the trained combinations not counted (paired bootstrap of the difference, resampling references, or BAPPS triplets and pairs, one-sided, Holm, $\alpha = 0.05$). CIFAR-30 has a single RMSE: the PSNR ordering is the noise realisation.}
\label{tab:benchmark_b}
\resizebox{\textwidth}{!}{\begin{tabular}{lcccccccccccccccc}
\toprule
Metric & TID13 & LIVE & KADID & CSIQ & RAID & PieAPP & KonFiG & CID:GD & TID08 & PIPAL & CID:IQ$_{50}$ & CID:IQ$_{100}$ & CIFAR & CCEID & 2AFC & JND \\
\midrule
PSNR & 0.68 & 0.91 & 0.66 & 0.79 & 0.33 & 0.35 & \textbf{0.59} & \textbf{0.42} & 0.59 & 0.41 & 0.62 & 0.68 & -0.40 & \textbf{-0.21} & 0.63 & 0.48 \\
CW-SSIM & 0.64 & 0.83 & 0.59 & 0.76 & 0.58 & 0.29 & 0.54 & \textbf{0.38} & 0.60 & 0.26 & 0.51 & 0.58 & -- & \textbf{-0.14} & 0.60 & 0.42 \\
PerceptNet (bio) & 0.79 & \textbf{0.95} & 0.77 & 0.90 & 0.41 & 0.21 & 0.48 & \textbf{0.42} & 0.83 & 0.37 & 0.81 & \textbf{0.85} & \textbf{-0.39} & \textbf{-0.26} & 0.60 & 0.43 \\
A-FINE & 0.88$^*$ & 0.96 & 0.92$^*$ & 0.92 & 0.39 & 0.57 & \textbf{0.63} & 0.32 & \textbf{0.91$^*$} & 0.68$^*$ & 0.65 & 0.48 & -0.33 & \textbf{-0.30} & 0.63 & 0.27 \\
SSIM & 0.61 & 0.93 & 0.57 & 0.81 & 0.21 & 0.40 & 0.50 & \textbf{0.43} & 0.66 & 0.51 & 0.69 & 0.60 & \textbf{0.77} & \textbf{0.02} & 0.61 & 0.46 \\
PerceptNet & 0.84$^*$ & 0.95 & 0.83 & 0.96 & 0.40 & 0.32 & 0.54 & \textbf{0.44} & 0.91$^*$ & 0.52 & 0.85 & \textbf{0.82} & \textbf{0.06} & \textbf{-0.41} & 0.62 & 0.47 \\
LPIPS-VGG & 0.68 & 0.95 & 0.69 & 0.88 & \textbf{0.66} & 0.63 & \textbf{0.62} & \textbf{0.49} & 0.67 & 0.59 & 0.53 & 0.36 & \textbf{0.72} & \textbf{-0.11} & 0.68$^*$ & 0.60 \\
MAD & 0.80 & \textbf{0.95} & 0.70 & 0.92 & 0.41 & 0.52 & \textbf{0.64} & \textbf{0.41} & 0.78 & 0.62 & 0.75 & 0.76 & \textbf{0.15} & \textbf{-0.01} & 0.65 & 0.47 \\
VIF & 0.61 & 0.96 & 0.63 & 0.91 & 0.42 & 0.33 & 0.49 & \textbf{0.49} & 0.71 & 0.57 & 0.73 & 0.69 & -- & \textbf{0.34} & 0.61 & 0.41 \\
NLPD (2017) & 0.75$^*$ & 0.95 & 0.75 & 0.93 & 0.39 & 0.40 & 0.56 & \textbf{0.52} & 0.85$^*$ & 0.48 & 0.80 & 0.74 & -- & \textbf{-0.13} & 0.60 & 0.44 \\
NLPD (2016) & 0.71 & 0.95 & 0.79 & 0.92 & 0.33 & 0.39 & 0.59 & \textbf{0.49} & 0.83 & 0.48 & 0.76 & 0.72 & \textbf{0.78} & \textbf{-0.07} & 0.61 & 0.45 \\
LPIPS & 0.79 & 0.92 & 0.80 & 0.92 & \textbf{0.71} & 0.63 & \textbf{0.59} & \textbf{0.52} & 0.76 & 0.61 & 0.73 & \textbf{0.62} & \textbf{0.46} & \textbf{-0.22} & \textbf{0.70$^*$} & 0.59 \\
MS-SSIM & 0.74 & 0.95 & 0.80 & 0.90 & 0.44 & 0.45 & \textbf{0.61} & \textbf{0.46} & 0.82 & 0.57 & 0.80 & 0.78 & -- & \textbf{-0.11} & -- & -- \\
DISTS & 0.70 & 0.96 & 0.80$^*$ & 0.92 & \textbf{0.82} & 0.69 & \textbf{0.55} & \textbf{0.52} & 0.67 & 0.59 & 0.74 & 0.63 & \textbf{0.44} & \textbf{-0.07} & 0.69 & \textbf{0.63} \\
VSI & 0.88$^*$ & 0.95 & 0.88 & 0.92 & 0.45 & 0.55 & \textbf{0.69} & \textbf{0.44} & 0.90$^*$ & 0.56 & 0.68 & 0.78 & \textbf{0.48} & \textbf{-0.18} & 0.65 & 0.50 \\
GMSD & 0.74$^*$ & 0.96$^*$ & 0.83 & 0.94$^*$ & 0.43 & 0.49 & \textbf{0.63} & \textbf{0.47} & 0.85$^*$ & 0.59 & 0.76 & 0.75 & \textbf{0.70} & \textbf{-0.03} & 0.61 & 0.43 \\
ST-LPIPS & 0.79 & 0.88 & 0.77 & 0.87 & \textbf{0.79} & 0.73 & \textbf{0.66} & \textbf{0.51} & 0.70 & 0.65 & 0.83 & \textbf{0.76} & \textbf{0.33} & \textbf{-0.15} & \textbf{0.70$^*$} & 0.59 \\
FSIM & 0.81$^*$ & 0.96 & 0.84 & 0.91 & 0.33 & 0.52 & \textbf{0.62} & \textbf{0.47} & 0.86$^*$ & 0.61 & 0.75 & 0.81 & \textbf{0.92} & \textbf{-0.05} & 0.64 & 0.50 \\
ColorVideoVDP & 0.85$^*$ & 0.95$^*$ & 0.84 & 0.91 & 0.44 & 0.49 & \textbf{0.66} & \textbf{0.47} & 0.83 & 0.58 & 0.87 & 0.86 & \textbf{0.77} & \textbf{-0.09} & 0.64 & 0.49 \\
PieAPP (metric) & \textbf{0.90} & 0.91 & 0.85 & 0.88 & \textbf{0.76} & \textbf{0.84$^*$} & \textbf{0.64} & \textbf{0.40} & 0.87 & \textbf{0.73} & 0.78 & 0.81 & -- & \textbf{-0.49} & 0.66 & 0.43 \\
TOPIQ-FR & \textbf{0.92} & \textbf{0.97} & \textbf{0.98$^*$} & \textbf{0.97} & \textbf{0.74} & 0.65 & \textbf{0.66} & \textbf{0.48} & \textbf{0.93} & \textbf{0.74} & \textbf{0.94} & \textbf{0.91} & \textbf{0.39} & \textbf{-0.20} & 0.69 & 0.56 \\
Trained, $R$ & 0.93$^*$ & 0.98$^*$ & 0.97$^*$ & 0.96$^*$ & 0.88$^*$ & 0.77$^*$ & 0.69$^*$ & 0.42$^*$ & 0.93 & 0.76 & 0.93 & 0.88 & -- & -0.34 & 0.68 & 0.51 \\
Trained, $R$ + 3 cells & 0.93$^*$ & 0.97$^*$ & 0.97$^*$ & 0.96$^*$ & 0.91$^*$ & 0.77$^*$ & 0.69$^*$ & 0.44$^*$ & 0.93 & 0.76 & 0.94 & 0.90 & -- & -0.38 & 0.69 & 0.56 \\
Trained, cells & 0.92$^*$ & 0.98$^*$ & 0.97$^*$ & 0.96$^*$ & 0.76$^*$ & 0.68$^*$ & 0.68$^*$ & 0.48$^*$ & 0.93 & 0.76 & 0.94 & 0.91 & -- & -0.22 & 0.69 & 0.57 \\
\bottomrule
\end{tabular}}
\end{table*}

\paragraph{Single datasets} Within single datasets no metric wins everywhere, and in most of them several metrics
cannot be told apart from the best (Table~\ref{tab:benchmark_b}).
TOPIQ-FR, trained on KADID-10k, is in the best group of most of them.
LPIPS leads on BAPPS 2AFC, on which it was
trained, and DISTS on the JND test of BAPPS.
Two sets defeat every metric.
On CID:GD the best $\rho$ is 0.52 and all but A-FINE are statistically equivalent: its geometric distortions give RMSE
values of strong noise and responses near threshold, and no metric is invariant enough.
On CCEID no metric orders the preferences: the correlations are mostly negative on its 20 distorted test images and between 0.01
and 0.35 on all its 104 distorted images, since the metrics score a contrast enhancement as a
distortion while observers often prefer it.
On BAPPS 2AFC, LPIPS, trained on its training split, is closest to the human agreement on the distortions based on
convolutional neural networks and on colour, and TOPIQ-FR, ST-LPIPS or DISTS on the other four sets.
PSNR is close to it on the distortions based on convolutional neural networks (0.80 against 0.83, ceiling 0.84) but far on the traditional ones (0.56
against 0.75, ceiling 0.81).
On 2AFC data a model can also be evaluated by the likelihood of the judgements under a binomial model of the decision, which takes into account how many judgements each triplet received~\cite{hepburn2025evaluating}.

\clearpage
\section{Ceilings by distortion type and by cell}
\label{app:ceilings}
Table~\ref{tab:ceilings_types} gives the three ceilings of tier A globally, for every dataset and within every distortion type, and Table~S1 of the supplementary material within each of the 399 cells with more than four distorted images.
Next to them are the best and the median Spearman of the 21 metrics, leaving out in every group the metrics trained or tuned on one of its datasets.
In a small group the best metric is the maximum of 21 correlations and is biased upwards (for 21 independent random scores its median is 0.60 with 10 distorted images and 0.33 with 30), so the median over the metrics is the safer measure of how hard a group is.

A ceiling of 0.00 is not an error.
The reliability $1-\overline{\mathrm{se}^2}/\mathrm{var}(R)$ becomes negative when the measurement noise is as large as the spread of the responses within the group, that is, when the distorted images of a cell do not differ beyond their noise, and the ceiling is then set to zero.
The same holds against a different experiment, whose expected disagreement can exceed the spread of the cell (where the zero is also a consequence of the conservative form of that ceiling, Sec.~\ref{sec:ceilings}), and for the single observer when no variance is left after removing the noise.
In such a cell the data cannot say which distorted image is the more visible, and no correlation of a model with them means anything.
This happens mostly at the lowest levels, near threshold, and in types whose distorted images all look alike at a given amplitude.
In most of the 16 cells with a noise ceiling of zero the median metric is indeed close to zero, and only the best one stands out.
Where all the metrics agree, as at the first level of additive noise and of blur in CSIQ (median 0.36 and 0.40 with 30 distorted images), the zero more likely comes from the imputed standard errors of that dataset, which would then be too large.
A model that exceeded the noise ceiling systematically on its own training data would instead be fitting the noise.
This does not happen here: TOPIQ-FR and DISTS, trained on KADID-10k, exceed the noise ceiling in one of its 121 cells, as LPIPS does, which was not trained on it.

\paragraph{Which distortions are easy and which are hard for the metrics} Within a cell the amplitude \new{varies little}, and a metric has to tell how much each reference hides or reveals the same distortion.
The metrics do best on the distortions that add a signal to the reference, whose visibility depends on how much the texture of the reference masks it.
Quantization noise (median over the metrics 0.67), noise in colour components (0.56), additive Gaussian noise (0.55), JPEG2000 (0.53) and Gaussian blur (0.52) are ordered well, and the cells of LIVE better still (0.89).
In these types most metrics reach the single observer of the cell, and over all the cells the best metric does so in 86\% of them and the median metric in 46\%.
The metrics do worst on changes whose visibility is not their energy.
The global photometric changes are one group: contrast change (0.09) and mean shift (0.19).
The geometric changes are the other: non-eccentricity pattern noise, which moves small patches of the reference (0.15), rotation in RAID ($-0.15$) and in CID:GD ($-0.06$), scaling and translation in RAID (about 0), the lens distortions and the seam carving of CID:GD (0.17--0.26), and jitter and colour diffusion in KonFiG-IQA ($-0.15$ and $-0.64$).
A small rotation moves every pixel without looking like a degradation, and the metrics order the references by how much they change, not by how much the change shows.
Here even the best metric falls below the single observer, by 0.27--0.54 in the types of CID:GD and by 0.65 in colour diffusion.
For the metrics, the difficulty within cells is therefore a property of the type more than of the dataset.

{\scriptsize\setlength{\tabcolsep}{3pt}
\begin{longtable}{lrlcccccc}
\caption{Ceilings of tier A, globally (top) and within every distortion type pooled over datasets (shared types first, then those of one dataset). A type of one dataset that matches a canonical type appears only under the canonical name, so PieAPP has 2 shared and 29 own types (31). Type names of PieAPP as released, with two misspellings corrected (histogram, Tikhonov). Noise: ceiling from measurement noise. Exp.: ceiling against a different experiment (Sec.~\ref{sec:labs}). Obs.: a single observer against the mean of the others (Sec.~\ref{sec:ceilings}). Best and Median: best and median Spearman of the 21 metrics, without those trained or tuned on a dataset of the group. DB: datasets in the group, T TID13, L LIVE, K KADID-10k, C CSIQ, R RAID, P PieAPP, F KonFiG-IQA, G CID:GD. All distorted images, standard errors imputed where a dataset gives none. A ceiling of 0.00: the distorted images of the group do not differ beyond the noise, or beyond the expected disagreement between experiments (reliability below zero, \ref{app:ceilings}).}\label{tab:ceilings_types}\\
\toprule
Group & $n$ & DB & Noise & Exp. & Obs. & Best & Best metric & Median \\
\midrule
\endfirsthead
\toprule
Group & $n$ & DB & Noise & Exp. & Obs. & Best & Best metric & Median \\
\midrule
\endhead
\bottomrule
\endfoot
Tier A, pooled & 17\,446 & TLKCRPFG & 0.99 & 0.92 & 0.79 & 0.76 & LPIPS & 0.65 \\
TID13 & 3\,000 & T & 0.99 & 0.94 & 0.81 & 0.93 & TOPIQ-FR & 0.76 \\
LIVE & 779 & L & 1.00 & 0.94 & 0.90 & 0.98 & TOPIQ-FR & 0.94 \\
KADID-10k & 9\,805 & K & 0.99 & 0.91 & 0.76 & 0.87 & VSI & 0.78 \\
CSIQ & 866 & C & 0.99 & 0.93 & 0.94 & 0.97 & TOPIQ-FR & 0.92 \\
RAID & 864 & R & 0.95 & 0.87 & 0.52 & 0.82 & ST-LPIPS & 0.28 \\
PieAPP & 600 & P & 0.99 & 0.90 & 0.82 & 0.69 & DISTS & 0.32 \\
KonFiG-IQA & 1\,140 & F & 0.99 & 0.92 & 0.82 & 0.76 & TOPIQ-FR & 0.67 \\
CID:GD & 392 & G & 0.99 & 0.95 & 0.88 & 0.54 & DISTS & 0.36 \\
\midrule
Additive Gaussian noise & 1\,055 & TLKCRP & 0.98 & 0.90 & 0.72 & 0.90 & MAD & 0.85 \\
Change of colour saturation & 530 & TK & 0.96 & 0.81 & 0.49 & 0.78 & LPIPS & 0.72 \\
Colour quantization with dither & 530 & TK & 0.98 & 0.93 & 0.65 & 0.87 & NLPD (2016) & 0.80 \\
Contrast change & 646 & TKC & 0.97 & 0.92 & 0.61 & 0.82 & ST-LPIPS & 0.75 \\
Gaussian blur & 745 & TLKC & 0.99 & 0.93 & 0.86 & 0.96 & VIF & 0.91 \\
Image denoising & 530 & TK & 0.99 & 0.93 & 0.77 & 0.93 & VIF & 0.89 \\
Impulse noise & 530 & TK & 0.96 & 0.82 & 0.52 & 0.90 & NLPD (2016) & 0.87 \\
JPEG compression & 855 & TLKC & 0.99 & 0.95 & 0.88 & 0.94 & VIF & 0.91 \\
JPEG2000 compression & 989 & TLKCPF & 0.99 & 0.95 & 0.88 & 0.95 & VIF & 0.91 \\
Mean shift & 450 & TK & 0.91 & 0.87 & 0.34 & 0.76 & LPIPS & 0.63 \\
Multiplicative Gaussian noise & 650 & TKF & 0.98 & 0.92 & 0.71 & 0.89 & PieAPP (metric) & 0.84 \\
Noise in colour components & 530 & TK & 0.98 & 0.94 & 0.68 & 0.93 & NLPD (2016) & 0.89 \\
Non-eccentricity pattern noise & 530 & TK & 0.97 & 0.93 & 0.55 & 0.69 & LPIPS-VGG & 0.56 \\
Quantization noise & 530 & TK & 0.98 & 0.93 & 0.67 & 0.88 & MAD & 0.80 \\
Additive pink Gaussian noise (CSIQ) & 150 & C & 0.99 & 0.95 & 0.92 & 0.96 & TOPIQ-FR & 0.94 \\
Brighten (KADID-10k) & 405 & K & 0.99 & 0.96 & 0.77 & 0.94 & LPIPS & 0.92 \\
changeColorTemp (PieAPP) & 9 & P & 0.99 & 0.94 & 0.80 & 0.87 & ST-LPIPS & 0.68 \\
Chromatic aberrations (TID13) & 125 & T & 0.99 & 0.97 & 0.87 & 0.89 & DISTS & 0.85 \\
Colour block (KADID-10k) & 405 & K & 0.88 & 0.66 & 0.29 & 0.60 & LPIPS-VGG & 0.54 \\
Colour diffusion (KADID-10k) & 405 & K & 0.99 & 0.95 & 0.81 & 0.92 & VSI & 0.87 \\
Colour diffusion (KonFiG-IQA) & 120 & F & 0.99 & 0.95 & 0.80 & 0.53 & ColorVideoVDP & 0.24 \\
Colour saturation 2 (KADID-10k) & 325 & K & 0.98 & 0.92 & 0.65 & 0.90 & VSI & 0.80 \\
Colour shift (KADID-10k) & 405 & K & 0.99 & 0.95 & 0.75 & 0.78 & PerceptNet & 0.71 \\
Comfort noise (TID13) & 125 & T & 0.99 & 0.96 & 0.79 & 0.92 & TOPIQ-FR & 0.87 \\
comfortNoise (PieAPP) & 20 & P & 0.99 & 0.95 & 0.82 & 0.89 & LPIPS-VGG & 0.76 \\
compressiveSensing\_DanielYan (PieAPP) & 17 & P & 0.99 & 0.96 & 0.88 & 0.91 & MAD & 0.85 \\
Darken (KADID-10k) & 405 & K & 0.99 & 0.96 & 0.73 & 0.91 & ST-LPIPS & 0.90 \\
deblurChan\_gaussian (PieAPP) & 33 & P & 1.00 & 0.97 & 0.91 & 0.94 & TOPIQ-FR & 0.86 \\
deblurChan\_motion (PieAPP) & 27 & P & 0.98 & 0.95 & 0.73 & 0.84 & TOPIQ-FR & 0.71 \\
deblurDenoiseChan\_gaussian\_gaussian (PieAPP) & 19 & P & 0.99 & 0.95 & 0.83 & 0.94 & DISTS & 0.86 \\
deblurDenoiseChan\_motion\_gaussian (PieAPP) & 18 & P & 0.97 & 0.92 & 0.62 & 0.93 & DISTS & 0.80 \\
deblurTikhonov\_gaussian (PieAPP) & 5 & P & 0.99 & 0.96 & 0.84 & 1.00 & ColorVideoVDP & 0.90 \\
deblurTikhonov\_motion (PieAPP) & 20 & P & 0.99 & 0.96 & 0.86 & 0.88 & VSI & 0.83 \\
denoiseBM3D\_gaussian (PieAPP) & 12 & P & 0.98 & 0.93 & 0.73 & 0.91 & GMSD & 0.78 \\
denoiseROF\_SB\_gaussian (PieAPP) & 19 & P & 0.96 & 0.89 & 0.54 & 0.55 & A-FINE & -0.02 \\
Fast-fading Rayleigh (JPEG2000 bit errors) (LIVE) & 145 & L & 0.99 & 0.97 & 0.88 & 0.98 & TOPIQ-FR & 0.95 \\
gaussianHighFrequencyNoise (PieAPP) & 9 & P & 0.99 & 0.94 & 0.81 & 0.97 & DISTS & 0.63 \\
globalImShiftRotateRadial (PieAPP) & 37 & P & 0.96 & 0.91 & 0.58 & 0.62 & TOPIQ-FR & 0.39 \\
High sharpen (KADID-10k) & 405 & K & 0.98 & 0.93 & 0.69 & 0.92 & NLPD (2017) & 0.89 \\
High sharpen (KonFiG-IQA) & 120 & F & 0.99 & 0.95 & 0.80 & 0.82 & PieAPP (metric) & 0.76 \\
High-frequency noise (TID13) & 125 & T & 0.99 & 0.96 & 0.75 & 0.92 & TOPIQ-FR & 0.91 \\
histogram\_equalization (PieAPP) & 24 & P & 0.99 & 0.93 & 0.78 & 0.77 & TOPIQ-FR & 0.38 \\
Jitter (KADID-10k) & 405 & K & 0.99 & 0.96 & 0.83 & 0.96 & VIF & 0.94 \\
Jitter (KonFiG-IQA) & 120 & F & 0.99 & 0.96 & 0.82 & 0.92 & LPIPS-VGG & 0.83 \\
JPEG transmission errors (TID13) & 125 & T & 0.99 & 0.97 & 0.82 & 0.93 & DISTS & 0.84 \\
JPEG2000 transmission errors (TID13) & 125 & T & 0.99 & 0.95 & 0.77 & 0.95 & MS-SSIM & 0.91 \\
Lens blur (KADID-10k) & 405 & K & 0.99 & 0.94 & 0.77 & 0.92 & VIF & 0.88 \\
Lens blur (KonFiG-IQA) & 120 & F & 0.99 & 0.96 & 0.81 & 0.93 & VSI & 0.88 \\
Lens distortion (k<0) (CID:GD) & 98 & G & 1.00 & 0.97 & 0.93 & 0.77 & DISTS & 0.67 \\
Lens distortion (k>0) (CID:GD) & 98 & G & 0.97 & 0.95 & 0.70 & 0.46 & TOPIQ-FR & 0.26 \\
Local block-wise distortions (TID13) & 125 & T & 0.93 & 0.84 & 0.40 & 0.61 & DISTS & 0.45 \\
logTransform (PieAPP) & 11 & P & 0.97 & 0.92 & 0.64 & 0.78 & VIF & 0.59 \\
Lossy compression of noisy images (TID13) & 125 & T & 0.99 & 0.96 & 0.82 & 0.96 & TOPIQ-FR & 0.93 \\
Masked noise (TID13) & 125 & T & 0.96 & 0.94 & 0.54 & 0.80 & DISTS & 0.76 \\
Motion blur (B) (KonFiG-IQA) & 300 & F & 0.99 & 0.96 & 0.85 & 0.95 & NLPD (2017) & 0.90 \\
Motion blur (KADID-10k) & 325 & K & 0.99 & 0.95 & 0.74 & 0.94 & VIF & 0.89 \\
Motion blur (KonFiG-IQA) & 120 & F & 0.99 & 0.96 & 0.80 & 0.89 & VSI & 0.83 \\
Pixelate (KADID-10k) & 405 & K & 0.98 & 0.94 & 0.67 & 0.80 & PieAPP (metric) & 0.49 \\
poissonNoise (PieAPP) & 11 & P & 0.95 & 0.87 & 0.49 & 0.88 & LPIPS-VGG & 0.70 \\
polyTransform (PieAPP) & 12 & P & 0.99 & 0.95 & 0.78 & 0.64 & DISTS & 0.25 \\
Rotation (CID:GD) & 98 & G & 0.98 & 0.95 & 0.75 & 0.46 & TOPIQ-FR & 0.24 \\
Rotation (RAID) & 216 & R & 0.96 & 0.93 & 0.57 & 0.86 & CW-SSIM & 0.56 \\
Scaling (RAID) & 216 & R & 0.95 & 0.92 & 0.51 & 0.95 & CW-SSIM & 0.72 \\
Seam carving (CID:GD) & 98 & G & 0.99 & 0.96 & 0.84 & 0.47 & FSIM & 0.37 \\
softFocus (PieAPP) & 34 & P & 0.99 & 0.95 & 0.87 & 0.88 & MS-SSIM & 0.81 \\
Sparse sampling and reconstruction (TID13) & 125 & T & 0.99 & 0.97 & 0.87 & 0.96 & LPIPS-VGG & 0.95 \\
Spatially correlated noise (TID13) & 125 & T & 0.98 & 0.94 & 0.71 & 0.96 & SSIM & 0.93 \\
spatiallyVaryingNoise\_denoiser (PieAPP) & 21 & P & 0.98 & 0.94 & 0.74 & 0.86 & TOPIQ-FR & 0.69 \\
speckleNoise (PieAPP) & 7 & P & 0.98 & 0.89 & 0.67 & 1.00 & A-FINE & 0.77 \\
stretchTransform\_horizontal (PieAPP) & 13 & P & 0.98 & 0.95 & 0.71 & 0.78 & LPIPS-VGG & 0.62 \\
stretchTransform\_vertical (PieAPP) & 23 & P & 0.98 & 0.94 & 0.65 & 0.65 & TOPIQ-FR & 0.38 \\
superRes\_Aplus (PieAPP) & 9 & P & 0.99 & 0.96 & 0.83 & 0.93 & MAD & 0.56 \\
superRes\_Zeyde (PieAPP) & 29 & P & 0.99 & 0.96 & 0.89 & 0.97 & TOPIQ-FR & 0.91 \\
superResPeleg (PieAPP) & 32 & P & 0.95 & 0.89 & 0.51 & 0.72 & TOPIQ-FR & 0.61 \\
superResSRCNN (PieAPP) & 18 & P & 0.99 & 0.96 & 0.89 & 0.92 & LPIPS-VGG & 0.89 \\
swirlTransform (PieAPP) & 35 & P & 0.98 & 0.94 & 0.71 & 0.51 & A-FINE & 0.32 \\
Translation (RAID) & 216 & R & 0.96 & 0.92 & 0.54 & 0.91 & CW-SSIM & 0.64 \\
vignette\_effect (PieAPP) & 17 & P & 0.97 & 0.92 & 0.59 & 0.95 & ST-LPIPS & 0.80 \\
waveTransform (PieAPP) & 25 & P & 0.97 & 0.93 & 0.63 & 0.68 & CW-SSIM & -0.02 \\
\end{longtable}}

\clearpage

\section{Notes on the datasets}
\label{app:databases}
The human baseline and the ceiling of simulated observers (Sec.~\ref{sec:ceilings}) need the noise of one observer.
KADID-10k releases it directly, as the variance of the 30 ratings of each distorted image.
For the other datasets whose score is a mean of ratings it is $n\,\mathrm{se}^2$, which reverses the Spearman--Brown formula, with $n$ the number of observers behind each score: 30 in TID13, where each observer judges all the distorted images of one reference in over 30 experiments per reference, 24 in LIVE (20--29 observers per distorted image), 6 in CSIQ (5\,000 ratings of its 866 distorted images) and 15 in CID:GD (at least 15 observers per session).
PieAPP, KonFiG-IQA and RAID are scaled from pairwise, triplet or quadruple comparisons, where no single observer gives a score to a distorted image, so for them we impute $n = 24$, the median of the others, and mark the pooled values with $\dagger$.
In these designs the error of a single observer cannot be defined in the same way: each observer makes a few comparisons of a curve of many levels, and the score of every distorted image comes from a scale fitted to all of them.

\paragraph{TID13} Copies of TID13 in circulation can differ: in the one we first used, the distorted file i02\_13\_3
was a copy of i02\_13\_4.
The UIB uses the images of UPIQ, which are correct (i02\_13\_3 has the pixels of i02\_13\_2 of TID08, whose stimuli are
those of TID13), and the released labels allow any copy to be checked.

\paragraph{LIVE} The standard deviation released with the realigned DMOS is not documented.
We read it as the standard error of the mean over observers: it is zero at the references and small (a median of 2.3
DMOS units, where the DMOS of the distorted images has a standard deviation of 27), the size expected over 20--29 observers.
If it were the spread of the individual observers, the noise would be five times smaller.
Our reading is the conservative one.

\paragraph{RAID} The response is the MLDS scale refitted from the raw quadruple judgements with the standard model, divided
by the decision noise of each curve ($\psi/\sigma$), with standard errors from a bootstrap of the judgements that
includes the error of $1/\sigma$.
The rotation is 2$^\circ$ per level from 0$^\circ$ at level 1~\cite{dauden2026raid}.

\paragraph{KonFiG-IQA} The dataset releases the raw triplet judgements but not the plain Thurstonian scale.
We rebuilt it with the authors' procedure on the baseline and general triplets (not the boosted ones), anchored at the
source image and in units of one JND (75\% of observers in a forced choice).
The official server was unreachable when we downloaded the dataset (October--November 2026).
The archive used is a copy whose files match the published counts.
Because the raw triplets are released, the standard errors of KonFiG-IQA could be bootstrapped as for RAID.
We keep the imputation, as for the other three datasets without an error, and leave the bootstrap for a future release of the UIB.

\paragraph{CID:GD} The dataset was first obtained from its authors and is now public on Zenodo under a CC BY 4.0 licence\footnote{\url{https://doi.org/10.5281/zenodo.23878890}}.
The labels of the UIB include its scores.

\paragraph{CCEID} One amplitude per method.
The enhancement is preferred to the original in 63\% of the distorted images, a preference rather than a visibility.
It stays in tier B until the convention of its z-scores is known.

\paragraph{BAPPS} Patches are read from the released archives and resized from the stored $256\times256$ to the
$64\times64$ at which they were judged (bicubic).
The official split is kept: training on MIT-Adobe 5k, validation on RAISE1k and the real-algorithm sets.

\paragraph{CIFAR-30} The raw trials were not saved, but the win counts per observer of the complete round robin (435 pairs)
are sufficient statistics for the Bradley--Terry scale, which reproduces the released points ($\rho = 0.9997$).
The 300 noisy images are regenerated with a fixed seed.

\begingroup\changecolor
\paragraph{Displays and viewing distances} The datasets document their displays unevenly, and only one reports its luminance.
The display itself changes the judged quality: compared with an LCD, a high-dynamic-range Micro LED display changed how observers judged the vividness, contrast and detail of the same images~\cite{park2023observation}.
TID13 and TID08 used LCD and CRT monitors, mainly 19-inch at $1152\times864$, partly over the Internet, at a distance chosen by each observer~\cite{ponomarenko2015image,ponomarenko2009tid2008}.
LIVE used 21-inch CRT monitors at $1024\times768$, not calibrated but set alike, at 2--2.5 screen heights under normal indoor illumination~\cite{sheikh2006statistical}.
CSIQ used four Sceptre X24WG LCD monitors at $1920\times1200$, calibrated to sRGB, at 70\,cm~\cite{larson2010most}\footnote{\url{http://vision.okstate.edu/?loc=csiq}, archived copy of July 2012.}.
RAID used one monitor in low ambient illumination at 80\,cm, with the references 10\,cm wide~\cite{dauden2026raid}.
CID:IQ is the only one that reports the luminance: a white of 80\,cd/m$^2$ at D65, about 4\,lux of ambient illumination and distances of 50 and 100\,cm~\cite{liu2014cidiq}.
The new comparisons of UPIQ, which set the JOD scale of TID13 and LIVE, were made on a Samsung S32D850T with a peak of 300\,cd/m$^2$ and a black of about 0.3\,cd/m$^2$ at 90\,cm~\cite{mikhailiuk2022upiq}.
KADID-10k, PieAPP, KonFiG-IQA and BAPPS were crowdsourced, with no control of the display or the distance~\cite{lin2019kadid,prashnani2018pieapp,men2021subjective,zhang2018unreasonable}.
We found no description of the displays of CID:GD, CCEID, PIPAL and CIFAR-30.
No dataset of tier A reports the luminance of its display, so the UIB measures the amplitude on the released 8-bit values.
\endgroup

\bibliographystyle{elsarticle-num}
\bibliography{refs}

\begin{thebibliography}{10}
\expandafter\ifx\csname url\endcsname\relax
  \def\url#1{\texttt{#1}}\fi
\expandafter\ifx\csname urlprefix\endcsname\relax\def\urlprefix{URL }\fi
\expandafter\ifx\csname href\endcsname\relax
  \def\href#1#2{#2} \def\path#1{#1}\fi

\bibitem{lin2019kadid}
H.~Lin, V.~Hosu, D.~Saupe, {KADID-10k}: A large-scale artificially distorted
  {IQA} database, in: Eleventh International Conference on Quality of
  Multimedia Experience (QoMEX), 2019, pp. 1--3.
\newblock \href {https://doi.org/10.1109/QoMEX.2019.8743252}
  {\path{doi:10.1109/QoMEX.2019.8743252}}.

\bibitem{ponomarenko2015image}
N.~Ponomarenko, L.~Jin, O.~Ieremeiev, V.~Lukin, K.~Egiazarian, J.~Astola,
  B.~Vozel, K.~Chehdi, M.~Carli, F.~Battisti, C.-C.~J. Kuo, Image database
  {TID2013}: Peculiarities, results and perspectives, Signal Processing: Image
  Communication 30 (2015) 57--77.
\newblock \href {https://doi.org/10.1016/j.image.2014.10.009}
  {\path{doi:10.1016/j.image.2014.10.009}}.

\bibitem{pedersen2021cidgd}
M.~Pedersen, S.~A. Amirshahi, Colourlab image database: Geometric distortions,
  in: Color and Imaging Conference (CIC), Vol.~29, 2021, pp. 258--263.
\newblock \href {https://doi.org/10.2352/issn.2169-2629.2021.29.258}
  {\path{doi:10.2352/issn.2169-2629.2021.29.258}}.

\bibitem{amirshahi2019cceid}
S.~A. Amirshahi, A.~Kadyrova, M.~Pedersen, How do image quality metrics perform
  on contrast enhanced images?, in: 8th European Workshop on Visual Information
  Processing (EUVIP), 2019, pp. 232--237.
\newblock \href {https://doi.org/10.1109/EUVIP47703.2019.8946143}
  {\path{doi:10.1109/EUVIP47703.2019.8946143}}.

\bibitem{athar2019comprehensive}
S.~Athar, Z.~Wang, A comprehensive performance evaluation of image quality
  assessment algorithms, IEEE Access 7 (2019) 140030--140070.
\newblock \href {https://doi.org/10.1109/ACCESS.2019.2943319}
  {\path{doi:10.1109/ACCESS.2019.2943319}}.

\bibitem{ding2021comparison}
K.~Ding, K.~Ma, S.~Wang, E.~P. Simoncelli, Comparison of full-reference image
  quality models for optimization of image processing systems, International
  Journal of Computer Vision 129~(4) (2021) 1258--1281.
\newblock \href {https://doi.org/10.1007/s11263-020-01419-7}
  {\path{doi:10.1007/s11263-020-01419-7}}.

\bibitem{zhang2025full}
F.~Zhang, X.~Zhang, A full-reference image quality assessment method based on
  visual attention and phase consistency, Displays 89 (2025) 103060.
\newblock \href {https://doi.org/10.1016/j.displa.2025.103060}
  {\path{doi:10.1016/j.displa.2025.103060}}.

\bibitem{krasula2020training}
L.~Krasula, Y.~Baveye, P.~Le~Callet, Training objective image and video quality
  estimators using multiple databases, IEEE Transactions on Multimedia 22~(4)
  (2020) 961--969.
\newblock \href {https://doi.org/10.1109/TMM.2019.2935687}
  {\path{doi:10.1109/TMM.2019.2935687}}.

\bibitem{zhang2021uncertainty}
W.~Zhang, K.~Ma, G.~Zhai, X.~Yang, Uncertainty-aware blind image quality
  assessment in the laboratory and wild, IEEE Transactions on Image Processing
  30 (2021) 3474--3486.
\newblock \href {https://doi.org/10.1109/TIP.2021.3061932}
  {\path{doi:10.1109/TIP.2021.3061932}}.

\bibitem{feng2023learning}
Z.~Feng, K.~Zhang, S.~Jia, B.~Chen, S.~Wang, Learning from mixed datasets: A
  monotonic image quality assessment model, Electronics Letters 59~(3) (2023)
  e12698.
\newblock \href {https://doi.org/10.1049/ell2.12698}
  {\path{doi:10.1049/ell2.12698}}.

\bibitem{mikhailiuk2018psychometric}
A.~Mikhailiuk, M.~P{\'e}rez-Ortiz, R.~K. Mantiuk, Psychometric scaling of
  {TID2013} dataset, in: Tenth International Conference on Quality of
  Multimedia Experience (QoMEX), 2018, pp. 1--6.
\newblock \href {https://doi.org/10.1109/QoMEX.2018.8463376}
  {\path{doi:10.1109/QoMEX.2018.8463376}}.

\bibitem{perezortiz2020unified}
M.~P{\'e}rez-Ortiz, A.~Mikhailiuk, E.~Zerman, V.~Hulusic, G.~Valenzise, R.~K.
  Mantiuk, From pairwise comparisons and rating to a unified quality scale,
  IEEE Transactions on Image Processing 29 (2020) 1139--1151.
\newblock \href {https://doi.org/10.1109/TIP.2019.2936103}
  {\path{doi:10.1109/TIP.2019.2936103}}.

\bibitem{mikhailiuk2022upiq}
A.~Mikhailiuk, M.~P{\'e}rez-Ortiz, D.~Yue, W.~Suen, R.~K. Mantiuk, Consolidated
  dataset and metrics for high-dynamic-range image quality, IEEE Transactions
  on Multimedia 24 (2022) 2125--2138.
\newblock \href {https://doi.org/10.1109/TMM.2021.3076298}
  {\path{doi:10.1109/TMM.2021.3076298}}.

\bibitem{yang2026mosaiq}
W.~Yang, Z.~Wang, J.~Xu, J.~Zhou, Z.~Wang, Unifying image quality assessment
  datasets: {MOSAIQ-500K} and {MOSAIQ-Bench}, arXiv preprint 2609.20247 (2026).
\newblock \href {http://arxiv.org/abs/2609.20247} {\path{arXiv:2609.20247}}.

\bibitem{pinson2003comparing}
M.~H. Pinson, S.~Wolf, Comparing subjective video quality testing
  methodologies, in: Visual Communications and Image Processing, Proc. SPIE,
  Vol. 5150, 2003, pp. 573--582.
\newblock \href {https://doi.org/10.1117/12.509908}
  {\path{doi:10.1117/12.509908}}.

\bibitem{pinson2023precision}
M.~H. Pinson, The precision and repeatability of media quality comparisons:
  Measurements and new statistical methods, IEEE Transactions on Broadcasting
  69~(2) (2023) 378--395.
\newblock \href {https://doi.org/10.1109/TBC.2023.3236528}
  {\path{doi:10.1109/TBC.2023.3236528}}.

\bibitem{gotzhahn2022critical}
F.~G{\"o}tz-Hahn, V.~Hosu, D.~Saupe, Critical analysis on the reproducibility
  of visual quality assessment using deep features, PLOS ONE 17~(8) (2022)
  e0269715.
\newblock \href {https://doi.org/10.1371/journal.pone.0269715}
  {\path{doi:10.1371/journal.pone.0269715}}.

\bibitem{cao2024image}
P.~Cao, D.~Li, K.~Ma, Image quality assessment: Integrating model-centric and
  data-centric approaches, in: Conference on Parsimony and Learning (CPAL),
  Vol. 234 of Proceedings of Machine Learning Research, 2024, pp. 529--541.
\newblock \href {http://arxiv.org/abs/2207.14769} {\path{arXiv:2207.14769}}.

\bibitem{krasula2016accuracy}
L.~Krasula, K.~Fliegel, P.~Le~Callet, M.~Klima, On the accuracy of objective
  image and video quality models: New methodology for performance evaluation,
  in: Eighth International Conference on Quality of Multimedia Experience
  (QoMEX), 2016, pp. 1--6.
\newblock \href {https://doi.org/10.1109/QoMEX.2016.7498936}
  {\path{doi:10.1109/QoMEX.2016.7498936}}.

\bibitem{zhang2022fine}
X.~Zhang, W.~Lin, Q.~Huang, Fine-grained image quality assessment: A revisit
  and further thinking, IEEE Transactions on Circuits and Systems for Video
  Technology 32~(5) (2022) 2746--2759.
\newblock \href {https://doi.org/10.1109/TCSVT.2021.3096528}
  {\path{doi:10.1109/TCSVT.2021.3096528}}.

\bibitem{perezortiz2017practical}
M.~P{\'e}rez-Ortiz, R.~K. Mantiuk, A practical guide and software for analysing
  pairwise comparison experiments, arXiv:1712.03686 (2017).

\bibitem{alabau2026assessing}
N.~Alabau-Bosque, P.~Daud{\'e}n-Oliver, J.~Vila-Tom{\'a}s, V.~Laparra, J.~Malo,
  Assessing invariance to affine transformations in image quality metrics,
  Image and Vision Computing 176 (2026) 106246.
\newblock \href {https://doi.org/10.1016/j.imavis.2026.106246}
  {\path{doi:10.1016/j.imavis.2026.106246}}.

\bibitem{stevens1946theory}
S.~S. Stevens, On the theory of scales of measurement, Science 103~(2684)
  (1946) 677--680.
\newblock \href {https://doi.org/10.1126/science.103.2684.677}
  {\path{doi:10.1126/science.103.2684.677}}.

\bibitem{chen2025afine}
D.~Chen, T.~Wu, K.~Ma, L.~Zhang, Toward generalized image quality assessment:
  Relaxing the perfect reference quality assumption, in: IEEE/CVF Conference on
  Computer Vision and Pattern Recognition (CVPR), 2025, pp. 12742--12752.
\newblock \href {https://doi.org/10.1109/CVPR52734.2025.01189}
  {\path{doi:10.1109/CVPR52734.2025.01189}}.

\bibitem{sheikh2006statistical}
H.~R. Sheikh, M.~F. Sabir, A.~C. Bovik, A statistical evaluation of recent full
  reference image quality assessment algorithms, IEEE Transactions on Image
  Processing 15~(11) (2006) 3440--3451.
\newblock \href {https://doi.org/10.1109/TIP.2006.881959}
  {\path{doi:10.1109/TIP.2006.881959}}.

\bibitem{larson2010most}
E.~C. Larson, D.~M. Chandler, Most apparent distortion: full-reference image
  quality assessment and the role of strategy, Journal of Electronic Imaging
  19~(1) (2010) 011006.
\newblock \href {https://doi.org/10.1117/1.3267105}
  {\path{doi:10.1117/1.3267105}}.

\bibitem{dauden2026raid}
P.~Daud{\'e}n-Oliver, D.~Agost-Beltran, E.~Sansano-Sansano, R.~Montoliu,
  V.~Laparra, J.~Malo, M.~Mart{\'i}nez-Garcia, {RAID}-dataset: human responses
  to affine image distortions and {Gaussian} noise, Scientific Data 13~(1)
  (2026) 256.
\newblock \href {https://doi.org/10.1038/s41597-026-06581-0}
  {\path{doi:10.1038/s41597-026-06581-0}}.

\bibitem{knoblauch2008mlds}
K.~Knoblauch, L.~T. Maloney, {MLDS}: Maximum likelihood difference scaling in
  {R}, Journal of Statistical Software 25~(2) (2008) 1--26.
\newblock \href {https://doi.org/10.18637/jss.v025.i02}
  {\path{doi:10.18637/jss.v025.i02}}.

\bibitem{prashnani2018pieapp}
E.~Prashnani, H.~Cai, Y.~Mostofi, P.~Sen, {PieAPP}: Perceptual image-error
  assessment through pairwise preference, in: IEEE Conference on Computer
  Vision and Pattern Recognition (CVPR), 2018, pp. 1808--1817.
\newblock \href {https://doi.org/10.1109/CVPR.2018.00194}
  {\path{doi:10.1109/CVPR.2018.00194}}.

\bibitem{men2021subjective}
H.~Men, H.~Lin, M.~Jenadeleh, D.~Saupe, Subjective image quality assessment
  with boosted triplet comparisons, IEEE Access 9 (2021) 138939--138975.
\newblock \href {https://doi.org/10.1109/ACCESS.2021.3118295}
  {\path{doi:10.1109/ACCESS.2021.3118295}}.

\bibitem{ponomarenko2009tid2008}
N.~Ponomarenko, V.~Lukin, A.~Zelensky, K.~Egiazarian, M.~Carli, F.~Battisti,
  {TID2008} -- a database for evaluation of full-reference visual quality
  assessment metrics, Advances of Modern Radioelectronics 10~(4) (2009) 30--45.

\bibitem{jinjin2020pipal}
J.~Gu, H.~Cai, H.~Chen, X.~Ye, J.~S. Ren, C.~Dong, {PIPAL}: a large-scale image
  quality assessment dataset for perceptual image restoration, in: European
  Conference on Computer Vision (ECCV), Lecture Notes in Computer Science,
  2020, pp. 633--651.
\newblock \href {https://doi.org/10.1007/978-3-030-58621-8_37}
  {\path{doi:10.1007/978-3-030-58621-8_37}}.

\bibitem{liu2014cidiq}
X.~Liu, M.~Pedersen, J.~Y. Hardeberg, {CID:IQ} -- a new image quality database,
  in: Image and Signal Processing (ICISP 2014), Vol. 8509 of Lecture Notes in
  Computer Science, 2014, pp. 193--202.
\newblock \href {https://doi.org/10.1007/978-3-319-07998-1_22}
  {\path{doi:10.1007/978-3-319-07998-1_22}}.

\bibitem{krizhevsky2009learning}
A.~Krizhevsky, Learning multiple layers of features from tiny images, Tech.
  rep., University of Toronto (2009).

\bibitem{hepburn2026disentangling}
A.~Hepburn, V.~Laparra, R.~Santos-Rodriguez, P.~Daud{\'e}n-Oliver, J.~Malo,
  Disentangling the link between image statistics and human perception, revised
  version under review in Image and Vision Computing, 2026. Earlier version:
  arXiv:2303.09874 (2023) (2026).

\bibitem{zhang2018unreasonable}
R.~Zhang, P.~Isola, A.~A. Efros, E.~Shechtman, O.~Wang, The unreasonable
  effectiveness of deep features as a perceptual metric, in: Proceedings of the
  IEEE Conference on Computer Vision and Pattern Recognition (CVPR), 2018, pp.
  586--595.
\newblock \href {https://doi.org/10.1109/CVPR.2018.00068}
  {\path{doi:10.1109/CVPR.2018.00068}}.

\bibitem{wang2004image}
Z.~Wang, A.~C. Bovik, H.~R. Sheikh, E.~P. Simoncelli, Image quality assessment:
  from error visibility to structural similarity, IEEE Transactions on Image
  Processing 13~(4) (2004) 600--612.
\newblock \href {https://doi.org/10.1109/TIP.2003.819861}
  {\path{doi:10.1109/TIP.2003.819861}}.

\bibitem{wang2003multiscale}
Z.~Wang, E.~P. Simoncelli, A.~C. Bovik, Multiscale structural similarity for
  image quality assessment, in: The Thirty-Seventh Asilomar Conference on
  Signals, Systems \& Computers, Vol.~2, 2003, pp. 1398--1402.
\newblock \href {https://doi.org/10.1109/ACSSC.2003.1292216}
  {\path{doi:10.1109/ACSSC.2003.1292216}}.

\bibitem{sampat2009complex}
M.~P. Sampat, Z.~Wang, S.~Gupta, A.~C. Bovik, M.~K. Markey, Complex wavelet
  structural similarity: A new image similarity index, IEEE Transactions on
  Image Processing 18~(11) (2009) 2385--2401.
\newblock \href {https://doi.org/10.1109/TIP.2009.2025923}
  {\path{doi:10.1109/TIP.2009.2025923}}.

\bibitem{zhang2011fsim}
L.~Zhang, L.~Zhang, X.~Mou, D.~Zhang, {FSIM}: A feature similarity index for
  image quality assessment, IEEE Transactions on Image Processing 20~(8) (2011)
  2378--2386.
\newblock \href {https://doi.org/10.1109/TIP.2011.2109730}
  {\path{doi:10.1109/TIP.2011.2109730}}.

\bibitem{xue2014gradient}
W.~Xue, L.~Zhang, X.~Mou, A.~C. Bovik, Gradient magnitude similarity deviation:
  A highly efficient perceptual image quality index, IEEE Transactions on Image
  Processing 23~(2) (2014) 684--695.
\newblock \href {https://doi.org/10.1109/TIP.2013.2293423}
  {\path{doi:10.1109/TIP.2013.2293423}}.

\bibitem{zhang2014vsi}
L.~Zhang, Y.~Shen, H.~Li, {VSI}: A visual saliency-induced index for perceptual
  image quality assessment, IEEE Transactions on Image Processing 23~(10)
  (2014) 4270--4281.
\newblock \href {https://doi.org/10.1109/TIP.2014.2346028}
  {\path{doi:10.1109/TIP.2014.2346028}}.

\bibitem{sheikh2006image}
H.~R. Sheikh, A.~C. Bovik, Image information and visual quality, IEEE
  Transactions on Image Processing 15~(2) (2006) 430--444.
\newblock \href {https://doi.org/10.1109/TIP.2005.859378}
  {\path{doi:10.1109/TIP.2005.859378}}.

\bibitem{laparra2016perceptual}
V.~Laparra, J.~Ball{\'e}, A.~Berardino, E.~P. Simoncelli, Perceptual image
  quality assessment using a normalized {Laplacian} pyramid, in: Proc. IS\&T
  Int'l Symposium on Electronic Imaging: Human Vision and Electronic Imaging,
  2016, pp. 1--6.
\newblock \href {https://doi.org/10.2352/ISSN.2470-1173.2016.16.HVEI-103}
  {\path{doi:10.2352/ISSN.2470-1173.2016.16.HVEI-103}}.

\bibitem{laparra2017perceptually}
V.~Laparra, A.~Berardino, J.~Ball{\'e}, E.~P. Simoncelli, Perceptually
  optimized image rendering, Journal of the Optical Society of America A 34~(9)
  (2017) 1511--1525.
\newblock \href {https://doi.org/10.1364/JOSAA.34.001511}
  {\path{doi:10.1364/JOSAA.34.001511}}.

\bibitem{hepburn2020perceptnet}
A.~Hepburn, V.~Laparra, J.~Malo, R.~McConville, R.~Santos-Rodriguez,
  {PerceptNet}: A human visual system inspired neural network for estimating
  perceptual distance, in: IEEE International Conference on Image Processing
  (ICIP), 2020, pp. 121--125.
\newblock \href {https://doi.org/10.1109/ICIP40778.2020.9190691}
  {\path{doi:10.1109/ICIP40778.2020.9190691}}.

\bibitem{mantiuk2024colorvideovdp}
R.~K. Mantiuk, P.~Hanji, M.~Ashraf, Y.~Asano, A.~Chapiro, {ColorVideoVDP}: A
  visual difference predictor for image, video and display distortions, ACM
  Transactions on Graphics 43~(4) (2024) 129:1--129:20.
\newblock \href {https://doi.org/10.1145/3658144} {\path{doi:10.1145/3658144}}.

\bibitem{ghildyal2022shift}
A.~Ghildyal, F.~Liu, Shift-tolerant perceptual similarity metric, in: European
  Conference on Computer Vision (ECCV), 2022, pp. 91--107.
\newblock \href {https://doi.org/10.1007/978-3-031-19797-0_6}
  {\path{doi:10.1007/978-3-031-19797-0_6}}.

\bibitem{ding2022image}
K.~Ding, K.~Ma, S.~Wang, E.~P. Simoncelli, Image quality assessment: Unifying
  structure and texture similarity, IEEE Transactions on Pattern Analysis and
  Machine Intelligence 44~(5) (2022) 2567--2581.
\newblock \href {https://doi.org/10.1109/TPAMI.2020.3045810}
  {\path{doi:10.1109/TPAMI.2020.3045810}}.

\bibitem{chen2024topiq}
C.~Chen, J.~Mo, J.~Hou, H.~Wu, L.~Liao, W.~Sun, Q.~Yan, W.~Lin, {TOPIQ}: A
  top-down approach from semantics to distortions for image quality assessment,
  IEEE Transactions on Image Processing 33 (2024) 2404--2418.
\newblock \href {https://doi.org/10.1109/TIP.2024.3378466}
  {\path{doi:10.1109/TIP.2024.3378466}}.

\bibitem{chen2022pyiqa}
C.~Chen, J.~Mo, {IQA-PyTorch}: {PyTorch} toolbox for image quality assessment,
  \url{https://github.com/chaofengc/IQA-PyTorch} (2022).

\bibitem{pinson2012influence}
M.~H. Pinson, L.~Janowski, R.~P{\'e}pion, Q.~Huynh-Thu, C.~Schmidmer,
  P.~Corriveau, A.~Younkin, P.~Le~Callet, M.~Barkowsky, W.~Ingram, The
  influence of subjects and environment on audiovisual subjective tests: An
  international study, IEEE Journal of Selected Topics in Signal Processing
  6~(6) (2012) 640--651.
\newblock \href {https://doi.org/10.1109/JSTSP.2012.2215306}
  {\path{doi:10.1109/JSTSP.2012.2215306}}.

\bibitem{youn2018perceptual}
S.~Youn, S.~Baek, T.~Jeong, C.~Lee, Perceptual video quality comparison of
  various {3D} video formats and displays, Displays 52 (2018) 21--29.
\newblock \href {https://doi.org/10.1016/j.displa.2018.02.005}
  {\path{doi:10.1016/j.displa.2018.02.005}}.

\bibitem{testolina2023performance}
M.~Testolina, D.~Lazzarotto, R.~Rodrigues, S.~Mohammadi, J.~Ascenso, A.~M.~G.
  Pinheiro, T.~Ebrahimi, On the performance of subjective visual quality
  assessment protocols for nearly visually lossless image compression, in:
  Proceedings of the 31st ACM International Conference on Multimedia, 2023, pp.
  6715--6723.
\newblock \href {https://doi.org/10.1145/3581783.3613835}
  {\path{doi:10.1145/3581783.3613835}}.

\bibitem{lagecastellanos2019methods}
A.~Lage-Castellanos, G.~Valente, E.~Formisano, F.~De~Martino, Methods for
  computing the maximum performance of computational models of {fMRI}
  responses, PLoS Computational Biology 15~(3) (2019) e1006397.
\newblock \href {https://doi.org/10.1371/journal.pcbi.1006397}
  {\path{doi:10.1371/journal.pcbi.1006397}}.

\bibitem{zhou2026gc360iq}
J.~Zhou, Z.~Wang, {GC360IQ}: Generic-to-individualized quality assessment for
  stitched 360-degree panoramas, arXiv preprint 2609.08118 (2026).
\newblock \href {http://arxiv.org/abs/2609.08118} {\path{arXiv:2609.08118}}.

\bibitem{vilatomas2024parametric}
J.~Vila-Tom{\'a}s, P.~Hern{\'a}ndez-C{\'a}mara, V.~Laparra, J.~Malo, Parametric
  {PerceptNet}: A bio-inspired deep-net trained for image quality assessment,
  arXiv preprint arXiv:2412.03210 (2024).

\bibitem{hammou2023comparison}
D.~Hammou, L.~Krasula, C.~G. Bampis, Z.~Li, R.~K. Mantiuk, Comparison of
  metrics for predicting image and video quality at varying viewing distances,
  in: IEEE 25th International Workshop on Multimedia Signal Processing (MMSP),
  2023, pp. 1--6.
\newblock \href {https://doi.org/10.1109/MMSP59012.2023.10337748}
  {\path{doi:10.1109/MMSP59012.2023.10337748}}.

\bibitem{geirhos2020beyond}
R.~Geirhos, K.~Meding, F.~A. Wichmann, Beyond accuracy: quantifying
  trial-by-trial behaviour of {CNNs} and humans by measuring error consistency,
  in: Advances in Neural Information Processing Systems, Vol.~33, 2020.

\bibitem{meding2022trivial}
K.~Meding, L.~M. Schulze~Buschoff, R.~Geirhos, F.~A. Wichmann, Trivial or
  impossible: dichotomous data difficulty masks model differences (on
  {ImageNet} and beyond), in: International Conference on Learning
  Representations, 2022.

\bibitem{zhang2026causal}
Z.~Zhang, J.~Chu, T.~Zhang, L.~Ma, F.~Lv, W.~Liu, T.~Li, Y.~Fang, Causal
  disentanglement-inspired degradation representation learning for
  full-reference image quality assessment, arXiv:2604.21654 (2026).

\bibitem{varga2019comprehensive}
D.~Varga, A comprehensive evaluation of full-reference image quality assessment
  algorithms on {KADID-10k}, arXiv preprint 1907.02096 (2019).
\newblock \href {http://arxiv.org/abs/1907.02096} {\path{arXiv:1907.02096}}.

\bibitem{mohammadi2026evaluation}
S.~Mohammadi, M.~Jenadeleh, J.~Sneyers, D.~Saupe, J.~Ascenso, Evaluation of
  objective image quality metrics for high-fidelity image compression, IEEE
  Access 14 (2026) 35651--35668.
\newblock \href {https://doi.org/10.1109/ACCESS.2026.3669417}
  {\path{doi:10.1109/ACCESS.2026.3669417}}.

\bibitem{kastryulin2022pytorch}
S.~Kastryulin, J.~Zakirov, D.~Prokopenko, D.~V. Dylov, {PyTorch} image quality:
  Metrics for image quality assessment, arXiv preprint 2208.14818 (2022).
\newblock \href {http://arxiv.org/abs/2208.14818} {\path{arXiv:2208.14818}}.

\bibitem{narwaria2018data}
M.~Narwaria, L.~Krasula, P.~Le~Callet, Data analysis in multimedia quality
  assessment: Revisiting the statistical tests, IEEE Transactions on Multimedia
  20~(8) (2018) 2063--2072.
\newblock \href {https://doi.org/10.1109/TMM.2018.2794266}
  {\path{doi:10.1109/TMM.2018.2794266}}.

\bibitem{hepburn2025evaluating}
A.~Hepburn, R.~Santos-Rodriguez, J.~Portilla, Evaluating perceptual distance
  models by fitting binomial distributions to two-alternative forced choice
  data, in: Proceedings of the British Machine Vision Conference (BMVC), 2025,
  arXiv:2403.10390.

\bibitem{park2023observation}
D.~Park, Y.~Jeong, Y.~Moon, Y.~Park, Observation of image quality for {HDR}
  micro {LED} display, Displays 79 (2023) 102498.
\newblock \href {https://doi.org/10.1016/j.displa.2023.102498}
  {\path{doi:10.1016/j.displa.2023.102498}}.

\end{thebibliography}
\end{document}